\documentclass{article}

\usepackage[neurips,preprint]{rhineai}

\usepackage[utf8]{inputenc}
\usepackage[T1]{fontenc}
\usepackage{amsmath,amssymb,amsfonts}
\usepackage{booktabs}
\usepackage{multirow}
\usepackage{makecell}
\usepackage{tabularx}
\usepackage{enumitem}
\usepackage{float}
\usepackage{nicefrac}
\usepackage{microtype}
\usepackage{tikz}
\usetikzlibrary{positioning,arrows.meta,calc,fit,backgrounds}
\usepackage{pgfplots}
\pgfplotsset{compat=1.18}
\usepackage[titles]{tocloft}
\usepackage{wrapfig}
\usepackage[hidelinks]{hyperref}
\usepackage[capitalise,noabbrev]{cleveref}

\newcommand{\basil}{Basil}
\newcommand{\ckLong}{\basil{}-Long}
\newcommand{\ckShort}{\basil{}-Short}
\newcommand{\ckShortZero}{\basil{}-Short-v0}
\newcommand{\ckSFT}{\basil{}~1B-SFT}
\newcommand{\ckDual}{\basil{}~1B-Dual}

\definecolor{basilgreen}{HTML}{46B414}
\definecolor{basildark}{HTML}{06512C}
\definecolor{basilpale}{HTML}{EAF5E1}

\newtcolorbox{takeaway}[1][Takeaway]{%
  enhanced, breakable,
  colback=rhineaiAbstractBG!90!rhineaiAccent, colframe=rhineaiAccent!55,
  boxrule=0.6pt, arc=2mm, left=4mm, right=4mm, top=2.5mm, bottom=2.5mm,
  before skip=8pt, after skip=10pt, fontupper=\small,
  before upper={{\rhineaisf\bfseries\color{rhineaiAccent}#1.}\enspace}}

\title{: Building a Reasoning Diffusion Language Model with Resource-Efficient Training}
\rhineaititlelogo{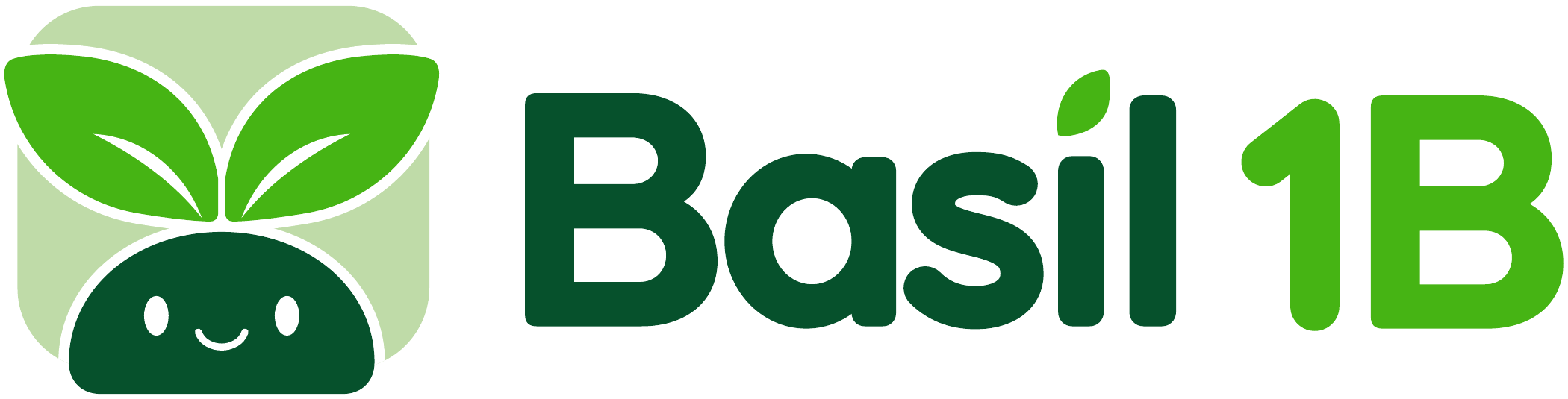}{Basil 1B: }
\renewcommand{\rhineaititlelogoscale}{1.2}

\author{\makebox[0pt][l]{Andrea Miele\rhineainote{*}\And
        Riccardo Tripodi\rhineainote{*}\And
        Robin Faro\rhineainote{*}\And
        Kimon Protopapas\And
        Aur\'elien Lucchi\And
        Ilija Bogunovic}}
\rhineaiaffiliations{%
  University of Basel\\
  \rhineainote{*}Equal contribution}

\rhineaicode{\url{https://github.com/Rhine-AI-Lab/basil}}
\rhineaiprojectpage{\url{https://basil.rhinelab.ai}\par
  {\rhineaisf\bfseries Model, Data, Checkpoints:}\enspace\url{https://huggingface.co/collections/Rhine-AI/basil}\par}
\rhineaicorrespondence{\href{mailto:basil@rhinelab.ai}{basil@rhinelab.ai}}

\begin{document}
\green

\rhineaifrontmatter{%
  We present {\color{rhineaiAccent}\textbf{Basil 1B}}, a one-billion-parameter block diffusion language model trained from scratch to reason about mathematics, code and science.
  Pretraining and fine-tuning used about 89B tokens and 1,500 H200 GPU-hours on a single node, and the whole pipeline, reinforcement learning included, about $2\times10^{21}$ FLOPs, far less than we estimate for the models we compare with. Basil uses uniform-state diffusion inside blocks of 32 tokens, a diffusion transformer whose middle layers are looped, and self-conditioning between denoising passes. After supervised fine-tuning, we post-train it with reinforcement learning, train three domain experts and merge them, rescaling each merged update so that the sum does not break the model. On four reasoning benchmarks, Basil matches diffusion models of 1.7B to 8B parameters trained with 55 to 185 times more compute, and outperforms autoregressive models of its size. Self-speculative decoders and a dedicated inference engine let it commit several tokens per forward pass: it generates about 900 tokens per second on one H200 at its best accuracy, and more than 1,400 in FP8. We describe the full recipe: the training mixtures, what each stage cost, and the role of each component.
}

\section{Introduction}
\label{sec:intro}

Some small language models reason well, but despite their size, are expensive to train.
The strongest models in the one-to-two-billion-parameter range are autoregressive.
They are pretrained on two to thirty-six trillion tokens, and are then refined with distillation from much larger teachers and with reinforcement learning \citep{qwen3,gemma3,olmo2,allal2025smollm2}.
Diffusion language models allow fast, parallel decoding in any order: instead of committing one token at a time from left to right, they start from noise and refine many positions in parallel, with bidirectional attention inside the canvas being generated \citep{austin2021d3pm,lou2024sedd,sahoo2024mdlm}.
At the scale of seven to eight billion parameters they are now competitive with autoregressive models of the same size \citep{nie2025llada,ye2025dream,yang2026sigma}, but these models were trained on trillions of tokens as well, or initialised from an autoregressive checkpoint and then converted.

We ask how far a small diffusion language model can be pushed towards reasoning when it is trained end-to-end on a modest training budget.
Our answer is \basil{}~1B, a one-billion-parameter block diffusion model pretrained from scratch.
Pretraining and supervised fine-tuning ran on a single node of eight NVIDIA H200 GPUs and trained the model on about 89B tokens in total, of which 43B were pretraining, at a cost of roughly 1,500 GPU-hours.
Post-training also ran on H200 GPUs and brought the total to about 1,900 GPU-hours.

\basil{} brings together the uniform-state diffusion of DUO \citep{sahoo2025duo}, the block factorisation of BD3-LM \citep{arriola2025bd3}, the adaptive-norm conditioning of diffusion transformers \citep{peebles2023dit}, a looped middle section in the style of recurrent-depth models \citep{geiping2025huginn}, and latent self-conditioning between denoising passes \citep{loopholing2025}.
Training it on a small budget, we found that post-training decides whether such a model learns to reason.
Long reasoning traces that the model cannot yet imitate push it into repetition loops, while short, verified solutions help it most.
Reinforcement learning with Clipped GDSD, our variant of GDSD \citep{tang2026gdsd}, domain experts and a norm-matched merge then add 6 points on GSM8K, 10 on MATH-500 with reasoning and 3 on code (\cref{tab:post}), and only after these stages does explicit reasoning pay off.
Finally, temporal self-distillation (TSD) \citep{xu2026tsd} lets the model commit several tokens per forward pass at little cost in accuracy.

\paragraph{Contributions.}
\begin{itemize}[leftmargin=1.5em,itemsep=2pt,topsep=2pt]
    \item \textbf{An open 1B diffusion reasoner.} \basil{}~1B is trained from scratch on about 89B tokens and 1,900 H200 GPU-hours, and matches SDAR-1.7B and LLaDA-1.5-8B, whose training compute we estimate at 185 and 55 times its own (\cref{sec:baselines}).
    We open-source the weights, the training and post-training pipeline, the data and the intermediate checkpoints, and report the data, tokens and GPU-hours of every stage (\cref{sec:overview,sec:pretraining}; \cref{app:compute}).
  \item \textbf{A recipe within an academic budget.} All pretraining and fine-tuning ran on a single node of eight H200 GPUs, and the whole pipeline took about 1,900 GPU-hours (\cref{tab:compute}).
  The code, the data mixtures and the licence of every source are listed (\cref{sec:pretraining}; \cref{app:sft-data}).
  \item \textbf{A post-training recipe for small diffusion reasoners.} Four choices matter most: decaying on short verified solutions rather than long distilled traces; training on examples both with and without reasoning, so that the model keeps both modes; learning from the model's own verified traces instead of long traces from a much larger teacher; and, after reinforcement learning, merging three domain experts with each merged update rescaled to the size of a single expert's, which prevents the collapse of a naive sum (\cref{sec:posttraining}).
  We compare three of them, the decay mixture, the self-traces and the merge, with an alternative trained under the same conditions (\cref{sec:analysis-decay,sec:analysis-teacher,sec:merge}).
  \item \textbf{Fast decoding.} An inference engine and decoders that decode several tokens per forward pass make \basil{}~1B three times faster than stepwise decoding (one token per forward pass) at the same accuracy, and \basil{}~1B-TSD reaches up to 1,419 tokens per second on one H200 (\cref{sec:inference}).
  \item \textbf{A strict, reproducible evaluation} of both reasoning modes and of 16 other models, in 21 configurations, under one protocol, with an analysis of the failure modes we observe: repetition loops and reasoning that never closes (\cref{sec:evaluation,sec:analysis}).
\end{itemize}

\begin{figure}[t]
  \centering
  \includegraphics[width=\linewidth]{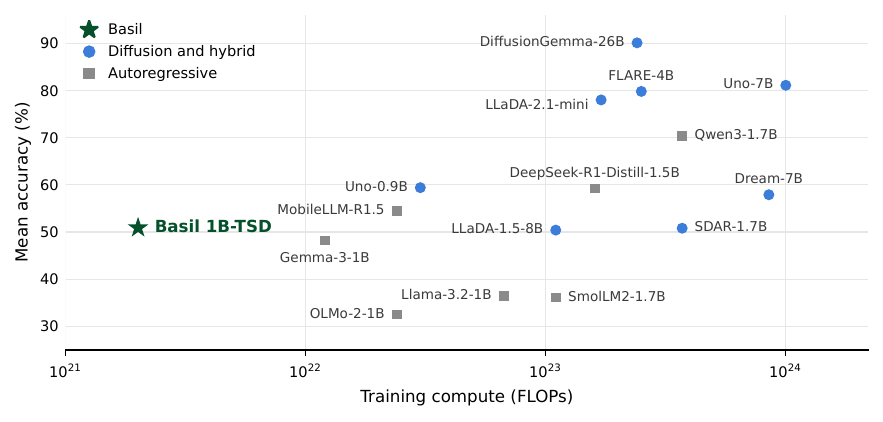}
  \caption{\textbf{Accuracy against training compute.} Unweighted mean accuracy on the full GSM8K, MATH-500, MBPP and HumanEval test sets, every model evaluated on one H200 (\cref{tab:baselines}), against training FLOPs on a log scale.
  One point per model, at its best configuration; LLaDA-8B is left out because LLaDA-1.5-8B is its fine-tuned version, with the same estimated training compute and a higher score (50.4\% against 49.6\%).
  \basil{} matches SDAR-1.7B and LLaDA-1.5-8B with 6 to 500 times less training compute than the other models.
  \basil{}'s FLOPs are counted by its trainer for pretraining and fine-tuning, including the doubled clean-and-noisy row and the loops, which make each training token more expensive, plus an estimate of under 8\% for post-training (\cref{app:compute}); by the $6\times$ parameters $\times$ tokens rule they would be $5.3\times10^{20}$.
  FLOPs for the other models are estimates by that rule, $6\times$ active parameters $\times$ training tokens, including any model they were initialised from, so the comparison if anything favours them.}
  \label{fig:headline}
\end{figure}

\begin{figure}[t]
  \centering
  \includegraphics[width=\linewidth]{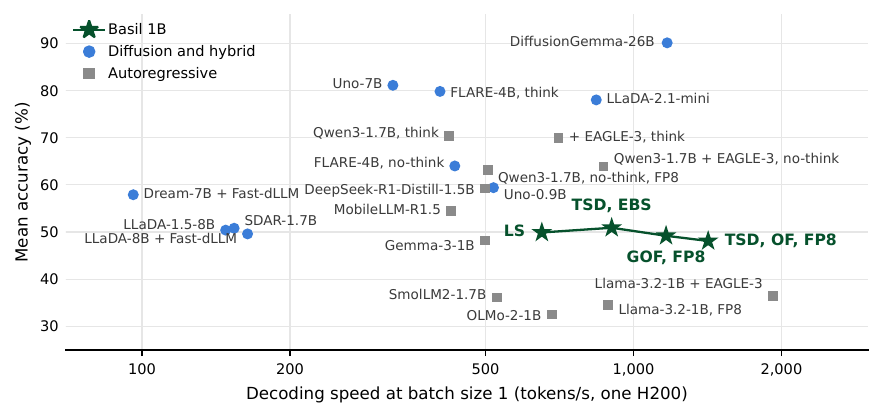}
  \caption{\textbf{Accuracy against decoding speed.} The same accuracies as \cref{fig:headline}, against generated tokens per second at batch size 1 on one H200 (\cref{tab:baselines}), on a log scale.
  The four \basil{} points, joined in order of speed, are its decoder and precision settings: at its best accuracy \basil{}~1B-TSD decodes at 903 tokens per second, and its fastest setting reaches 1,419.}
  \label{fig:throughput}
\end{figure}

\paragraph{Main results.} \Cref{fig:headline} places \basil{} among the other models we evaluated, each at its best configuration, on the full GSM8K, MATH-500, MBPP and HumanEval test sets, all evaluated on one H200 (\cref{sec:baselines}).
\basil{}~1B-TSD averages 50.9\%, on par with SDAR-1.7B (50.8\%) and LLaDA-1.5-8B (50.4\%) and ahead of Gemma-3-1B (48.2\%), SmolLM2-1.7B (36.1\%), Llama-3.2-1B (36.5\%) and OLMo-2-1B (32.5\%), with 6 to 185 times less training compute than we estimate for each of them.
It remains well below Qwen3-1.7B (70.3\% in think mode) and the strongest diffusion models, such as DiffusionGemma-26B and Uno-7B.
It is also fast (\cref{fig:throughput}): at 903 tokens per second it decodes about six times faster than SDAR-1.7B and LLaDA-1.5-8B on the same GPU, and \basil{}~1B reaches 1,165 tokens per second in FP8 at 49.2\% (\cref{tab:baselines}).
Because it is trained at every depth from one to four loops, the same weights also trade speed for accuracy at test time: from one loop to four, GSM8K accuracy rises from 50.3\% to 72.7\% (\cref{sec:analysis-loops}).

\section{Basil at a glance}
\label{sec:overview}

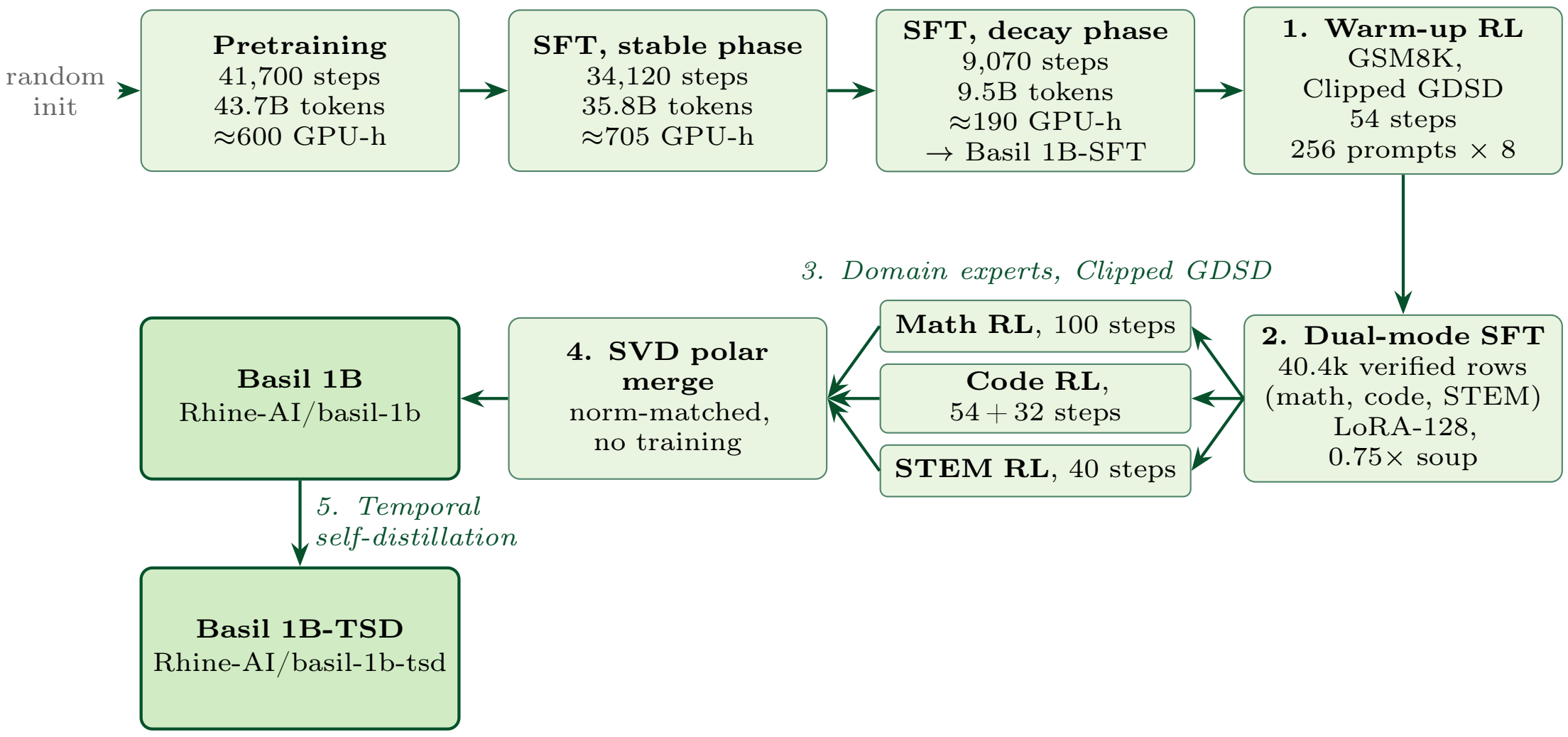
\begin{figure}[t]
  \centering
\begin{tikzpicture}[
  font=\scriptsize,
  stage/.style={draw=basildark!70, fill=basilpale, rounded corners=3pt, align=center,
                minimum height=1.5cm, text width=2.75cm, inner sep=3pt},
  expert/.style={draw=basildark!70, fill=basilpale, rounded corners=2pt, align=center,
                 text width=2.75cm, inner sep=2pt, minimum height=0.48cm},
  final/.style={stage, fill=basilgreen!25, draw=basildark, line width=0.8pt},
  arr/.style={-{Stealth[length=2.2mm]}, basildark, line width=0.8pt},
  lab/.style={font=\scriptsize\itshape, text=basildark},
  node distance=0.45cm,
]
\node[stage] (pt) {\textbf{Pretraining}\\41,700 steps\\43.7B tokens\\$\approx$600 GPU-h};
\node[stage, right=of pt] (sft) {\textbf{SFT, stable phase}\\34,120 steps\\35.8B tokens\\$\approx$705 GPU-h};
\node[stage, right=of sft] (stem) {\textbf{SFT, decay phase}\\9,070 steps\\9.5B tokens\\$\approx$190 GPU-h\\$\to$ \ckSFT{}};
\node[stage, right=of stem] (rl1) {\textbf{1. Warm-up RL}\\GSM8K, Clipped GDSD\\54 steps\\256 prompts $\times$ 8};
\node[font=\scriptsize, text=black!60, left=0.2cm of pt, align=center] (init) {random\\init};

\node[stage, below=1.3cm of rl1] (sft2) {\textbf{2. Dual-mode SFT}\\40.4k verified rows\\(math, code, STEM)\\LoRA-128, 0.75$\times$ soup};
\node[expert] (ecode) at (stem.center |- sft2.center) {\textbf{Code RL}, 54\,+\,32 steps};
\node[expert, above=0.1cm of ecode] (emath) {\textbf{Math RL}, 100 steps};
\node[expert, below=0.1cm of ecode] (estem) {\textbf{STEM RL}, 40 steps};
\node[lab, above=0.02cm of emath] {3. Domain experts, Clipped GDSD};
\node[stage] (merge) at (sft.center |- sft2.center) {\textbf{4. SVD polar}\\\textbf{merge}\\norm-matched,\\no training};
\node[final] (b1) at (pt.center |- sft2.center) {\textbf{\basil{} 1B}\\[1pt]Rhine-AI/basil-1b};

\node[final, below=0.8cm of b1] (tsd) {\textbf{\basil{} 1B-TSD}\\[1pt]Rhine-AI/basil-1b-tsd};

\draw[arr] (init) -- (pt);
\draw[arr] (pt) -- (sft);
\draw[arr] (sft) -- (stem);
\draw[arr] (stem) -- (rl1);
\draw[arr] (rl1) -- (sft2);
\foreach \e in {emath, ecode, estem} {
  \draw[arr] (sft2.west) -- (\e.east);
  \draw[arr] (\e.west) -- (merge.east);
}
\draw[arr] (merge) -- (b1);
\draw[arr] (b1) -- node[lab, right, align=left] {5. Temporal\\self-distillation} (tsd);
\end{tikzpicture}
  \caption{\textbf{How \basil{} 1B was made.} The first three stages produce the base checkpoint, \ckSFT{}.
  Post-training starts from \ckSFT{}: a short warm-up RL stage on GSM8K, a dual-mode SFT on verified math, code and STEM data, three domain RL experts trained in parallel, and a norm-matched SVD merge of the experts, which gives \basil{} 1B.
  Temporal self-distillation (TSD) of \basil{} 1B gives \basil{} 1B-TSD.
  Clipped GDSD is our variant of GDSD \citep{tang2026gdsd} (\cref{sec:rl}); TSD follows \citet{xu2026tsd} (\cref{sec:tsd}).}
  \label{fig:pipeline}
\end{figure}

\basil{} is a block diffusion language model: it writes text in blocks of 32 tokens, left to right, and fills each block by iterative denoising conditioned on everything written before. \Cref{tab:card} summarises the released model and \cref{fig:pipeline} shows the whole training pipeline.
Within a block, generation starts from tokens drawn uniformly from the vocabulary, and the decoder commits the positions the model is most confident about, one or several per forward pass (\cref{sec:decoding}).

Training consists of pretraining and supervised fine-tuning, followed by reinforcement learning and a merge of domain experts.
Pretraining covers 43.7B tokens of synthetic mathematics, web text and code in a single pass, with the learning rate decayed linearly to zero over the last 19\% of steps.
Supervised fine-tuning then runs at constant learning rate on 35B tokens of a reasoning mixture.
Instead of decaying on the rest of that mixture, which made the model imitate the hesitant openings of long distilled traces ("Okay, let me see...") and repeat itself until it ran out of tokens (\cref{sec:decay}), we decay on a new mixture of short verified solutions and science questions for another 9.5B tokens.
The result is the base checkpoint, \ckSFT{}.
Post-training starts from \ckSFT{}: a short warm-up RL stage on GSM8K to increase pass@$k$, a dual-mode SFT on 40.4k verified math, code and STEM examples in think and no-think mode, and three domain RL experts for math, code and STEM, trained in parallel and combined by a norm-matched SVD merge.
Both reinforcement-learning stages use Clipped GDSD, our variant for uniform-state diffusion of GDSD \citep{tang2026gdsd}, a reinforcement-learning method for diffusion language models that scores completions by their ELBO (\cref{sec:rl}).
The merge is \basil{}~1B.
Temporal self-distillation (TSD) \citep{xu2026tsd} of \basil{}~1B gives \basil{}~1B-TSD: it trains the model to predict, from an earlier and noisier state of its own decoding, what it will commit later, so that it can commit several tokens per forward pass and decode faster (\cref{sec:tsd}).

\begin{figure}[t]
  \centering
  \includegraphics[width=\linewidth]{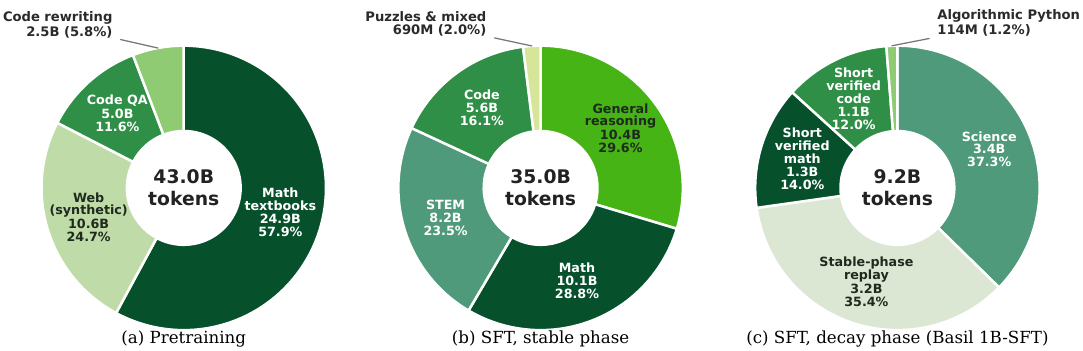}
  \caption{\textbf{Training data composition.} (a) Pretraining is one pass over four synthetic Nemotron sources, more than half of it mathematics textbooks.
  (b) The stable, constant-learning-rate phase of fine-tuning trains on 35.0B tokens from 26 sources, grouped by domain (\cref{app:sft-data}); ``general reasoning'' is pleias-synth, and ``puzzles \& mixed'' is Reasoning Gym and SYNTHETIC-2.
  (c) The decay phase of fine-tuning adds Nemotron science data to the short-solution mixture, half of which is replay of the stable-phase data with long traces removed.
  Panel (c) holds 9.16B tokens: 5.74B of the short-solution mixture and 3.42B of science.}
  \label{fig:mixtures}
\end{figure}

\Cref{fig:mixtures} shows the training mixture of each stage: pretraining, the stable phase of fine-tuning and its decay phase.
We specialise the data as training proceeds: pretraining is dominated by synthetic mathematics, the stable phase of SFT spreads across general reasoning, mathematics, STEM and code, and the decay phase pairs short verified solutions with science.

We also report the negative results we ran into while training \basil{} (\cref{sec:analysis}), as they may be useful to others training diffusion language models on a limited budget.

\begin{table}[t]
  \centering
  \caption{\textbf{\basil{} 1B at a glance.}}
  \label{tab:card}
  \small
  \begin{tabularx}{\linewidth}{@{}lX@{}}
    \toprule
    Parameters & 1,000,251,648 (731.8M excluding the untied embedding and output head) \\
    Model type & Uniform-state (DUO) block diffusion, block size 32 \\
    Backbone & Diffusion transformer, 14 blocks, width 2048, 32 heads; blocks 2--6 looped
               (1--4 times in training, 4 at inference) \\
    Context & 4,096 tokens in pretraining, 16,384 in fine-tuning \\
    Tokenizer & In-house byte-level BPE, 65,536 entries, trained on our pretraining corpus \\
    Initialisation & Random \\
    Training tokens & $\approx$89.0B: 43.7B pretraining, 35.8B fine-tuning, 9.5B decay;
                      then reinforcement learning on 48K problems \\
    Compute & $\approx2.0\times10^{21}$ FLOPs and $\approx$1,900 GPU-hours in total: $\approx$1,500
              for pretraining and fine-tuning and $\approx$400 for post-training, on NVIDIA H200
              GPUs \\
    Post-training & Grade-school math RL, dual-mode SFT, three domain RL experts (Clipped GDSD \citep{tang2026gdsd}), SVD
                    polar merge; temporal self-distillation (TSD) \citep{xu2026tsd} for \basil{}~1B-TSD \\
    Decoding & Confidence-ordered, one or several tokens per pass; up to 1,302 tokens/s
               (\basil{}~1B) and 1,419 tokens/s (\basil{}~1B-TSD) on one H200. ``Think'' and
               ``no-think'' modes \\
    Checkpoints & \texttt{Rhine-AI/basil-1b}, \texttt{Rhine-AI/basil-1b-tsd} \\
    Licence & Apache 2.0 \\
    \bottomrule
  \end{tabularx}
\end{table}

\section{Model}
\label{sec:model}
\subsection{Backbone}
\label{sec:backbone}
\begin{wraptable}{r}{0.47\linewidth}
  \vspace{-1.1cm}
  \centering
  \caption{\textbf{Architecture.}}
  \label{tab:arch}
  \footnotesize
  \setlength{\tabcolsep}{3pt}
  \begin{tabular}{@{}lr@{}}
    \toprule
    \multicolumn{2}{@{}l}{\textbf{Configuration}} \\
    \midrule
    Stored blocks       & 14 \\
    Width / heads       & 2048 / 32 (head dim 64) \\
    KV heads            & 32 (no GQA) \\
    Feed-forward        & GELU, 8192, with biases \\
    Normalisation       & LayerNorm, gain only \\
    Positions           & RoPE, base $5\times10^5$ \\
    Looped blocks       & 2--6 (5 of 14) \\
    Loops $S$           & $\mathcal{U}\{1..4\}$ train, 4 test \\
    Vocabulary          & 65,536 \\
    \midrule
    \multicolumn{2}{@{}l}{\textbf{Parameters}} \\
    \midrule
    Feed-forward (14 blocks)  & 469.9M \\
    Attention QKV             & 176.2M \\
    Attention output          & 58.7M \\
    adaLN modulation          & 22.2M \\
    Token embedding           & 134.2M \\
    Output head (untied)      & 134.2M \\
    Loop write (loopholing)   & 4.2M \\
    Norms, time MLP           & 0.6M \\
    \textbf{Total}            & \textbf{1,000.3M} \\
    \bottomrule
  \end{tabular}
  \vspace{-0.5\baselineskip}
\end{wraptable}
\basil{}'s denoiser is a diffusion transformer \citep{peebles2023dit} with 14 blocks of width 2048 (\cref{tab:arch}).
Each block has 32 attention heads of dimension 64 with full multi-head attention (no grouped keys and values), a fused bias-free QKV projection, and a two-matrix GELU feed-forward layer of width 8192. Normalisation is pre-norm LayerNorm with a learnable gain and no bias.
Positions are encoded with rotary embeddings \citep{su2024rope} with base 500,000, which we keep fixed across all stages so that the model does not need to adapt when the context grows from 4K to 16K tokens \citep{grattafiori2024llama3}.
The token embedding and the output head are untied and hold 134M parameters each; the head is weight-decayed while the embedding is not.
The noise level enters every block through adaptive LayerNorm: a small time embedding (dimension 128) produces a shift, scale and gate for both the attention and feed-forward sublayers, and for the final norm.
These modulation weights are zero-initialised, as is the output head, so that every block starts as the identity.
We chose a wide and shallow network (2048$\times$14) for its throughput on our hardware, and we increase its effective depth by looping part of it (\cref{sec:loops}).

\subsection{Looped depth and loopholing}
\label{sec:loops}

Two additions give \basil{} more computation per token than its parameter count suggests.

\paragraph{Looped depth.} Following recurrent-depth models and the Huginn architecture \citep{geiping2025huginn}, we split the 14 blocks into a two-block prelude, a five-block recurrent core (blocks 2--6) and a seven-block coda.
The core is applied $S$ times.
Its state is initialised with noise, and the prelude's output is injected again at every iteration.
During training we draw $S\sim\mathcal{U}\{1,\dots,4\}$ once per micro-batch and with the same value on every GPU, so that all ranks run the same depth and stay in lockstep; the expected executed depth is 21.5 blocks.
At inference we use $S=4$, so each forward pass runs 29 blocks.
Each loop also writes its own keys and values, so the key-value cache grows with depth; keeping only those of the last loop halves it at almost no cost in accuracy (\cref{sec:analysis-loops}).

Recurrent-depth language models are usually trained with many more iterations than they need at inference, and with backpropagation truncated to the last few of them \citep{geiping2025huginn,prairie2026parcae}.
Yet their test-time gains plateau near the mean training depth, and truncation hurts extrapolation to other depths \citep{prairie2026parcae}.
We therefore train up to exactly the inference depth and backpropagate through every iteration of the core, without truncation.
At our scale this is affordable: the activations of all iterations fit in memory without activation checkpointing.
Because training covers every depth from one to four, the same weights can run at any of them, and more loops consistently help: the validation loss after fine-tuning is 0.844 with four loops and 0.957 with one (\cref{sec:analysis-loops}).
Further details are in \cref{app:loops}.

\paragraph{Loopholing.} A denoiser that commits one token per pass discards everything it computed about the positions it did not commit.
Loopholing \citep{loopholing2025} keeps that information: the last hidden state of the previous denoising pass is normalised and added to the input of the noisy stream, a form of latent self-conditioning \citep{chen2023analogbits}.
Training has no earlier pass to take a latent from, so each micro-batch runs through the model twice: a first pass without gradients produces the latent, and the second pass, which uses it as conditioning, is the one that is trained.
Each row reads the latent with probability 0.9 and a zero latent otherwise.
At inference, each pass within a block reads the latent of the pass before it.
Once a block is complete, its tokens are re-encoded as clean context and the latent is discarded, so only committed tokens cross a block boundary, as in an autoregressive model.

We normalise the latent with a LayerNorm that has no bias, so that a zero latent adds exactly nothing, as in the self-conditioning module of DiffusionGemma \citep{diffusiongemma2026}.

\subsection{Uniform-state block diffusion}
\label{sec:objective}

\paragraph{Block factorisation.} \basil{} factorises a sequence $x$ into blocks $x^{1},\dots,x^{K}$ of $B=32$ tokens and models them autoregressively,
\begin{equation}
  p_\theta(x) = \prod_{k=1}^{K} p_\theta\!\left(x^{k} \mid x^{<k}\right),
  \label{eq:blocks}
\end{equation}
where each conditional is a discrete diffusion model over the $B$ tokens of block $k$ \citep{arriola2025bd3}.
This keeps the parallel, bidirectional refinement of diffusion inside a block while allowing variable-length generation and key-value caching across blocks, as in BD3-LM, BlockGen and DiffusionGemma \citep{arriola2025bd3,deschenaux2026blockgen,diffusiongemma2026}.
LLaDA2.0, Nemotron-Labs-Diffusion and Sigma also generate in blocks of 32 tokens \citep{bie2025llada20,fu2026nld,yang2026sigma}.
Blocks of this size leave room for the decoders of \cref{sec:inference} to commit several tokens per pass, while keeping each block short enough to be committed to the key-value cache often; we did not compare other block sizes at this scale.

\paragraph{Uniform-state corruption.} Most diffusion language models corrupt tokens by replacing them with a \texttt{[MASK]} token.
\basil{} instead uses uniform-state diffusion \citep{austin2021d3pm,sahoo2025duo}: at noise level $t\in[0,1]$ each token keeps its value with probability $\alpha_t$ and is otherwise replaced by a token drawn uniformly from the whole vocabulary $\mathcal{V}$,
\begin{equation}
  q(x_t \mid x_0) = \alpha_t\, \mathbf{e}_{x_0} + (1-\alpha_t)\, \tfrac{1}{|\mathcal{V}|}\mathbf{1},
  \qquad \alpha_t = \varepsilon + (1-\varepsilon)(1-t),\quad \varepsilon=10^{-3}.
  \label{eq:forward}
\end{equation}
Every position always holds a real token, so a committed token is conditioned on a fully populated block, and the model is trained to recognise and denoise wrong tokens instead of only filling masks.
We train with the DUO ELBO \citep{sahoo2025duo}, computed exactly by a fused linear-plus-loss kernel, and average it over scored tokens.
\Cref{app:loss} gives the per-token term as implemented.

\paragraph{Training layout.} Each training row holds the clean sequence and its noised copy side by side, $[x_0 ; x_t]$, so that one forward pass trains every block at once \citep{arriola2025bd3}.
The attention mask lets clean tokens attend block-causally to clean tokens, noisy tokens attend bidirectionally within their own block and to clean tokens of strictly earlier blocks, and no token attend across documents.
Documents are packed starting at multiples of the block size, and positions restart at each document.
We draw one noise level per block.
Within a micro-batch the levels share one uniform random offset and are spaced evenly over $[0,1]$, the low-discrepancy sampler of MDLM \citep{sahoo2024mdlm}, which lowers the variance of the loss.
We condition the network on $\sigma=-\log\alpha_t$: one value for the clean stream ($\sigma=0$) and one per noisy block.

\paragraph{What is scored.} In pretraining the loss covers every token, including the end-of-text token.
In fine-tuning the scored target opens with \texttt{<think>}: we score the reasoning together with its think tags, the answer, the end-of-turn token \texttt{<|im\_end|>}, and the padding that fills the answer's last block.
In no-think rows the empty think block is part of the context, and only the answer is scored.
The prompt and the padding at the end of a row are never scored.
Tokens outside the scored set are neither corrupted nor scored ($\alpha=1$), so the prompt always appears clean.
Scoring the padding in the last block teaches the model to stop: at inference \texttt{<|im\_end|>} ends generation, and no special treatment of end-of-sequence confidence is needed.

\subsection{Decoding}
\label{sec:decoding}

\paragraph{Stepwise decoding.} \basil{} generates its output block by block, left to right.
Each block of 32 tokens starts as uniform noise.
At every forward pass the model predicts all open positions of the block; we commit the position whose top-1 probability is highest and leave the rest open, to be predicted again at the next pass with the loopholing latent carried over.
When every position is committed, the block enters the key-value cache as clean context and the next block begins.
Generation stops at \texttt{<|im\_end|>} or when the token budget runs out.
We call this \emph{stepwise} decoding: it commits one token per forward pass, so a block takes 32 passes, or fewer if the answer ends inside it.
Decoding is greedy, at temperature zero: each committed token is the most probable one at its position.
Committing the most confident position first follows the confidence-based order of MaskGIT \citep{chang2022maskgit} and the low-confidence remasking of LLaDA \citep{nie2025llada}.

\paragraph{Think and no-think modes.} In think mode the assistant turn is left empty: the model opens a reasoning block, reasons, closes it and answers.
In no-think mode we pre-fill the turn with an empty reasoning block, \texttt{<think></think>}, and the model answers directly.
Without the pre-fill \basil{} always reasons; it never learned to skip reasoning on its own (\cref{sec:sft}).

\paragraph{Faster decoders.} Stepwise decoding is the most accurate setting, and we use it for the analyses of \cref{sec:posttraining,sec:analysis}, as other reports on diffusion models do for their headline results \citep{ye2025dream}.
It is also the slowest: it needs as many forward passes as an autoregressive model of the same size, whereas the appeal of diffusion is that it can commit several tokens per pass.
For the released models we built four self-speculative decoders that commit several tokens per pass: Lossless Speculative (LS), Order-Free (OF), Gated Order-Free (GOF) and Entropy-Bounded Speculative (EBS).
Stepwise decoding is our quality reference and the setting closest to how other diffusion models are evaluated; in use, \basil{} is meant to run with these faster decoders.
\Cref{sec:analysis-eb} describes them, and \cref{sec:decoder-speed} reports their accuracy and speed (\cref{tab:decoders,fig:decoders}).
\section{Pretraining}
\label{sec:pretraining}

\subsection{Tokenizer}
\label{sec:tokenizer}

We trained our own tokenizer, so that its vocabulary would match the mathematics and code-heavy data it serves.
It is a byte-level BPE with 65,536 entries: 256 bytes, 19 special tokens and 65,261 merges.
The tokenizer is trained on 11.4\,GB of text (2.65M documents) sampled from our pretraining and fine-tuning sources: 50\% mathematics, 31\% general text and 19\% code, the code including StarCoderData in 16 languages.
There is no Unicode normalisation and every one of the 256 byte values is a token, so any input can be encoded, and decoding gives back exactly the original bytes.

\paragraph{Special tokens.} \Cref{tab:special-tokens} lists the 19 special tokens.
\texttt{<|endoftext|>} ends and separates documents and serves as end-of-sequence; there is no beginning-of-sequence token.
The chat template is ChatML, with \texttt{<think>} and \texttt{</think>} delimiting the reasoning.
The tool-call, fill-in-the-middle and reserved tokens are not used by any of our training data; they leave room for tool use or code infilling in later stages without changing the vocabulary.
Document text is always encoded without control tokens, which enter only by id, so a literal \texttt{<|im\_end|>} or \texttt{<think>} inside a document is tokenized as ordinary characters and is never mistaken for markup.

\begin{table}[t]
  \centering
  \caption{\textbf{Special tokens} of the tokenizer (ids 0--18).}
  \label{tab:special-tokens}
  \small
  \begin{tabular}{@{}rll@{}}
    \toprule
    Id & Token & Use \\
    \midrule
    0      & \texttt{<|endoftext|>} & end of document \\
    1      & \texttt{<|pad|>} & row padding; padding of an answer's last block \\
    2, 3   & \texttt{<|im\_start|>}, \texttt{<|im\_end|>} & ChatML turns \\
    4, 5   & \texttt{<think>}, \texttt{</think>} & reasoning block \\
    6--9   & \texttt{<tool\_call>}, \texttt{</tool\_call>}, & tool use (unused) \\
           & \texttt{<tool\_response>}, \texttt{</tool\_response>} & \\
    10--12 & \texttt{<|fim\_prefix|>}, \texttt{<|fim\_middle|>}, & fill-in-the-middle (unused) \\
           & \texttt{<|fim\_suffix|>} & \\
    13--18 & \texttt{<|reserved\_0|>} \dots\ \texttt{<|reserved\_5|>} & reserved \\
    \bottomrule
  \end{tabular}
\end{table}

\paragraph{Digits.} Every digit is its own token (e.g.\ \texttt{2024} becomes \texttt{2 0 2 4}), and no vocabulary entry holds more than one digit.
The same digit therefore always maps to the same token, whatever its place in a number, which keeps arithmetic uniform across magnitudes.
PaLM \citep{chowdhery2022palm}, LLaMA \citep{touvron2023llama}, Gemma~3 \citep{gemma3} and Qwen3 \citep{qwen3} split digits in the same way, whereas GPT-4o's o200k vocabulary, Llama~3 \citep{grattafiori2024llama3} and DeepSeek-V3 \citep{deepseekv3} group up to three digits per token.
Single digits cost some compression on number-heavy text (\cref{tab:compression}).

\paragraph{Pre-tokenisation.} For code, words are split as in o200k: \texttt{camelCase} becomes \texttt{camel} and \texttt{Case}, and English contractions stay attached.
Line breaks follow stricter rules.
\citet{meister2026tokeval,meister2026codetok} found that tokens fusing a line break with punctuation (such as \texttt{);\textbackslash n}) or with the next line's indentation can hurt code models, so in \basil{}'s tokenizer a line break may join only the spaces or tabs before it.
All 43 vocabulary entries that contain a line break are therefore pure whitespace, at some cost in compression on code (see below).

\begin{wraptable}{r}{0.5\linewidth}
  \vspace{-0.82cm}
  \centering
  \caption{\textbf{Compression} on held-out text, in bytes per token (higher is better); best per column in bold.}
  \label{tab:compression}
  \footnotesize
  \setlength{\tabcolsep}{3pt}
  \begin{tabular}{@{}lrcccc@{}}
    \toprule
    Tokenizer & Vocab. & All & Math & Code & English \\
    \midrule
    \basil{} (ours)  & 65k  & 3.473 & 3.483 & 3.642 & 3.281 \\
    Qwen3            & 151k & 3.527 & 3.367 & 3.949 & 3.297 \\
    o200k            & 200k & \textbf{3.642} & 3.484 & \textbf{4.004} & 3.460 \\
    DeepSeek-V3      & 128k & 3.635 & \textbf{3.562} & 3.865 & \textbf{3.474} \\
    \bottomrule
  \end{tabular}
  \vspace{-0.5\baselineskip}
\end{wraptable}
\paragraph{Compression.} \Cref{tab:compression} compares the tokenizer with reference tokenizers on 33,075 held-out documents from 14 sources in three domains: five of code, five of mathematics and four of general English.
On mathematics it encodes 3.4\% more text per token than Qwen3, the other single-digit tokenizer, with less than half its vocabulary, and as much as o200k with a third of its vocabulary.
DeepSeek-V3 is about 2\% ahead on mathematics, mostly because it groups digits in threes.
On general English it matches Qwen3 and trails o200k and DeepSeek-V3.
On code it is about 8\% behind Qwen3, and 13\% behind on the multi-language StarCoderData.
This is the expected cost of the line-break handling above, which gives up the punctuation-plus-line-break tokens that other tokenizers use to compress code, and of a smaller vocabulary in which code is 19\% of the training text.
All held-out documents round-trip exactly.

\subsection{Data}
\label{sec:pt-data}

\basil{} is pretrained from scratch on 43.0B tokens from three of NVIDIA's Nemotron datasets (\cref{tab:pt-data} and \cref{fig:mixtures}a): the synthetic mathematics textbooks of Nemotron-Pretraining-Specialized-v1 and two synthetic parts of Nemotron-Pretraining-Code-v2, both released with Nemotron~3 Nano \citep{nvidia2025nano3}, and the high-quality synthetic English part of Nemotron-CC-v2, released with Nemotron Nano~2 \citep{nvidia2025nano2} as a follow-up to Nemotron-CC \citep{su2025nemotroncc}.
Synthetic mathematics textbooks make up 58\% of the tokens, synthetic English web text 25\%, and code the remaining 17\%, as question--answer pairs and as rewritten source files.
The mixture is narrow on purpose.
The model is meant to reason about mathematics and code, and a budget of 43B tokens leaves little room for anything else.
We did not search over the proportions; they follow from what each source could supply and from the number of tokens we planned to train on.

By the compute-optimal rule of about 20 tokens per parameter \citep{hoffmann2022chinchilla}, the 89B tokens of pretraining and fine-tuning are about 4.5 times more than a 1B model needs.
These are packed tokens; 87.2B of them are document tokens and the rest is padding (\cref{app:compute}).
Like other small models, \basil{} is deliberately trained past that point, because a small model is cheap to run.
Even so, it sees tens of times fewer tokens than the small models we compare it with, several of which also learned from much larger teachers.
Most of \basil{}'s fine-tuning data was written by other models too (\cref{app:sft-data}); what we changed is that the decay replaces long reasoning traces with short ones, checked for correctness where possible (\cref{sec:decay,sec:analysis-teacher}).

Each document is seen once.
Documents are at most 4,096 tokens long and are packed into rows of 8,192 tokens, with attention kept within each document.
Filtering, decontamination and the data order are described in \cref{app:pretraining}.

\begin{table}[t]
  \centering
  \caption{\textbf{Pretraining mixture.} One pass, no repetition; documents of at most 4,096 tokens.
  A further 20M tokens (5M per source) are held out for validation.}
  \label{tab:pt-data}
  \small
  \begin{tabular}{@{}lrrrl@{}}
    \toprule
    Source & Documents & Tokens & Share & Licence \\
    \midrule
    Nemotron pretraining, math textbooks      & 12.86M & 24.90B & 57.9\% & CC BY 4.0 \\
    Nemotron-CC v2, high-quality synthetic (EN) & 14.58M & 10.62B & 24.7\% & NVIDIA data agreement \\
    Nemotron pretraining code v2, QA (capped)   & 7.90M  & 5.00B  & 11.6\% & NVIDIA data agreement \\
    Nemotron pretraining code v2, rewriting (capped) & 2.78M & 2.50B & 5.8\% & NVIDIA data agreement \\
    \midrule
    Total                                     & 38.12M & 43.02B & & \\
    \bottomrule
  \end{tabular}
\end{table}

\subsection{Optimisation}
\label{sec:pt-recipe}

Matrices are trained with Muon \citep{jordan2024muon,liu2025muon} and the remaining parameters with AdamW.
Muon's update is scaled to match AdamW's RMS, so one learning rate serves both.
Each batch holds about one million tokens (128 rows of 8,192), and pretraining runs for 41,700 steps.
\Cref{app:hparams} lists the full configuration.

\paragraph{Learning rate.} The best peak learning rate usually falls as training gets longer.
\citet{bjorck2025lr} fit it as $\eta^*(D)\propto D^{-0.32}$ in the number of training tokens $D$, for autoregressive transformers trained with AdamW.
\basil{} is a looped diffusion model trained with Muon, so we measured the optimum ourselves at 1B and 4B tokens (\cref{app:pretraining}).
It did not fall: it was about $1.7\times10^{-3}$ at 1B tokens and $1.9\times10^{-3}$ at 4B.
The published exponent, applied to the 1B optimum, would predict $5\times10^{-4}$ for our 43B tokens, a value the 4B sweep already argues against.
We trained at $8\times10^{-4}$, below both measured optima, which leaves room for the optimum to fall over a run ten times longer than the second sweep.

\paragraph{Schedule and averaging.} After 2,000 warm-up steps the learning rate stays constant until step 33,940 and then decays linearly to zero over the last 7,760 steps (18.6\% of the run).
The decay continues the constant-rate run from its full state and changes only the schedule.
We keep an exponential moving average of the weights with decay 0.999, and fine-tuning starts from the averaged weights at step 41,700; we did not compare this with starting from the raw weights.
The average is kept, with the same decay, through both phases of fine-tuning, and every fine-tuning checkpoint we evaluate uses the averaged weights.

\section{Reasoning post-training}
\label{sec:posttraining}

After pretraining, \basil{} writes fluent mathematics and code but solves almost no problems: without reasoning it scores 0.0\% on GSM8K and 0.6\% on MATH-500 (\cref{app:trajectory}).
The failure we saw most often during post-training was a missing answer: the model started a plausible chain of thought, fell into a repeated phrase and kept going until the token budget ran out.
Much of this section is about avoiding that failure, and most of the fixes are changes to the data.

Post-training has two parts (\cref{fig:pipeline}).
The first is supervised fine-tuning.
A long stable phase trains on a broad reasoning mixture (\cref{sec:sft}), and a decay phase on short, verified solutions and science data (\cref{sec:decay,sec:stem}) produces the base checkpoint, \ckSFT{}.
The second part starts from \ckSFT{}.
A short warm-up reinforcement-learning stage on GSM8K (\cref{sec:rl}) and a dual-mode fine-tune (\cref{sec:dualsft}) prepare the model for three domain experts (\cref{sec:experts}), and a merge of the experts gives \basil{}~1B (\cref{sec:merge}).
Temporal self-distillation (TSD) of \basil{}~1B gives \basil{}~1B-TSD (\cref{sec:tsd}), and \cref{sec:analysis-eb} describes the decoders that make both models fast.
The data and settings of every stage are in \cref{app:sft-data,app:decay-data,app:posttraining}.

\subsection{Supervised fine-tuning: stable phase}
\label{sec:sft}

The stable phase trains on 35.0B tokens of the SFT mixture, drawn from 26 sources (\cref{fig:mixtures}b and \cref{app:sft-data}).
Three sources account for three quarters of it.
The largest is pleias-synth (30\%), the English part of SYNTH \citep{langlais2026synth}, which pairs short questions with reasoning traces and answers grounded mostly in Wikipedia articles.
NVIDIA's STEM post-training data makes up 23\%.
Violetto-sft (21\%) is our own: we answered the mathematics problems of NVIDIA's Nemotron SFT data with Limite 1B Violetto \citep{violetto2025}, a 1B reasoning model, and kept the generations that finished.
We chose Violetto because its mathematics is very strong for its size (it reports 94.0\% on AIME 2026), so its solutions are of high quality yet stay within reach of a 1B student, and because it is fast enough to answer millions of prompts.
Code adds about 16\%, mostly long R1-style traces \citep{deepseekr1}.
The remainder consists of smaller mathematics and code sets, such as OpenR1-Math, DeepMath, OpenThoughts and KodCode \citep{xu2025kodcode}, and puzzles from Reasoning Gym \citep{stojanovski2025reasoninggym}.

Each example is a ChatML conversation whose assistant turn holds a reasoning block, between \texttt{<think>} and \texttt{</think>}, followed by the answer.
We left-pad each prompt so that \texttt{<think>} opens a new 32-token block, as Sigma does in training \citep{yang2026sigma}; the reasoning then never shares a block with the prompt.
Unlike Sigma, we also left-pad at inference, so generation always starts on a block boundary.
When the data is loaded, 10\% of the rows with reasoning become \emph{no-think} rows.
Their reasoning is replaced by an empty think block, which is given as context, and only the answer is scored.
Reasoning Gym rows always keep their reasoning, because a bare puzzle answer teaches nothing about how to reach it.
The model thus learns both modes but not when to use which, and it reasons unless the prefill closes the think block.

Training starts from the averaged pretraining weights and raises the context to 16,384 tokens directly, without a separate context-extension phase, since the rotary base is already set for long contexts (\cref{sec:backbone}); it keeps the pretraining optimiser, with a constant learning rate of $1.2\times10^{-4}$ and batches of about one million tokens.
All later stages start from this checkpoint.

\subsection{Decay phase on short, verified solutions}
\label{sec:decay}

The data of the decay phase has a large effect on the final model.
Our first decay trial trained for 5,280 steps, while the learning rate fell to zero, on about 5.4B further tokens of the SFT mixture, drawn from the same sources and in the same proportions as the stable phase.
We call the resulting model \ckLong{}, after the long reasoning traces these tokens still contain.
Its GSM8K accuracy was reasonable, but 23\% of its think-mode GSM8K solutions did not finish within 8K tokens.
Most of these failures looked alike.
The model opened in the hesitant style of long distilled traces (``Okay, let me see\dots''), lost track of the problem and started repeating itself.
Long R1-style traces seem to teach a 1B model to sound as if it is deliberating, without the ability to reach an answer.

For the second decay trial we built a mixture of short verified solutions, the short-solution mixture (\cref{app:decay-data}), and call the resulting model \ckShort{}.
About half of the mixture replays the SFT mixture without its code and mathematics traces longer than 4,096 tokens.
The other half is short verified traces: mathematics from OpenMathInstruct-2 \citep{toshniwal2024omi2} and NuminaMath, code from OpenCodeInstruct \citep{ahmad2025opencodeinstruct} and KodCode that passes its tests, and three sets of our own.
The first holds solutions sampled from \ckLong{} itself, kept only if the answer is correct and the reasoning closes within 2K tokens without the word ``wait'', and cut after the line that derives the answer.
The second gives 40\% of the code rows a short plan, written by Qwen3.6-35B-A3B, in the think block, kept only if the code that follows passes its tests.
The third holds verified rewrites of MBPP-style problems.

\ckShort{} is 4 to 15 points better than \ckLong{} on GSM8K, MATH-500, HumanEval and MBPP in both modes, and only 0.8\% of its GSM8K solutions are left unfinished, against 23\% (\cref{tab:decay-ablation}).
The rows without reasoning had to be built with care.
In an earlier version of the mixture, which gave \ckShortZero{}, many of them were made by deleting the reasoning of mathematics rows whose answer was only a boxed number.
The model learned to answer with a bare number, and its no-think accuracy on GSM8K fell to 8.6\% (\cref{sec:analysis-decay}).

\subsection{Adding science (STEM)}
\label{sec:stem}

\ckShort{} knows little science: without reasoning it scores 17.7\% on GPQA-Diamond and 20.5\% on MMLU-Pro (\cref{tab:stages}; from our post-training harness, with two decodes and a stratified sample of 280 MMLU-Pro questions).
We therefore ran a third decay trial, which gives the released models.
It starts again from the end of the stable phase and trains on the short-solution mixture together with NVIDIA's science fine-tuning data (Nemotron SFT science v2), which contributes 3.42B tokens, 37\% of the stage (\cref{fig:mixtures}c).
It runs for 9,070 steps, about 9.5B tokens, with the learning rate falling linearly from $1.2\times10^{-4}$ to zero, and its averaged weights at the end are \ckSFT{}.

Without reasoning, \ckSFT{} scores 27.3\% on GPQA-Diamond and 24.4\% on MMLU-Pro, 9.6 and 3.9 points more than \ckShort{}, and its mathematics and code match those of \ckShort{}.
With reasoning it does badly on science: 82\% of its GPQA-Diamond traces and 45\% of its MMLU-Pro traces never close, and its GPQA-Diamond score falls to 6.6\%; lenient scoring, which also reads an answer from a trace that never closes, raises it only to 7.6\%.
\ckShort{} already looped on these questions, with 61\% of its GPQA-Diamond traces left open, and the long traces of the science data made this worse.
Post-training recovers most of the loss: the science mean over both modes rises from 19.5\% for \ckSFT{} to 25.3\% for \basil{}~1B (\cref{tab:post}).

\subsection{Warm-up reinforcement learning on GSM8K}
\label{sec:rl}

The second part of post-training starts from \ckSFT{} with reinforcement learning.
We use Clipped GDSD, our variant of GDSD \citep{tang2026gdsd} for uniform-state DUO models.
A diffusion model cannot compute the exact log-likelihood of its own samples, so GDSD scores a completion $i$ of $n_i$ tokens by its DUO evidence lower bound $S_\theta$ at a sampled noise level.
The difference $d_{i,m}=S_\theta-S_{\text{old}}$ between the current and the rollout policy, both evaluated on the same noise draw $m$, takes the place of the log-probability ratio, and the loss regresses the clipped difference onto the advantage $A_i$:
\begin{equation}
  \mathcal{L}_{\text{PG}}(\theta)=\frac{1}{N}\sum_{i,m}\Bigl(\frac{\operatorname{clamp}(d_{i,m},\,\ell_i,\,u_i)}{n_{\text{scored}}}-\psi A_i\Bigr)^2,
  \qquad \ell_i=\tfrac{n_i}{200}\ln(1-\epsilon),\quad u_i=\tfrac{n_i}{200}\ln(1+\epsilon),
  \label{eq:gdsd}
\end{equation}
with $\epsilon=0.2$, $\psi=34.4$ and $n_{\text{scored}}=100$, where $N$ is the number of terms.
Since $S_\theta$ sums over all completion tokens, $d_{i,m}$ grows with the length of the completion, so the clip band grows with $n_i$ too; otherwise long completions would reach the clip limits before short ones.
The advantage $A_i$ is the rollout's reward minus the mean reward of the other rollouts of the same prompt.
A per-token penalty with weight $\beta=0.167$ keeps the policy close to a frozen reference (\cref{app:posttraining}).

\begin{wrapfigure}{r}{0.5\linewidth}
  \vspace{-0.8\baselineskip}
  \centering
  \includegraphics{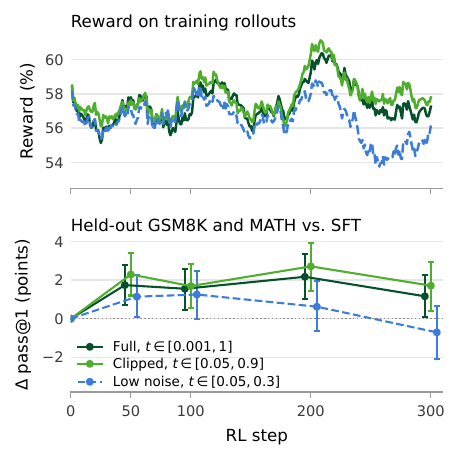}
  \caption{\textbf{Noise range of the ELBO in Clipped GDSD.} Three 300-step runs from \ckSFT{} (64 prompts, eight rollouts, 512 tokens) that differ only in the noise range.
  Top: training reward, averaged over 25 steps.
  Bottom: change in pass@1 on 1,000 held-out problems, with 95\% bootstrap intervals.}
  \label{fig:rlnoise}
  \vspace{-0.6\baselineskip}
\end{wrapfigure}
The setting that decided whether training worked was the range of noise levels at which the ELBO is estimated.
The reference recipe uses only low noise levels, $t\in[0.05,0.3]$.
With that range, the pass rate on a small set of training problems moved between 42\% and 50\% without a clear trend.
Over the full range, $t\in[0.001,1]$, the same pass rate rose from 42\% to 97\%.
Our explanation is that the decoder commits tokens from fully noised blocks, so the score has to cover high noise levels to shape the decisions the decoder actually takes.

A controlled comparison confirms this (\cref{fig:rlnoise}).
We ran three 300-step runs from \ckSFT{} that differ only in the noise range and evaluated each on 1,000 held-out problems, 500 from GSM8K and 500 from MATH, with eight samples per problem.
The full range and a range clipped at both ends, $t\in[0.05,0.9]$, both improve pass@1 at every checkpoint, by 1.2 and 1.7 points after 300 steps; the clipped range is ahead at every checkpoint, but by less than the width of the intervals.
The low-noise range gains at first and then falls back: after 300 steps it is 0.7 points below \ckSFT{}, 77\% of its held-out traces close against 88\% before training, and its mean completion has grown from 237 to 284 tokens.

The stage trains on the 6,973 problems of the GSM8K training set with a 512-token budget for 54 steps.
As in DAPO \citep{yu2025dapo}, it drops prompts whose rollouts are all right or all wrong.
It takes 3.6 hours on eight H200 GPUs and raises think-mode accuracy from 67.6\% to 74.1\% on GSM8K and from 37.4\% to 40.0\% on MATH-500 (\cref{tab:post}).
With 16 samples per MATH-500 problem at temperature 0.2, pass@1 rises from 37.5\% to 39.9\% and pass@16 from 69.0\% to 70.6\%; on the GSM8K training prompts, pass@1 rises from 59.0\% to 66.7\% over the 54 steps.

\subsection{Dual-mode supervised fine-tuning}
\label{sec:dualsft}

The warm-up stage trains on grade-school word problems only, and it costs the model elsewhere: the science mean falls from 19.5\% to 14.6\%, and the ELBO on a 130K-token sample of pretraining data rises from 1.660 to 1.760 (\cref{tab:post}).
It also leaves whole areas of mathematics out of reach: afterwards, about half of the MATH-500 problems in precalculus and intermediate algebra, and 27 to 37\% of those in geometry, number theory and counting, have no correct answer among 16 samples, so reinforcement learning receives no signal from them (\cref{tab:subjects}).
The next stage widens the model again with a supervised fine-tune on 40,400 verified examples, in both modes, with and without reasoning, hence its name.
Of these, 32,400 were written by Sigma-8B-instruct \citep{yang2026sigma}, a continuous diffusion model, prompted for brief reasoning before its answer, with part of the mathematics prompts chosen from these weak subjects: 22,635 mathematics solutions, 5,159 Python solutions and 4,606 answers to science multiple-choice questions.
We keep a solution only if its final answer is correct or its code passes the problem's tests.
The code and science examples serve in both modes, once with their reasoning and once without it.
For mathematics without reasoning we add 8,000 short worked solutions from OpenMathInstruct-2 \citep{toshniwal2024omi2} and NuminaMath, and about three draws in four are in think mode (\cref{tab:dualsft}).
The fine-tune trains a LoRA adapter with the DUO ELBO as the loss, and we interpolate the result with the checkpoint it started from, $\theta=\theta_{1}+0.75\,(\theta_{\text{SFT}}-\theta_{1})$, with the weight 0.75 chosen by a small sweep of interpolation weights between the two checkpoints.
The interpolated checkpoint, \ckDual{}, reaches 44.5\% on MATH-500 and 71.5\% on GSM8K in think mode and 24.1\% on the science mean, and its pretraining ELBO returns to 1.681, the lowest of any post-trained checkpoint.
\ckDual{} is the starting point of the domain experts and the reference point of their merge.

\subsection{Domain experts}
\label{sec:experts}

From \ckDual{} we train three experts in parallel, each trained with Clipped GDSD on problems of one domain only: mathematics problems for the math expert, programming problems checked by tests for the code expert, and multiple-choice science questions for the science expert (\cref{app:posttraining}).
We train separate experts rather than one run with all three rewards, as in the post-training of K2-Horizon \citep{k2horizon2026}.
The domains differ in the answer length they need, 2,048 tokens for mathematics, 1,536 for code and 1,024 for science, and in how the reward is checked: by the final answer, by execution tests or by the chosen option.
Separate runs let us set the budget and schedule of each domain and rerun one domain without the others.
We did not compare against a single run on the mixed data; for autoregressive models, such a run can match separate experts and a merge at a lower cost \citep{wang2026mixmerge}.
The math expert uses 15,106 problems from NuminaMath, MATH, GSM8K and DAPO-Math.
The code expert trains in two stages on problems with execution tests from KodCode-V1, TACO, APPS, LeetCode and AceCode-87K, none of which has an exact or 8-gram overlap with the HumanEval and MBPP test problems.
The science expert uses 12,100 multiple-choice questions from the auxiliary training set of MMLU, SciQ and ARC-Challenge.

Each expert improves on \ckDual{} in its own domain and gives up some ground elsewhere (\cref{tab:post}).
The math expert reaches 49.7\% on MATH-500 and 74.7\% on GSM8K, but its science mean falls from 24.1\% to 22.9\%.
The code expert raises the mean of HumanEval and MBPP from 36.6\% to 38.8\%, while its mathematics scores drop and its pretraining ELBO rises the most, to 1.948.
The science expert raises the mean of GPQA-Diamond and MMLU-Pro from 24.1\% to 25.5\% and loses 1.7 points on MATH-500 in think mode.

\subsection{Merging the experts}
\label{sec:merge}

Each expert equals \ckDual{} plus a task vector \citep{ilharco2023taskarith}, $\tau_e=\theta_e-\theta_{\mathrm{D}}$ for $e\in\{\mathrm{math},\mathrm{code},\mathrm{sci}\}$, and task vectors can be combined without further training \citep{wortsman2022soups,yadav2023ties,gargiulo2025tsv}.
Adding the three task vectors with unit weights, $\theta=\theta_{\mathrm{D}}+\sum_e\tau_e$, gives a broken model: MATH-500 falls to 25.6\%, half of the reasoning traces never close, and the science mean drops to 14.3\% (\cref{tab:post}).
The main cause is the size of the summed update.
The three task vectors point in somewhat similar directions, so their sum is about twice as large as any one of them: 2.01 times the norm of the math expert's update in the 67 tensors that control the loop and the noise conditioning (2.7\% of the parameters: the adaptive-norm modulation, the loop write, the loopholing norm, the noise-level map and the LayerNorm gains), 1.94 times in the 30 tensors of the looped blocks and 1.90 times in the rest of the model, with mean pairwise cosines of 0.16, 0.14 and 0.10.
An update this large already breaks a single pass.
Run with one loop instead of four, the naive sum scores 9.8\% on MATH-500 and 27.8\% on GSM8K, and extra loops recover only part of the loss, to 24.2\% and 54.4\% with four loops, against 46.5\% and 72.4\% for \basil{}~1B under the same budgets (\cref{tab:decoders-full}).

Our merge treats these tensors separately and builds on task singular vectors \citep{gargiulo2025tsv}.
The 67 control tensors receive the math expert's update alone, scaled by 0.95, instead of the sum of three updates.
For each of the 56 two-dimensional matrices of the backbone, the full rank of the matrix is split between the experts, 55\% for mathematics, 35\% for code and 10\% for science, using the singular value decomposition of each task vector.
The combined left and right singular vectors are then orthogonalised (a polar step) so that the experts' directions do not interfere, and the task vectors are weighted 1.0, 0.55 and 0.30.
The rank split and the weights follow the priority we gave the domains, mathematics first, and were set with quick evaluations on small problem sets.
Finally, each merged update is rescaled to 0.95 times the Frobenius norm of the math expert's update to the same tensor.
For a matrix of the backbone, with $U_eS_eV_e^{\top}$ the truncated singular value decomposition of $\tau_e$ at rank $r_e$, where $r_{\mathrm{math}}$, $r_{\mathrm{code}}$ and $r_{\mathrm{sci}}$ are 55\%, 35\% and 10\% of $\min(m,n)$ for an $m\times n$ matrix, the merged update before rescaling is
\begin{equation}
  \Delta=\operatorname{polar}\!\big([U_{\mathrm{math}}\;U_{\mathrm{code}}\;U_{\mathrm{sci}}]\big)\,
  \operatorname{diag}\!\big(S_{\mathrm{math}},\,0.55\,S_{\mathrm{code}},\,0.30\,S_{\mathrm{sci}}\big)\,
  \operatorname{polar}\!\big([V_{\mathrm{math}}\;V_{\mathrm{code}}\;V_{\mathrm{sci}}]\big)^{\!\top},
  \label{eq:merge}
\end{equation}
where $\operatorname{polar}(A)=A\,(A^{\top}A)^{-1/2}$ is the matrix with orthonormal columns closest to $A$.
A control tensor receives $0.95\,\tau_{\mathrm{math}}$.
The remaining 30 tensors, the token embedding, the output head and 28 feed-forward biases (26.9\% of the parameters), take the weighted average $(\tau_{\mathrm{math}}+0.55\,\tau_{\mathrm{code}}+0.30\,\tau_{\mathrm{sci}})/1.85$, rescaled in the same way.
This keeps the merged model closer to \ckDual{} than the math expert is, at an L2 distance of 0.530 against 0.558.

The merged model is \basil{}~1B.
It scores 47.4\% on MATH-500, where 96.1\% of its reasoning traces close, 73.6\% on GSM8K, 39.5\% on the code mean and 25.3\% on the science mean.
On code it is 0.6 points above the code expert, on science 0.2 points below the science expert, and on MATH-500 2.3 points below the math expert.
Its pretraining ELBO is 1.724, against 2.974 for the naive sum.

To see which parts of the merge matter, we built three simpler merges from the same experts with the same weights, 1.0, 0.55 and 0.30, and rescaled each merged update, tensor by tensor, to 0.95 times the norm of the math expert's update, so that all of them lie at the same L2 distance from \ckDual{} as \basil{}~1B (\cref{tab:mergebase}).
The rescaling does most of the work: weighted task arithmetic with it averages 35.7\% over mathematics, code and science, against 22.3\% for the naive sum.
Resolving interference between the experts adds 1.7 to 2.1 points: our merge reaches 37.4\% and TIES-Merging \citep{yadav2023ties} with the same rescaling 37.8\%, so the two are level.
Giving the 67 control tensors the math update alone adds 0.6 points to our merge, with gains on every think-mode benchmark, but costs 2.1 points on MATH-500 without reasoning.

Which tensors are kept at the math expert's values matters little once the update has the right size (\cref{tab:mergediag}).
We tested this on smaller merges that add 0.20 times the code update to the math expert.
Keeping all 67 control tensors at the math expert's values, only the four that drive the loop, only the 24 inside the looped blocks or only the 43 outside them gives 47.3 to 47.9\% on MATH-500 (four decodes, 2,048 tokens) and 72.1 to 73.1\% on GSM8K, within 0.6 points of one another, less than the difference of about 1 point between two sets of four decodes.
Also keeping the 30 tensors of the looped blocks (20 matrices and 10 biases) at the math expert's values raises MATH-500 with reasoning by 0.7 points and GSM8K by 1.2, but lowers code by 1.2 points and MATH-500 without reasoning by 1.1, so the code update has to reach the looped blocks.
Rescaling each update to the norm of the math expert's update gives the best average of these merges, 37.4\%.

\begin{table}[t]
  \centering
  \caption{\textbf{Simpler merges of the same experts.} Every merge except the naive sum uses the weights 1.0, 0.55 and 0.30 and rescales each merged update to 0.95 times the norm of the math expert's update to the same tensor, which puts it at an L2 distance of 0.530 from \ckDual{}.
  Accuracy (\%) under the protocol of \cref{tab:post}; code is the mean of HumanEval and MBPP and science the mean of GPQA-Diamond and MMLU-Pro, each in both modes.
  Mean is the average of MATH-500 in think mode, code and science.}
  \label{tab:mergebase}
  \small
  \begin{tabular}{@{}lcccccc@{}}
    \toprule
    & \multicolumn{2}{c}{MATH-500} & & & & \\
    \cmidrule(lr){2-3}
    Merge & Think & No think & GSM8K & Code & Science & Mean \\
    \midrule
    Naive sum (unit weights, no rescaling) & 25.6 & 25.4 & 56.0 & 27.1 & 14.3 & 22.3 \\
    Task arithmetic & 45.6 & 42.9 & 72.6 & 38.2 & 23.3 & 35.7 \\
    TIES-Merging & \textbf{47.6} & 41.7 & 72.9 & \textbf{40.3} & \textbf{25.4} & \textbf{37.8} \\
    Ours without the control-tensor rule & 46.7 & \textbf{44.9} & 72.2 & 38.8 & 24.9 & 36.8 \\
    Ours (\basil{}~1B) & 47.4 & 42.8 & \textbf{73.6} & 39.5 & 25.3 & 37.4 \\
    \bottomrule
  \end{tabular}
\end{table}

\begin{table}[t]
  \centering
  \caption{\textbf{What to keep fixed in a smaller merge.} The math expert plus 0.20 times the code update, orthogonalised to it, with some tensors kept at the math expert's values; the naive sum is shown for reference.
  Accuracy (\%) under the protocol of \cref{tab:post}, with MATH-500 in think mode averaged over eight decodes; mean is the average of MATH-500 in think mode, code and science.}
  \label{tab:mergediag}
  \small
  \begin{tabular}{@{}lcccccc@{}}
    \toprule
    & \multicolumn{2}{c}{MATH-500} & & & & \\
    \cmidrule(lr){2-3}
    Merge & Think & No think & GSM8K & Code & Science & Mean \\
    \midrule
    Naive sum of the three experts & 25.6 & 25.4 & 56.0 & 27.1 & 14.3 & 22.3 \\
    67 control tensors kept & 47.9 & \textbf{43.8} & 72.4 & 39.0 & 23.3 & 36.7 \\
    67 control and 30 looped-block tensors kept & 48.6 & 42.7 & \textbf{73.6} & 37.7 & 23.4 & 36.6 \\
    67 control tensors kept, each update rescaled & \textbf{48.7} & 41.8 & 72.3 & \textbf{39.4} & \textbf{24.1} & \textbf{37.4} \\
    \bottomrule
  \end{tabular}
\end{table}

\subsection{Temporal self-distillation}
\label{sec:tsd}
A decoder that commits several tokens in one pass loses accuracy when the model is uncertain about those positions.
Temporal self-distillation (TSD) \citep{xu2026tsd} trains the model to predict, from an earlier and noisier state of its own decoding trajectory, what it will predict later in that trajectory.
We adapt TSD to block diffusion with uniform noise and train only on rewarded trajectories.
We decode \basil{}~1B stepwise on mathematics, code and science prompts, keep the trajectories whose answers are correct and whose reasoning closes, and store for each token the model's top-8 distribution at the step where the token was committed.
For each block, we then sample earlier states of the trajectory and train the model to match the stored distributions at every position that is still open, using a top-8 Jensen--Shannon divergence and a reverse-KL anchor to the frozen \basil{}~1B.

\begin{wraptable}[12]{r}{0.55\linewidth}
  \centering
  \vspace{-0.77cm}

\caption{\textbf{Temporal self-distillation, decoder by decoder.} Mean accuracy (\%), tokens per pass and tokens per second, with the settings of \cref{tab:decoders-full}.}
  \label{tab:tsd}
  \footnotesize
  \setlength{\tabcolsep}{2.5pt}
  \begin{tabular}{@{}lcccccc@{}}
    \toprule
    & \multicolumn{3}{c}{\basil{}~1B} & \multicolumn{3}{c}{\basil{}~1B-TSD} \\
    \cmidrule(lr){2-4}\cmidrule(lr){5-7}
    Decoder & Acc. & Tok/pass & Tok/s & Acc. & Tok/pass & Tok/s \\
    \midrule
    Stepwise       & 49.5 & 0.92 & 394 & 50.1 & 0.91 & 394 \\
    LS             & 49.9 & 2.13 & 651 & 49.4 & 2.16 & 652 \\
    EBS            & 49.6 & 2.33 & 821 & 50.9 & 2.59 & 903 \\
    GOF, no prefix & 49.6 & 3.04 & 958 & 47.8 & 3.42 & 1,063 \\
    GOF            & 48.7 & 3.14 & 1,016 & 47.7 & 3.58 & 1,139 \\
    OF             & 46.4 & 4.08 & 1,152 & 47.8 & 4.30 & 1,227 \\
    \bottomrule
  \end{tabular}
  \vspace{-0.5\baselineskip}
\end{wraptable}

The released \basil{}~1B-TSD trains for 50 steps (\cref{app:posttraining}).
Decoded stepwise, it averages 50.1\% on GSM8K, MATH-500, MBPP and HumanEval in bf16 and 49.1\% in FP8, against 49.5\% and 49.3\% for \basil{}~1B, so over both precisions the distillation costs no accuracy (49.6\% against 49.4\%).
The gain shows with the faster decoders.
Each lossy decoder accepts more tokens per pass on \basil{}~1B-TSD and runs 6 to 12\% faster (\cref{tab:tsd}), and with EBS in bf16 the distilled model averages 50.9\% at 903 tokens per second, against 49.6\% at 821 for \basil{}~1B with the same decoder (\cref{sec:analysis-eb}).

\section{Inference acceleration}
\label{sec:inference}

Stepwise decoding needs as many forward passes as an autoregressive model of the same size, and each pass is more expensive.
We made \basil{} faster in three ways: self-speculative decoders that commit several tokens per pass (\cref{sec:analysis-eb,sec:decoder-speed}), an inference engine that makes each pass cheaper (\cref{sec:engine}), and batched serving (\cref{sec:batching}).

\subsection{Self-speculative decoders}
\label{sec:analysis-eb}

All four decoders are self-speculative: the same model proposes tokens and checks them, so no separate draft model is needed.
From the predictions of a pass, the decoder commits the most confident open position, as stepwise decoding would, and drafts the next $K$ most confident open positions with their most likely tokens.
It then builds a chain of $K$ block states: the $j$-th state has the first $j$ drafted tokens filled in, and the later drafted positions are still noise, so no state sees a token drafted after it.
The next forward pass scores all these states at once, as one batch of at most eight copies of the 32-token block that share the key-value cache of the earlier blocks.
Each drafted token is then checked against the prediction made in the state just before it, under the decoder's acceptance rule.
The longest run of accepted drafts is committed, the first rejected position is opened again, and the same batched pass provides the predictions for the next commit and the next drafts.
The number of tokens committed per pass therefore measures how many drafts survive the check.
The decoders differ in how many positions they draft and in the acceptance rule a drafted token has to pass.
LS is designed to be \emph{lossless}: it accepts only tokens that stepwise decoding would commit, so it changes only the speed, up to one approximation described below.
OF, GOF and EBS are \emph{lossy}: they also accept tokens that stepwise decoding would not commit at that point, which makes them faster but can change the output and its accuracy.
\begin{description}[leftmargin=0pt,itemsep=3pt,topsep=3pt]
  \item[Lossless Speculative (LS).] LS commits the most confident open position, as stepwise decoding would, and drafts the next four most confident positions as a chain of block states, each with one more position filled.
  It adds the states in which two adjacent drafted positions are swapped, so that a near-tie in confidence between two neighbouring positions does not end the chain, and scores all of them, at most eight, in one batched pass.
  It accepts the longest prefix of the chain in which every drafted position and token are the ones the verifier is most confident about.
  Write $s_0$ for the block state after the stepwise commit, $(p_i,v_i)$ for the $i$-th drafted position and token, $s_i$ for the state with the first $i$ of them filled, $\mathcal{O}(s)$ for the open positions of $s$ and $q_\theta(\cdot\mid s)_p$ for the verifier's distribution at position $p$.
  The accepted length is
  \[
    k^\star=\max\Big\{k\le 4:\ (p_i,v_i)=\operatorname*{arg\,max}_{p\in\mathcal{O}(s_{i-1}),\,v\in\mathcal{V}} q_\theta(v\mid s_{i-1})_p\ \text{ for all } i\le k\Big\},
  \]
  and the pass commits $1+k^\star$ tokens.
  This is the greedy acceptance rule of speculative decoding \citep{leviathan2023spec}, applied to the choice of position as well as to the token.
  If the verifier's choice at $s_{k^\star}$ is instead the next drafted pair, $(p_{k^\star+2},v_{k^\star+2})$, and a swapped state for it was scored, LS accepts that pair too, commits $2+k^\star$ tokens and continues from the swapped state.
  The approximation is in the loopholing latent: all states scored in one pass read the latent of the previous pass, whereas stepwise decoding would give each of them the latent of the state just before it, so LS can differ slightly from stepwise decoding.
  \item[Order-Free (OF).] OF drafts eleven positions and accepts a drafted token whenever the verifier predicts the same token at that position, even if another position has meanwhile become more confident.
  It commits about seven tokens per pass but can commit uncertain tokens out of order.
  \item[Gated Order-Free (GOF).] GOF drafts as many positions, from 3 to 11, as there are consecutive open positions with entropy below 1.2 nats.
  It accepts a drafted token if it is the token stepwise decoding would commit there, or if three conditions hold: the verifier predicts the same token, its entropy at that position is at most 0.80 nats, and its top-1 probability is within 0.25 of that of the most confident open position.
  \item[Entropy-Bounded Speculative (EBS).] EBS drafts a chain of one to six positions, adding positions in order of confidence while their summed entropy minus its largest term stays within 1.0 nats.
  It accepts drafts with the same test as LS, the verifier's most confident open position and its most likely token, but adds no swapped states.
  At the first rejection it stops, and the next pass starts from the verifier's prediction in the rejected state.
  Its only departure from stepwise decoding is therefore the free prefix described next.
\end{description}
GOF and EBS begin each pass with a \emph{free prefix}, in the spirit of the entropy-bounded sampler \citep{benhamu2025eb}: up to six positions committed without verification.
Each must have an entropy of at most 0.15 nats, and the summed entropy of the prefix minus its largest term must also be at most 0.15 nats; ``GOF, no prefix'' leaves it out.
The free prefix and the order-free test are what make these three decoders lossy.

\subsection{Speed and accuracy of self-speculative decoding}
\label{sec:decoder-speed}

\begin{figure}[t]
  \centering
  \includegraphics{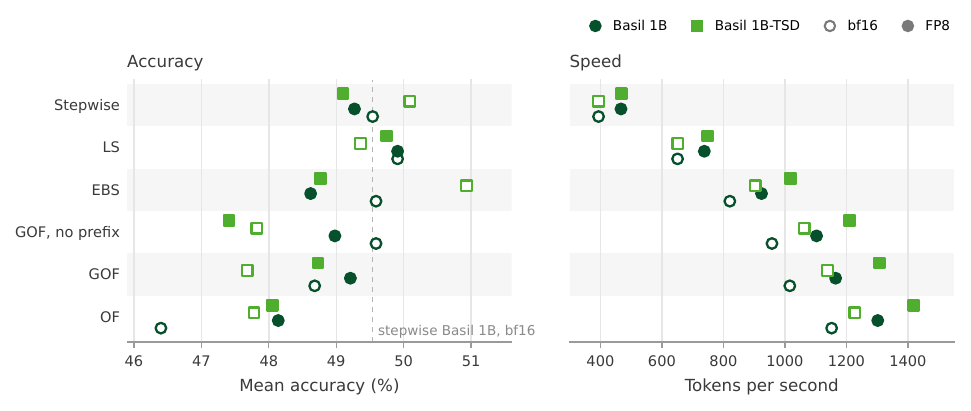}
  \caption{\textbf{Speed and accuracy of the decoders} (\cref{tab:decoders}).
  Mean accuracy on the full GSM8K, MATH-500, MBPP and HumanEval test sets (left) and decoding speed (right), one H200, batch size 1, for each decoder (rows) on both models in both precisions.
  Circles are \basil{}~1B and squares \basil{}~1B-TSD; open markers are bf16 and filled markers FP8.
  The dashed line marks stepwise \basil{}~1B in bf16.}
  \label{fig:decoders}
\end{figure}

We ran every self-speculative decoder, and stepwise decoding as the reference, on both models in both precisions on the full test sets (\cref{tab:decoders,fig:decoders}); \cref{tab:decoders-full} gives the scores per benchmark, correct answers per minute and tokens per pass.
The stepwise cells average MATH-500 over eight decodes and HumanEval over four, and every other cell is a single decode.
Every cell uses budgets of 2,048 tokens on MATH-500 and 1,024 on the other three, as in the comparison with other models (\cref{sec:baselines}).
On \basil{}~1B, LS is 1.7 times faster than stepwise decoding in bf16; their accuracies differ slightly, because the stepwise cells average several decodes and because of the shared latent described above.
GOF without the free prefix keeps stepwise accuracy at 958 tokens per second in bf16 (49.6\%), and GOF in FP8 reaches 1,165 tokens per second at 49.2\%, three times the speed of stepwise decoding.
OF is the fastest decoder and the least accurate, at 46.4 to 48.1\% on \basil{}~1B.
Switching from bf16 to FP8 makes every combination of model and decoder 13 to 19\% faster and changes mean accuracy by $-0.1$ points on average.

On \basil{}~1B-TSD every lossy decoder runs 6 to 12\% faster than on \basil{}~1B, because the distilled model accepts more tokens per pass.
With EBS in bf16, \basil{}~1B-TSD is the most accurate setting in the grid, at 50.9\% and 903 tokens per second, 2.3 times the speed of stepwise \basil{}~1B; with OF in FP8 it reaches 1,419 tokens per second at 48.1\%, and produces the most correct answers per minute of decoding time of any setting (162).
Drafting with a two-loop pass of \basil{}~1B-TSD for a four-loop \basil{}~1B verifier does worse than the single-pass decoders at the same speed, at 45.3\% and 963 tokens per second in FP8.

\begin{table}[t]
  \centering
  \caption{\textbf{Decoders on the full test sets} (2,483 problems), one H200, batch size 1, budgets of 2,048 tokens on MATH-500 and 1,024 on the other three.
  Each cell gives the mean accuracy (\%) over GSM8K, MATH-500, MBPP and HumanEval and the speed in generated tokens per second.
  FP8 settings keep the output head in bf16.}
  \label{tab:decoders}
  \footnotesize
  \setlength{\tabcolsep}{4pt}
  \begin{tabular}{@{}llcccccc@{}}
    \toprule
    Model & Precision & Stepwise & LS & EBS & GOF, no prefix & GOF & OF \\
    \midrule
    \basil{}~1B & bf16 & 49.5 / 394 & 49.9 / 651 & 49.6 / 821 & 49.6 / 958 & 48.7 / 1,016 & 46.4 / 1,152 \\
    \basil{}~1B & FP8 & 49.3 / 467 & 49.9 / 738 & 48.6 / 924 & 49.0 / 1,103 & 49.2 / 1,165 & 48.1 / 1,302 \\
    \basil{}~1B-TSD & bf16 & 50.1 / 394 & 49.4 / 652 & \textbf{50.9} / 903 & 47.8 / 1,063 & 47.7 / 1,139 & 47.8 / 1,227 \\
    \basil{}~1B-TSD & FP8 & 49.1 / 468 & 49.8 / 749 & 48.8 / 1,018 & 47.4 / 1,211 & 48.7 / 1,307 & 48.1 / \textbf{1,419} \\
    \bottomrule
  \end{tabular}
\end{table}

\subsection{Inference engine}
\label{sec:engine}

A dedicated inference engine with Triton attention kernels, CUDA graphs and FP8 linear projections, with the output head kept in bf16, makes each pass cheaper.
On 464 problems, an eager PyTorch implementation of stepwise decoding runs at 95 tokens per second.
A dedicated decoding engine raises this to 167, \texttt{torch.compile} to 236, and Triton kernels with split-K and split-V attention and CUDA graphs to 399 in bf16 and 475 in FP8.
The LS decoder brings it to 639 and 759, and the recombining order DAG of \cref{app:engine} to 691 and 807.
On the full test sets, GOF reaches 1,165 tokens per second on \basil{}~1B, and GOF and OF reach 1,307 and 1,419 on \basil{}~1B-TSD, 12 to 15 times the eager baseline.
A fused Triton kernel computes the softmax and entropy over the vocabulary in one pass, in 21\,\textmu{}s per step, without materialising the full-vocabulary distribution in fp32.
Peak memory at batch size 1 is 3.6\,GB in FP8 and 3.9\,GB in bf16.
The FP8 settings quantise the linear projections to \texttt{float8\_e4m3fn} and keep the output head in bf16: quantising the head as well costs 1.5 to 2.8 points, while keeping it in bf16 matches bf16 accuracy (49.97\% against 49.91\% with LS) and is 15\% faster.
\Cref{app:engine} gives the full decoder grid, repeats it with a budget of 4,096 tokens on MATH-500, and describes the recombining order DAG.

\subsection{Batched inference}
\label{sec:batching}

\begin{figure}[t]
  \centering
  \includegraphics{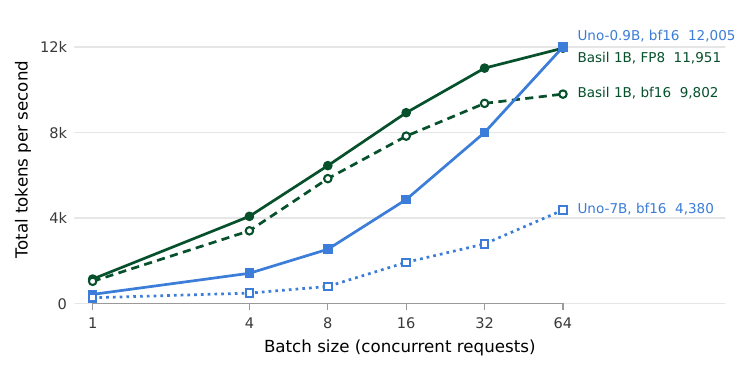}
  \caption{\textbf{Total throughput with batched requests} on GSM8K, one H200.
  \basil{}~1B uses the entropy-bounded sampler \citep{benhamu2025eb} with threshold 0.30; Uno uses its linear FA3 decoder in bf16.
  \basil{} has the highest total throughput up to batch size 32; Uno-0.9B catches up at batch size 64.}
  \label{fig:batch}
\end{figure}

For serving, a continuous-batching engine with per-slot key-value lengths runs several requests at once (\cref{fig:batch}).
With the entropy-bounded sampler \citep{benhamu2025eb} at threshold 0.30, \basil{}~1B in FP8 has a higher total throughput than Uno-0.9B and Uno-7B \citep{sahoo2026uno} at every batch size up to 32, 11,016 tokens per second at batch size 32 against 8,007 for Uno-0.9B, and scores 71.1\% on GSM8K at batch size 64.
At batch size 64 Uno-0.9B catches up, 12,005 against 11,951.
With threshold 0.50, \basil{}~1B reaches 13,460 tokens per second at batch size 64.

\paragraph{Caching only the last loop.} With four loops, the key-value cache holds 29 sets of keys and values per token: two for the prelude, $5\times4$ for the core and seven for the coda.
Keeping only the last loop's entries for each core block leaves 14 sets per token.
In every loop, a core block then reads the last loop's keys and values for earlier blocks and its own keys and values within the current block, and only the last loop writes to the cache when a block is committed.
\basil{} was not trained for this, and all RL rollouts used the full cache; Huginn reports that sharing the cache across recurrence steps without retraining leaves its MT-Bench score unchanged \citep{geiping2025huginn}.
The cache shrinks by 52\%, from 1.09 to 0.53\,GB for 4,608 tokens, and peak memory at batch size 1 falls by the same 0.57\,GB.
Over the four full test sets, with one decode per problem and the same seeds, the change in mean accuracy across eight combinations of model, decoder and precision is $-0.13$ points.
The exception is OF, which accepts up to eleven drafted tokens without a confidence gate and loses 1.6 points in bf16 and 1.5 in FP8.

With short answers the smaller cache adds no throughput: on GSM8K with 512 new tokens, the full cache already fits 512 requests on one H200, and the last-loop cache reduces the cache at that batch size from 124.6 to 60.1\,GB at the same throughput.
At think-mode length the cache dominates memory (\cref{tab:kvlast}).
With 4,096 new tokens on 280 MATH-500 problems, the full cache fits at most 64 requests in a sweep over powers of two, and the last-loop cache fits 256, which raises the best total throughput by 52\% at threshold 0.30 and by 45\% at 0.50, with no measurable change in accuracy.
These sweeps ran the two caches back to back with deterministic seeding of every pass, so their throughputs are comparable with each other but lower than those of \cref{fig:batch}.

\begin{table}[t]
  \centering
  \caption{\textbf{Full and last-loop key-value cache at think-mode length.} \basil{}~1B in FP8 with the entropy-bounded sampler on one H200, 280 MATH-500 problems, up to 4,096 new tokens, batch sizes 1 to 512 in powers of two.
  Largest batch is the largest batch size that fits in memory; throughput is the best steady-state total over the batch sizes that fit; accuracy is the mean over those batch sizes, one decode per problem; 0.30 and 0.50 are the sampler's entropy thresholds.}
  \label{tab:kvlast}
  \small
  \begin{tabular}{lrrrrrrr}
    \toprule
    & & & & \multicolumn{2}{c}{Tokens/s} & \multicolumn{2}{c}{MATH-500 (\%)} \\
    \cmidrule(lr){5-6}\cmidrule(lr){7-8}
    Cache & Sets/token & Largest batch & Cache (GB) & 0.30 & 0.50 & 0.30 & 0.50 \\
    \midrule
    Full & 29 & 64 & 74.0 & 7,607 & 8,542 & 47.8 & 47.9 \\
    Last loop & 14 & 256 & 142.8 & 11,586 & 12,381 & 47.5 & 49.0 \\
    \bottomrule
  \end{tabular}
\end{table}

\section{Evaluation}
\label{sec:evaluation}
We evaluate \basil{} on six reasoning benchmarks covering three domains: mathematical reasoning (GSM8K \citep{cobbe2021gsm8k} and MATH-500 \citep{hendrycks2021math,lightman2024verify}), code generation (HumanEval \citep{chen2021humaneval} and MBPP \citep{austin2021mbpp}), and scientific and general knowledge reasoning (GPQA-Diamond \citep{rein2024gpqa} and MMLU-Pro \citep{wang2024mmlupro}).
We use these benchmarks to track the evolution of reasoning capabilities throughout training and to compare \basil{} against existing autoregressive and diffusion language models.

\subsection{Protocol}
\label{sec:protocol}



We evaluate all models in a zero-shot generative setting.
We use lm-evaluation-harness \citep{gao2024lmeval} for mathematical and multiple-choice tasks, and EvalPlus \citep{liu2023evalplus} to score code generation.

For \basil{}, we format prompts using our ChatML template in either think or no-think mode (\cref{sec:decoding}) and we use stepwise decoding with four loops, a block size of 32, and a generation budget of 8,192 tokens.

We report accuracy on mathematical and multiple-choice tasks and pass@1 on code generation tasks; MBPP is scored on all 500 test problems.
Without the 17 MBPP problems and the one MATH-500 problem that reached the final decay data, \basil{}~1B's scores change by at most 0.8 points (\cref{app:decay-data}).
In think mode, we extract the final answer after the closing \texttt{</think>} token and count generations with incomplete reasoning traces as incorrect.

\paragraph{Cross-model comparison.} We compare with several open source models evaluated using the same answer extraction rules, and scoring functions.
Each of them is implemented with its best decoding configuration, as detailed in \cref{app:models}.
All experiments are conducted on a single NVIDIA H200 at batch size 1 with warm CUDA graphs.
Alongside accuracy, we report generation throughput in tokens per second and correct answers per minute, accounting for both speed and accuracy.

\subsection{Results across training stages}
\label{sec:stage-results}

We first investigate how the reasoning capabilities of \basil{} evolve throughout training, evaluating intermediate checkpoints after supervised fine-tuning, reinforcement learning, and model merging.

\paragraph{Supervised fine-tuning (SFT).} \Cref{tab:stages} reports the performance of intermediate checkpoints across the supervised training stages.
Refining the decay training data improves performance across all mathematical and code generation benchmarks in both reasoning modes.
The largest improvements are observed on GSM8K and HumanEval, with gains of 12.3 and 14.6 percentage points, respectively, in think mode.
Adding science data raises GPQA-Diamond and MMLU-Pro without hurting mathematics or code. Explicit reasoning does not consistently beat no-think here (\cref{sec:analysis-think}).

\begin{table}[t]
  \centering
  \caption{\textbf{\basil{} across the supervised stages.} Accuracy (\%) in think\,/\,no-think mode, strict scoring, zero-shot.}
  \label{tab:stages}
  \small
  \setlength{\tabcolsep}{4.5pt}
  \begin{tabular}{@{}llcccccc@{}}
    \toprule
    Checkpoint & Stage & GSM8K & MATH-500 & HumanEval & MBPP & GPQA-D & MMLU-Pro \\
    \midrule
    \ckLong{} & decay on the SFT mixture & 55.3\,/\,54.4 & 34.2\,/\,26.0 & 24.4\,/\,32.9 & 24.8\,/\,24.4 & 5.1\,/\,23.2 & 17.3\,/\,19.7 \\
    \ckShort{} & decay on short solutions & 67.6\,/\,68.5 & 38.2\,/\,34.0 & 39.0\,/\,43.3 & 32.8\,/\,33.0 & 8.3\,/\,17.7 & 13.4\,/\,20.5 \\
    \ckSFT{} & short solutions + science & 68.5\,/\,69.1 & 37.0\,/\,40.4 & 39.6\,/\,40.2 & 34.4\,/\,34.0 & 6.6\,/\,27.3 & 19.6\,/\,24.4 \\
    \bottomrule
  \end{tabular}
\end{table}

\begin{figure}[t]
  \centering
  \includegraphics{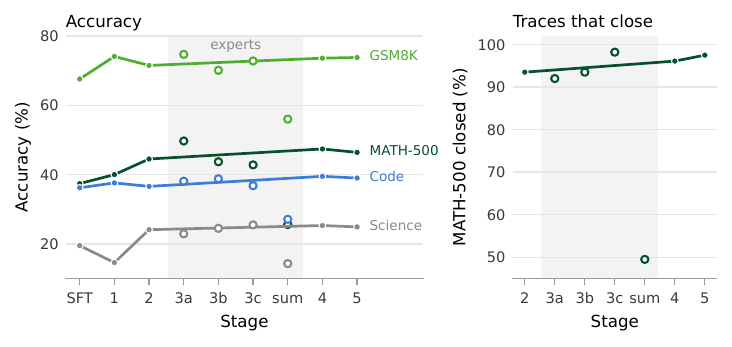}
  \caption{\textbf{Post-training stage by stage} (\cref{tab:post}), with stages numbered as in the table: SFT is \ckSFT{}, 1 warm-up RL, 2 dual-mode SFT, 3a to 3c the math, code and science experts, sum their naive sum, 4 \basil{}~1B and 5 \basil{}~1B-TSD.
  Left: MATH-500 and GSM8K in think mode, code and science as means over both modes.
  Right: share of MATH-500 reasoning traces that close, measured from stage 2 onward.
  Lines join the stages that lead to the released models; the experts and their sum are open markers on the grey band.}
  \label{fig:post}
\end{figure}

\paragraph{Reinforcement learning and model merging.} \Cref{tab:post,fig:post} follow each post-training stage.
Warm-up RL on GSM8K raises think-mode accuracy from 67.6\% to 74.1\% on GSM8K and from 37.4\% to 40.0\% on MATH-500, but costs the model elsewhere: the science mean falls from 19.5\% to 14.6\%, and the ELBO on held-out pretraining data rises from 1.660 to 1.760.
Dual-mode SFT recovers both, bringing the science mean to 24.1\% and the ELBO back to 1.681 while lifting MATH-500 to 44.5\%.
Each domain expert then improves its own domain, most of all the math expert, which reaches 49.7\% on MATH-500.

The merge decides whether these gains survive.
Summing the three expert updates breaks the model: MATH-500 falls to 25.6\%, only 49.5\% of its MATH-500 reasoning traces close, the science mean drops to 14.3\%, and the ELBO rises to 2.974.
The main cause is the size of the summed update, about twice that of any single expert's (\cref{sec:merge}).
The SVD polar merge, which rescales each merged update to the size of the math expert's, keeps most of what each expert learned: 96.1\% of its MATH-500 traces close, and its ELBO stays at 1.724.
Relative to \ckSFT{}, the resulting \basil{}~1B improves by 10.0 percentage points on MATH-500 in think mode, 6.0 on GSM8K, 3.3 on code generation, and 5.8 on scientific and general knowledge reasoning.

\begin{table}[t]
  \centering
  \caption{\textbf{\basil{} through reinforcement learning and merging.} Accuracy (\%), stepwise decoding, four loops.
  Code is the mean of HumanEval and MBPP, science the mean of GPQA-Diamond and MMLU-Pro, each over think and no-think mode.
  ELBO is measured on a held-out 130K-token sample of pretraining data; lower means less forgetting.
  The evaluation protocol is in \cref{app:posttraining}.}
  \label{tab:post}
  \small
  \setlength{\tabcolsep}{4pt}
  \begin{tabular}{@{}lcccccc@{}}
    \toprule
    & \multicolumn{2}{c}{MATH-500} & GSM8K & Code & Science & ELBO \\
    \cmidrule(lr){2-3}
    Checkpoint & think & no-think & think & mean & mean & \\
    \midrule
    \ckSFT{}                   & 37.4 & 40.4 & 67.6 & 36.2 & 19.5 & 1.660 \\
    1. Warm-up RL               & 40.0 & 40.9 & 74.1 & 37.6 & 14.6 & 1.760 \\
    2. Dual-mode SFT (\ckDual{}) & 44.5 & 39.4 & 71.5 & 36.6 & 24.1 & 1.681 \\
    3a. Math expert             & 49.7 & 43.6 & 74.7 & 38.1 & 22.9 & 1.778 \\
    3b. Code expert             & 43.7 & 37.5 & 70.1 & 38.8 & 24.5 & 1.948 \\
    3c. Science expert          & 42.8 & 42.2 & 72.8 & 36.8 & 25.5 & 1.706 \\
    Naive sum of the experts    & 25.6 & 25.4 & 56.0 & 27.1 & 14.3 & 2.974 \\
    \midrule
    \textbf{4. \basil{}~1B} (SVD polar merge) & 47.4 & 42.8 & 73.6 & 39.5 & 25.3 & 1.724 \\
    \textbf{5. \basil{}~1B-TSD}           & 46.4 & 40.5 & 73.8 & 39.0 & 24.9 & 1.727 \\
    \bottomrule
  \end{tabular}
\end{table}

\begin{figure}[t]
  \centering
  \includegraphics{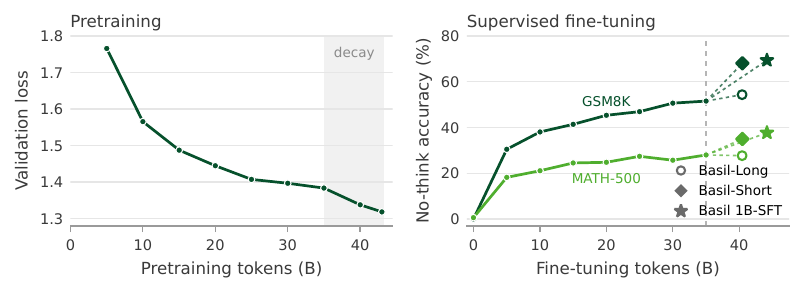}
  \caption{\textbf{Training trajectories.} Left: validation loss (negative DUO ELBO) on 130K held-out pretraining tokens, for nine pretraining checkpoints; the shaded band is the learning-rate decay.
  Right: no-think accuracy on GSM8K and MATH-500 during the stable phase of fine-tuning, and for the three decays at the tokens they reach.
  EMA weights, stepwise decoding.}
  \label{fig:trajectory}
\end{figure}

\paragraph{Training trajectories.} \Cref{fig:trajectory} follows the intermediate checkpoints (see \cref{app:trajectory} for the raw data).
In pretraining, the validation loss falls quickly over the first 15B tokens and flattens in the constant-learning-rate phase, from 1.407 nats per token at 25B tokens to 1.384 at 35B; the decay then lowers it by another 0.065, to 1.318.
In fine-tuning, no-think accuracy rises steadily through the stable phase, on GSM8K from 30.5\% after 5B tokens to 51.6\% after 35B and on MATH-500 from 18.2\% to 28.0\%.
What the model is decayed on matters more than the decay itself.
Continuing on the SFT mixture (\ckLong{}) adds 2.8 points on GSM8K and nothing on MATH-500, while the short-solution decay (\ckShort{}), with the same number of tokens, adds 16.5 and 7.0 points and also lowers the pretraining loss, from 1.680 to 1.645.
With science data added, \ckSFT{} reaches 69.4\% on GSM8K and 37.7\% on MATH-500. \looseness=-1

\subsection{Comparison with other models}
\label{sec:baselines}

We compare \basil{} against autoregressive, diffusion, and hybrid language models, considering both reasoning performance and computational efficiency.
Among diffusion and hybrid models, we consider DiffusionGemma \citep{diffusiongemma2026}, Uno \citep{sahoo2026uno} on K2-Horizon \citep{k2horizon2026}, FLARE \citep{zhu2026flare}, LLaDA2.1 \citep{bie2026llada21}, SDAR \citep{cheng2026sdar}, LLaDA 1.5 \citep{zhu2026llada15}, and LLaDA \citep{nie2025llada} and Dream \citep{ye2025dream} with Fast-dLLM \citep{wu2026fastdllm}.
Autoregressive baselines include Qwen3 \citep{qwen3}, DeepSeek-R1-Distill-Qwen \citep{deepseekr1}, MobileLLM-R1.5 \citep{mobilellmr15}, Gemma~3 \citep{gemma3}, Llama~3.2 \citep{llama32card}, SmolLM2 \citep{allal2025smollm2}, and OLMo~2 \citep{olmo2}.
We additionally evaluate Qwen3 and Llama~3.2 with EAGLE-3 \citep{li2025eagle3}.
The models are served with different engines, precisions, token budgets and decoding settings; \cref{tab:settings} collects these differences in one place.

\paragraph{Training efficiency.} As shown in \cref{tab:baselines}, \basil{}~1B-TSD achieves an average accuracy of 50.9\%, comparable to SDAR-1.7B (50.8\%) and LLaDA-1.5-8B (50.4\%), with 185 and 55 times less training compute than we estimate for them, respectively.
It also outperforms several autoregressive models of comparable size, including Gemma-3-1B, Llama-3.2-1B, and OLMo-2-1B.

\begin{figure}[t]
  \centering
  \includegraphics[width=\linewidth]{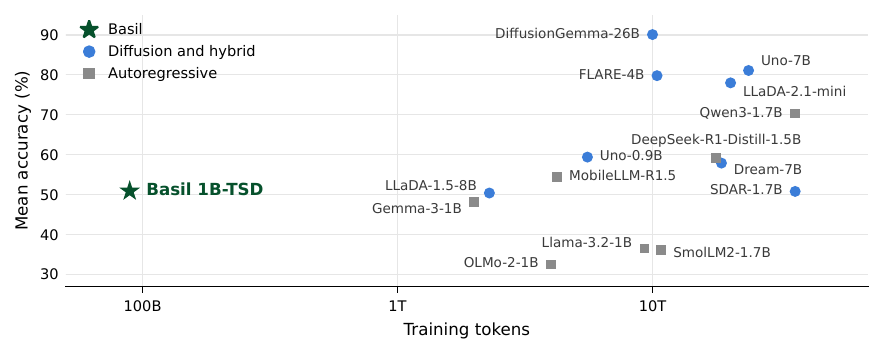}
  \caption{\textbf{Accuracy against training tokens.} The same accuracies as \cref{fig:headline}, against training tokens on a log scale.
  \basil{} was trained on 89B tokens from scratch, 22 times fewer than our estimate for any model we compared.
  Token counts for the other models are derived as FLOPs $\div\,(6\times{}$active parameters$)$ and include any model they were initialised from.}
  \label{fig:tokens}
\end{figure}

While stronger reasoning models such as Qwen3-1.7B, DeepSeek-R1-Distill-Qwen-1.5B, and Uno-0.9B achieve higher accuracy, they rely on substantially larger training budgets.
\Cref{fig:headline,fig:tokens} contextualises these results in terms of training FLOPs and training tokens.
\basil{} is trained from scratch on only 89B tokens, without relying on a pretrained autoregressive model.

\paragraph{Inference efficiency.} \basil{} also achieves competitive reasoning performance at substantially higher generation throughput than most diffusion language models.
In bf16, \basil{}~1B-TSD generates 903 tokens per second, approximately six times faster than SDAR-1.7B and LLaDA-1.5-8B, and 1.7 times faster than Uno-0.9B.
With FP8 quantisation and the OF decoder, throughput reaches 1,419 tokens per second, exceeding all evaluated configurations except Llama-3.2-1B with EAGLE-3.

Beyond token throughput, we consider the number of correct answers generated per minute to jointly account for accuracy and generation time.
Under this metric (last column of \cref{tab:baselines}), \basil{}~1B-TSD with the OF decoder gives 162 correct answers per minute and is surpassed only by DiffusionGemma-26B (205) among the evaluated configurations.

\paragraph{Evaluation on recent LiveCodeBench problems.} To check that the code scores do not rest on memorised benchmark problems, we also evaluated on the 175 problems that release v6 of LiveCodeBench \citep{jain2025livecodebench} added to release v5, published between January and April 2025; the full v6 release has 1,055 problems.
The dates alone do not rule out overlap: the GitHub files behind Nemotron-Pretraining-Code-v2, from which two of our pretraining sources are rewritten, run to April 15, 2025.
A scan of the tokenized SFT mixture found no verbatim copy of any LiveCodeBench problem (\cref{app:sft-data}).
All models decode greedily with a budget of 2,048 tokens, and solutions are graded on the public and hidden tests (\cref{app:lcb}).
\basil{}~1B solves 8.0\% without reasoning and 7.4\% with it, almost all of them easy problems, against 3.4\% for Llama-3.2-1B, 2.3\% for Gemma-3-1B and none for OLMo-2-1B.
DeepSeek-R1-Distill-Qwen-1.5B and Qwen3-1.7B in think mode also solve 8.0\%, but on 91 to 100\% of the problems they reach the 2,048-token limit inside their reasoning, so this budget understates them; Qwen3-1.7B without reasoning solves 16.6\%.
MobileLLM-R1.5-950M solves none, because all 175 of its answers reach the limit before the reasoning ends.

\begin{table}[t]
  \centering
    \caption{\textbf{Comparison with autoregressive, diffusion, and hybrid language models.} We report reasoning performance, training FLOPs, and generation throughput at batch size 1 on an NVIDIA H200.
    \basil{}'s training FLOPs are counted by its trainer for pretraining and fine-tuning, plus an estimate of under 8\% for post-training (\cref{app:compute}).
    FLOPs marked $\sim$ are our estimates for the other models, $6\times$ active parameters $\times$ training tokens, including any model they were initialised from; the base models of DiffusionGemma and FLARE do not disclose their token counts, so for them we assume about 10T tokens.
    Values in parentheses denote active parameters for mixture-of-experts models.
    FP8 configurations of \basil{} retain the output head in bf16.
    \basil{} uses the token budgets of most baselines, 2,048 on MATH-500 and 1,024 on the other three; SDAR-1.7B and LLaDA-1.5-8B were run with smaller budgets, 1,024/512 and 512/256 (\cref{tab:settings}).
    Corr./min is the number of correct answers per minute of decoding time over the four test sets.
    Engines, precision, token budgets and decoding settings of every model are in \cref{tab:settings}.}
  \label{tab:baselines}
  \footnotesize
  \setlength{\tabcolsep}{3pt}
  \begin{tabular}{@{}lrrcccccrr@{}}
    \toprule
    Model & Params & FLOPs & GSM8K & MATH-500 & MBPP & HumanEval & Mean & Tok/s & Corr./min \\
    \midrule
    \textbf{\basil{} 1B-TSD}, EBS, bf16 & 1.0B & $2.0\mathrm{e}21$ & 72.1 & \textbf{46.0} & 34.4 & \textbf{51.2} & \textbf{50.9} & 903 & 105 \\
    \textbf{\basil{} 1B}, LS, bf16    & 1.0B & $2.0\mathrm{e}21$ & \textbf{72.7} & 44.2 & 36.4 & 46.3 & 49.9 & 651 & 69 \\
    \textbf{\basil{} 1B}, GOF, FP8        & 1.0B & $2.0\mathrm{e}21$ & 71.6 & 45.6 & \textbf{37.0} & 42.7 & 49.2 & 1,165 & 129 \\
    \textbf{\basil{} 1B-TSD}, OF, FP8    & 1.0B & $2.0\mathrm{e}21$ & 70.1 & 45.0 & 35.0 & 42.1 & 48.1 & 1,419 & 162 \\
    \midrule
    \multicolumn{10}{@{}l}{\emph{Diffusion and hybrid models}} \\
    DiffusionGemma-26B          & 26B (4B)   & $\sim$$2.4\mathrm{e}23$ & 96.1 & 93.0 & 81.2 & 90.2 & 90.1 & 1,171 & 205 \\
    Uno-7B, tree                & 7.0B       & $\sim$$1.0\mathrm{e}24$ & 92.3 & 86.6 & 68.8 & 76.8 & 81.1 & 324 & 26 \\
    FLARE-4B, think             & 4.0B       & $\sim$$2.5\mathrm{e}23$ & 93.3 & 82.4 & 61.8 & 81.7 & 79.8 & 404 & 13 \\
    LLaDA-2.1-mini              & 16B (1.4B) & $\sim$$1.7\mathrm{e}23$ & 92.2 & 78.6 & 64.8 & 76.2 & 78.0 & 840 & 103 \\
    FLARE-4B, no-think          & 4.0B       & $\sim$$2.5\mathrm{e}23$ & 85.1 & 58.6 & 44.6 & 67.7 & 64.0 & 433 & 48 \\
    Uno-0.9B, tree              & 0.9B       & $\sim$$3.0\mathrm{e}22$ & 63.3 & 59.8 & 50.4 & 64.0 & 59.4 & 519 & 22 \\
    Dream-7B + Fast-dLLM        & 7.6B       & $\sim$$8.5\mathrm{e}23$ & 81.8 & 49.2 & 48.2 & 52.4 & 57.9 & 96 & 20 \\
    SDAR-1.7B                   & 1.7B       & $\sim$$3.7\mathrm{e}23$ & 74.9 & 49.0 & 34.8 & 44.5 & 50.8 & 154 & 27 \\
    LLaDA-1.5-8B                & 8.0B       & $\sim$$1.1\mathrm{e}23$ & 80.1 & 41.8 & 41.8 & 37.8 & 50.4 & 148 & 19 \\
    LLaDA-8B + Fast-dLLM        & 8.0B       & $\sim$$1.1\mathrm{e}23$ & 80.2 & 41.0 & 37.4 & 39.6 & 49.6 & 164 & 20 \\
    \midrule
    \multicolumn{10}{@{}l}{\emph{Autoregressive models}} \\
    Qwen3-1.7B, think              & 1.7B  & $\sim$$3.7\mathrm{e}23$ & 84.7 & 71.6 & 52.2 & 72.6 & 70.3 & 422 & 7 \\
    Qwen3-1.7B + EAGLE-3, think    & 1.7B  & $\sim$$3.7\mathrm{e}23$ & 84.8 & 70.0 & 53.0 & 72.0 & 70.0 & 704 & 12 \\
    Qwen3-1.7B + EAGLE-3, no-think & 1.7B  & $\sim$$3.7\mathrm{e}23$ & 82.4 & 71.6 & 49.8 & 51.8 & 63.9 & 869 & 128 \\
    Qwen3-1.7B, no-think, FP8      & 1.7B  & $\sim$$3.7\mathrm{e}23$ & 81.7 & 70.8 & 49.8 & 50.0 & 63.1 & 505 & 71 \\
    DeepSeek-R1-Distill-Qwen-1.5B, FP8 & 1.5B & $\sim$$1.6\mathrm{e}23$ & 81.9 & 60.0 & 41.4 & 53.7 & 59.2 & 499 & 10 \\
    MobileLLM-R1.5-950M            & 0.95B & $\sim$$2.4\mathrm{e}22$ & 69.8 & 65.6 & 35.8 & 47.0 & 54.5 & 426 & 5 \\
    Gemma-3-1B-IT                  & 1.0B  & $\sim$$1.2\mathrm{e}22$ & 60.3 & 46.4 & 46.4 & 39.6 & 48.2 & 499 & 50 \\
    Llama-3.2-1B-IT + EAGLE-3      & 1.2B  & $\sim$$6.7\mathrm{e}22$ & 45.3 & 27.6 & 34.8 & 38.4 & 36.5 & 1,924 & 157 \\
    SmolLM2-1.7B-Instruct          & 1.7B  & $\sim$$1.1\mathrm{e}23$ & 46.6 & 21.2 & 40.6 & 36.0 & 36.1 & 527 & 60 \\
    Llama-3.2-1B-IT, FP8           & 1.2B  & $\sim$$6.7\mathrm{e}22$ & 43.9 & 26.2 & 33.0 & 34.8 & 34.5 & 888 & 69 \\
    OLMo-2-1B-Instruct             & 1.0B  & $\sim$$2.4\mathrm{e}22$ & 69.6 & 22.0 & 15.8 & 22.6 & 32.5 & 682 & 45 \\
    \bottomrule
  \end{tabular}
\end{table}

\section{Analysis}
\label{sec:analysis}

To better understand what shapes \basil{}'s reasoning behaviour, we first
examine how the length and source of training traces affect accuracy and
whether the model finishes its answers. We then look at when explicit
reasoning helps at inference time and how additional passes through the
recurrent core affect accuracy and decoding speed.

\subsection{Short-solution decay reduces unfinished responses}
\label{sec:analysis-decay}

We observe that switching to the short-solution mixture during decay reduced the share of
unfinished GSM8K responses in think mode from 23\% to 0.8\%. Both \ckLong{} and \ckShort{} start from the same checkpoint at the end of the stable phase (\cref{sec:decay}) and train for
the same number of steps on the same schedule. Only the training mixture
changes. With the short-solution mixture, accuracy rises by 4.0 to 14.6
percentage points across all four benchmarks in both think and no-think
mode (\cref{tab:decay-ablation}).

\begin{table}[t]
  \centering
  \caption{\textbf{Decay data ablation.} The two runs use the same starting
  checkpoint, training schedule, and number of steps. Accuracy is reported
  as think\,/\,no-think (\%), with differences in percentage points.
  The last row is the share of GSM8K think-mode answers that do not finish within 8,192 tokens.}
  \label{tab:decay-ablation}
  \small
  \begin{tabular}{@{}lccc@{}}
    \toprule
    Benchmark & \ckLong{} & \ckShort{} & $\Delta$ \\
    \midrule
    GSM8K      & 55.3\,/\,54.4 & 67.6\,/\,68.5 & +12.3\,/\,+14.1 \\
    MATH-500   & 34.2\,/\,26.0 & 38.2\,/\,34.0 & +4.0\,/\,+8.0 \\
    HumanEval  & 24.4\,/\,32.9 & 39.0\,/\,43.3 & +14.6\,/\,+10.4 \\
    MBPP       & 24.8\,/\,24.4 & 32.8\,/\,33.0 & +8.0\,/\,+8.6 \\
    \midrule
    Unfinished GSM8K think answers & 23\% & 0.8\% & \\
    \bottomrule
  \end{tabular}
\end{table}

The format of the training examples also mattered. In the mixture used for
\ckShortZero{}, OpenMathInstruct-2 and NuminaMath examples placed the worked
solution inside the think block and used a boxed number as the final answer.
Dropping the think block at a rate of 10\% left about 300{,}000 examples
whose target was just the boxed number. No-think accuracy on GSM8K fell to
8.6\%. A 320-step fine-tune on corrected examples restored accuracy. The
short-solution mixture instead constructs no-think examples explicitly,
placing the worked solution in the answer field.

\begin{takeaway}
Shorter reasoning traces during decay improve both
answer completion and accuracy, highlighting the importance of matching
the length of reasoning supervision to the model's capabilities.
\end{takeaway}

\subsection{Teacher traces versus self-traces}
\label{sec:analysis-teacher}

Distillation from a stronger model is the usual way to teach a small model to reason.
We tried it with Qwen3.6-35B-A3B, which produced solutions in a concise mode at about 1.5 hours per 100K problems.
In two rounds of short fine-tuning runs, every form of Qwen reasoning trace we tried either made \basil{} loop or gave no gain.
Fine-tuning on \basil{}'s own sampled traces, filtered for correctness and brevity and cut after the answer, did help.
\Cref{tab:qwenmix} (\cref{app:qwenmix}) gives the second round, in which each run is a short fine-tune from the end of the stable phase.
Full Qwen think traces made the model loop: 66\% of its GSM8K think-mode answers hit the 8,192-token cap, and accuracy fell to 43.5\%.
Cutting the traces after the answer stopped most of the looping, and short, verified Qwen answers without reasoning avoided it, but neither helped: in think mode both stayed below \ckLong{} on GSM8K and reached only 27.6\% and 28.8\% on MATH-500, against 35.4\%.
Replacing 20\% of the patch mixture with \basil{}'s own traces raised GSM8K think-mode accuracy to 63.9\%, against 55.3\% for the same mixture without them.
Added to the \ckLong{} weights, the change made by this patch raised think-mode accuracy by 6.5 points on GSM8K and 1.2 on MATH-500, raised no-think MATH-500 by 3.4, and cut the share of MATH-500 think-mode answers that hit the cap from 54\% to 22\%.

We read this as a capacity mismatch.
A 35B model's reasoning moves in steps that a 1B model cannot reproduce, so imitating it teaches the surface of the reasoning without its substance, and the model falls back on repetition when the substance runs out.
The model's own successful solutions are, by construction, within its reach.
This does not mean that \basil{} learns without teachers.
Most of its fine-tuning data was written by other models, including 1.45M mathematics solutions from Limite 1B Violetto that we did not check against reference answers (\cref{app:sft-data}), and half of the decay mixture replays that data without its longest traces.
The other half of the decay mixture is short and checked; among it are short code plans from Qwen3.6-35B-A3B, kept only when the code that follows them passes its tests (\cref{sec:decay}).
After the decay, teacher output enters once more: dual-mode SFT trains mostly on solutions from Sigma-8B-instruct, a diffusion model eight times the size of \basil{}, prompted for brief reasoning and kept only when correct (\cref{sec:dualsft}).
We did not test whether \basil{}'s own traces would have done as well at that stage.

\begin{takeaway}
A stronger teacher does not necessarily provide
better reasoning supervision. For small models, learning from their own
successful reasoning trajectories may be more effective than imitating
more capable models.
\end{takeaway}


\subsection{Thinking versus not thinking}
\label{sec:analysis-think}

\basil{} can answer with or without reasoning, and a natural expectation is that reasoning helps.
\Cref{tab:think} shows that before reinforcement learning this holds only in places.
Reasoning helps most on MATH-500, by eight points on \ckLong{}, but the advantage shrinks to four points on \ckShort{} and reverses in \ckSFT{}.
On GSM8K and MBPP the two modes stay within a point of each other, and on HumanEval answering directly is better at every stage.
On science, reasoning hurts, because the think mode of \ckSFT{} loops.

Post-training changes the picture.
On \basil{}~1B, reasoning helps on MATH-500 by 4.6 points and on HumanEval by 4.3, reversing the deficits of \ckSFT{}, and it closes on 96.1\% of MATH-500 problems and 99.6\% of GSM8K problems.
On science, think mode no longer loops: GPQA-Diamond accuracy in think mode rises from 6.6\% to 23.2\%.
Answering directly is still better there, by 6.6 points on GPQA-Diamond and 1.8 on MMLU-Pro, and on GSM8K by 1.7.
Temporal self-distillation shifts the balance towards reasoning: on \basil{}~1B-TSD, think mode wins on all four mathematics and code benchmarks, by 5.9 points on MATH-500, and loses only 1.5 points on GPQA-Diamond.

\begin{table}[t]
  \centering
  \caption{\textbf{Think minus no-think accuracy} (percentage points).
  Positive values mean reasoning helps.}
  \label{tab:think}
  \small
  \begin{tabular}{@{}lcccccc@{}}
    \toprule
    Checkpoint & GSM8K & MATH-500 & HumanEval & MBPP & GPQA-D & MMLU-Pro \\
    \midrule
    \ckLong{} & +0.9 & +8.2 & $-$8.5 & +0.4 & $-$18.1 & $-$2.4 \\
    \ckShort{} & $-$0.9 & +4.2 & $-$4.3 & $-$0.2 & $-$9.4 & $-$7.2 \\
    \ckSFT{} & $-$0.6 & $-$3.4 & $-$0.6 & +0.4 & $-$20.7 & $-$4.8 \\
    \midrule
    \basil{}~1B & $-$1.7 & +4.6 & +4.3 & +0.6 & $-$6.6 & $-$1.8 \\
    \basil{}~1B-TSD & +1.6 & +5.9 & +1.5 & +1.8 & $-$1.5 & $-$4.3 \\
    \bottomrule
  \end{tabular}
\end{table}

\begin{figure}[t]
  \centering
  \includegraphics{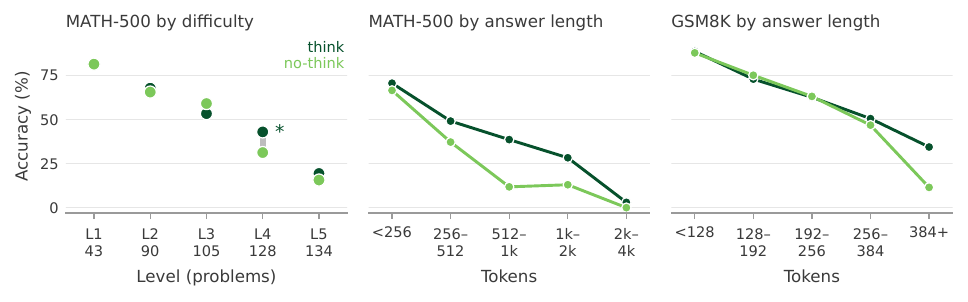}
  \caption{\textbf{Where reasoning helps.} \basil{}~1B in think and no-think mode, one run with the LS decoder in bf16.
  Left: MATH-500 accuracy by difficulty level, with the number of problems per level; $*$ marks level 4, where think mode leads most.
  Middle and right: MATH-500 and GSM8K accuracy by the length of each mode's own answer, so the two modes' bins hold different problems.}
  \label{fig:think}
\end{figure}

\Cref{fig:think} shows where reasoning helps, in one run of \basil{}~1B on MATH-500 and GSM8K with the LS decoder in bf16, with every problem decoded in both modes.
On MATH-500, think mode leads by 3.2 points overall (46.6\% against 43.4\%), and the whole lead comes from the hard problems.
On levels 1 to 3 the two modes are level (63.9\% against 65.6\%), while on levels 4 and 5 think mode leads by 7.6 points (30.9\% against 23.3\%), and by 11.7 on level 4 alone.
On GSM8K, whose problems are easier, the two modes tie (72.7\% against 72.8\%).
Answer length tells the same story.
Where a MATH-500 answer runs to 512 to 2,048 tokens, think-mode answers are right 2.2 to 3.3 times as often as no-think answers of that length, and every one of them closes its trace.
GSM8K shows the same at its own scale: answers longer than 384 tokens are right 34.4\% of the time in think mode and 11.5\% in no-think mode (\cref{fig:think}, right).
Only the 33 think-mode MATH-500 answers longer than 2,048 tokens run on: half never close and 3\% are right.
Each mode's length bins hold different problems, so this comparison shows where each mode fails, not a paired effect.
Formatting costs almost nothing in mathematics: reading an answer from traces that never close adds 0.2 points on MATH-500 and none on GSM8K.

Why reasoning still does not help on science is one of the more interesting open questions the model raises.
A 1B diffusion model might lack the knowledge that reasoning would draw on; the reasoning in its training data might be the wrong length or style; or the budget might be too short.
Strict scoring is not the main cause.
In a second run with the LS decoder, lenient scoring, which also reads an answer from a trace that never closes, raises \basil{}~1B's think-mode score by 1.5 points on GPQA-Diamond (to 23.7\%) and by 2.1 on a stratified sample of 280 MMLU-Pro questions (to 26.1\%), and its no-think score by 0 and 2.1 points.
Think mode then still trails on GPQA-Diamond (23.7\% against 24.7\%) and is only level on MMLU-Pro (26.1\% against 25.7\%).

\begin{takeaway}
Explicit reasoning is not universally beneficial.
Its effectiveness depends on the domain, problem difficulty, and
post-training strategy, with the largest gains emerging on harder
mathematical problems.
\end{takeaway}

\subsection{Looped depth}
\label{sec:analysis-loops}

Because \basil{} is trained with a random number of core iterations, the same weights can be run with one to four loops.
More loops give a consistently lower validation loss: 0.844 against 0.957 on the fine-tuning validation set and 1.51 against 1.62 on the pretraining set, measured on \ckShort{}.
At inference, four loops execute 29 blocks per forward pass instead of 14, roughly doubling the cost of each pass.

\begin{wrapfigure}{r}{0.5\linewidth}
  \vspace{-0.8\baselineskip}
  \centering
  \includegraphics{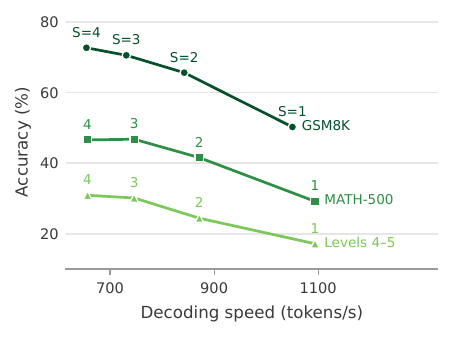}
  \caption{\textbf{Accuracy against speed for the same weights at one to four loops} (\cref{tab:loops}).
  The number by each point is the number of loops $S$.
  GSM8K, MATH-500 and its 262 problems of levels 4 and 5, decoded with the LS decoder on one H200 at batch size 1; levels 4 and 5 are plotted at the MATH-500 speed.}
  \label{fig:loops}
  \vspace{-0.6\baselineskip}
\end{wrapfigure}

\begin{table}[!tb]
  \centering
  \caption{\textbf{The same weights at one to four loops.} \basil{}~1B, LS decoder, bf16, think mode, one H200, batch size 1, one decode of each full test set.
  Accuracy (\%); tokens accepted per forward pass; speed in generated tokens per second.
  Pass is the latency of one CUDA-graphed forward pass at batch size 1 with a key-value cache of 512 tokens; L4\,/\,L5 is the accuracy on MATH levels 4 (128 problems) and 5 (134).
  With a single decode, these numbers differ slightly from those of \cref{tab:decoders}.}
  \label{tab:loops}
  \footnotesize
  \setlength{\tabcolsep}{3.5pt}
  \begin{tabular}{@{}cccccccccc@{}}
    \toprule
    & & & \multicolumn{3}{c}{GSM8K} & \multicolumn{4}{c}{MATH-500} \\
    \cmidrule(lr){4-6}\cmidrule(lr){7-10}
    Loops & Blocks & Pass (ms) & Acc. & Tok/pass & Tok/s & Acc. & L4\,/\,L5 & Tok/pass & Tok/s \\
    \midrule
    1 & 14 & 1.14 & 50.3 & 1.92 & 1,051 & 29.2 & 25.8\,/\,\phantom{0}9.0 & 2.06 & 1,094 \\
    2 & 19 & 1.51 & 65.7 & 2.00 & 843 & 41.6 & 35.2\,/\,14.2 & 2.12 & 871 \\
    3 & 24 & 1.86 & 70.6 & 2.04 & 731 & \textbf{46.8} & 37.5\,/\,\textbf{23.1} & 2.17 & 746 \\
    4 & 29 & 2.21 & \textbf{72.7} & 2.07 & 655 & 46.6 & \textbf{43.0}\,/\,19.4 & 2.17 & 657 \\
    \bottomrule
  \end{tabular}
\end{table}
\Cref{tab:loops} and \cref{fig:loops} show what the extra depth buys on \basil{}~1B, decoded with the LS decoder in bf16 and think mode, with budgets of 4,096 tokens on MATH-500 and 1,024 on GSM8K.
From one loop to four, GSM8K accuracy rises from 50.3\% to 72.7\% and MATH-500 from 29.2\% to 46.6\%, which peaks at 46.8\% with three loops.

The gains on MATH-500 come mostly from the harder levels: level 4 rises from 25.8\% to 43.0\% and level 5 from 9.0\% to 19.4\%.
A forward pass with four loops takes 1.94 times as long as with one, but decoding slows only by a factor of 1.6 to 1.7, because the deeper model lets the LS decoder accept more tokens per pass (2.07 against 1.92 on GSM8K and 2.17 against 2.06 on MATH-500).
Three loops is a useful operating point: it matches four on MATH-500, keeps 97\% of the GSM8K accuracy and decodes 12 to 14\% faster.

Depth also costs memory: each loop writes its own keys and values, so with four loops the key-value cache holds 29 sets per token instead of 14.
Keeping only the last loop's entries for every core block halves the cache without retraining (\cref{sec:batching}).
At batch size 1, the mean accuracy over eight combinations of model, decoder and precision changes by $-0.13$ points, and only the OF decoder loses accuracy, about 1.5 points.
At think-mode length, where the cache dominates memory, one H200 then fits 256 requests instead of 64, and total throughput rises by 45 to 52\% (\cref{tab:kvlast}).

\WFclear
\begin{takeaway}
Recurrent depth provides an effective mechanism for scaling inference-time computation without increasing the number
of parameters, offering a flexible trade-off between reasoning accuracy
and decoding speed.
\end{takeaway}

\section{Related work}
\label{sec:related}

\paragraph{Diffusion language models.} Discrete diffusion models generate text by reversing a corruption process over tokens \citep{austin2021d3pm}.
Masked diffusion, which corrupts a token by replacing it with a mask, became the common choice after new training objectives narrowed the gap to autoregressive models at small scale \citep{lou2024sedd,sahoo2024mdlm}.
Uniform-state diffusion replaces tokens with random ones instead, so every position always holds a real token; DUO \citep{sahoo2025duo}, whose objective \basil{} uses, improves its training through a connection to Gaussian diffusion.
At several billion parameters, masked diffusion models such as LLaDA and Dream approach autoregressive models of similar size \citep{nie2025llada,ye2025dream,zhu2026llada15}.
Diffusion models have since been scaled further: LLaDA2.0 reaches 100B parameters by converting autoregressive models \citep{bie2025llada20}, DiffuCoder trains a 7B code model \citep{gong2025diffucoder}, the commercial models Mercury and Seed Diffusion generate code several times faster than autoregressive models of similar quality \citep{khanna2025mercury,song2025seed}, and DiffusionGemma brings diffusion to an open 26B mixture-of-experts model \citep{diffusiongemma2026}.
Recent models add token editing, hybrid autoregressive components, continuous latents or block-wise generation \citep{bie2026llada21,sahoo2026uno,zhu2026flare,yang2026sigma,diffusiongemma2026}.
All of these are trained on trillions of tokens or start from a pretrained autoregressive model.

\paragraph{Block diffusion.} Block diffusion generates text in blocks, autoregressively across blocks and by diffusion within each block, which allows key-value caching and output of any length \citep{arriola2025bd3}.
SDAR, BlockGen and DiffusionGemma build on this factorisation \citep{cheng2026sdar,deschenaux2026blockgen,diffusiongemma2026}, and SDAR obtains its models by adapting pretrained autoregressive ones.
\basil{} uses the same factorisation with uniform-state rather than masked corruption, and is trained from scratch.

\paragraph{Recurrent depth.} Looping a block of layers adds computation without adding parameters; recurrent-depth models such as Huginn train with a random number of iterations and spend more of them at test time \citep{geiping2025huginn}.
Several recent works bring looping to discrete diffusion.
Recursive masked diffusion models apply one shared denoiser several times within each denoising step, and on structured generation tasks they match non-recursive models with several times more parameters \citep{carballo2026recursive}.
LoopMDM loops a few early and middle layers of a masked diffusion language model and matches models of the same size with up to 3.3 times fewer training FLOPs \citep{lee2026loopmdm}, and the same selective looping also makes uniform-state diffusion language models cheaper to train \citep{utpala2026looped}.
Fixed-point masked generative models replace part of the denoiser with a fixed-point solver over shared attention layers, which gives the denoiser an adaptive depth with fewer parameters \citep{miele2026fpmgm}.
Looping has also been added to pretrained diffusion language models: ALoDLM, initialised from Qwen3 at 1.7B and 8B parameters, lets each token take a different number of recurrent passes \citep{fang2026alodlm}, and dLoop restructures LLaDA so that a shared middle block refines the same partially masked state several times before tokens are committed \citep{li2026dloop}.
Unlike these two, \basil{} is trained from scratch: it loops the middle section of a uniform-state block diffusion model and is then post-trained into a reasoner.

\paragraph{Self-conditioning.} Self-conditioning feeds a model's previous prediction back as an input during iterative generation \citep{chen2023analogbits}, and loopholing carries the latent state of the previous denoising pass to the next \citep{loopholing2025}.
\basil{} combines this latent self-conditioning with its loop inside one denoiser.

\paragraph{Small reasoning models.} The strongest models with one to two billion parameters are autoregressive, trained on trillions of tokens and often refined by distillation from larger teachers and by reinforcement learning \citep{qwen3,gemma3,olmo2,allal2025smollm2,mobilellmr15}.
Long reasoning traces from a strong reasoner such as DeepSeek-R1 are a common way to teach small models to reason \citep{deepseekr1}, and Limite 1B Violetto targets fast mathematical reasoning at 1B parameters \citep{violetto2025}.
For a small diffusion model we found that long teacher traces cause looping, while short verified solutions and the model's own filtered outputs help (\cref{sec:analysis-teacher}).
\basil{}'s reinforcement learning builds on GDSD \citep{tang2026gdsd}, which treats reinforcement learning for diffusion language models as guided denoiser self-distillation, and drops prompts whose rollouts all agree, as in DAPO \citep{yu2025dapo}.

\paragraph{Fast decoding.} Autoregressive models are accelerated by speculative decoding, in which a cheap draft is checked by the full model in one pass \citep{leviathan2023spec,li2025eagle3}.
Diffusion models can instead commit several positions per pass, with confidence thresholds and caching \citep{wu2026fastdllm} or entropy bounds \citep{benhamu2025eb} deciding how many.
Rolling entropy sampling (RES) commits a contiguous accepted prefix to the key-value cache once it is long enough and keeps the positions after it open to revision, which also works for uniform-state diffusion, where accepted tokens can still change; on DiffusionGemma it raises the tokens committed per pass by about a third \citep{pynadath2026res}.
\basil{}'s decoders combine these ideas in a self-speculative form, drafting and verifying with the same model.

\paragraph{Distillation through time.} Diffusion models are slow to sample because they take many denoising steps, and distillation reduces their number.
In continuous diffusion, progressive distillation trains a student to match two steps of its teacher with one and repeats this to halve the step count each round \citep{salimans2022progressive}, and consistency models learn to map any point of a sampling trajectory to its end \citep{song2023consistency}.
For discrete diffusion language models, self-distillation through time (SDTT) trains a student to reproduce in one step what its teacher predicts over several, so that the model can generate 32 or more tokens at once \citep{deschenaux2025sdtt}.
Di4C distils the correlations between positions that a few-step sampler would otherwise lose \citep{hayakawa2025di4c}, DUO distils its uniform-state model through its connection to Gaussian diffusion \citep{sahoo2025duo}, and DiDi-Instruct trains a few-step student by minimising an integral KL divergence to its teacher \citep{zheng2026didi}.
Temporal self-distillation (TSD) \citep{xu2026tsd}, which \basil{} uses, distils through time as well but with a different target.
Instead of a sampler with fewer steps, it trains the model so that its predictions from earlier, noisier states of its own decoding agree with the tokens it commits later, which lets confidence-based decoders commit more tokens per pass.
We train it only on rewarded trajectories of \basil{}~1B itself (\cref{sec:tsd}).

\paragraph{Model merging.} Averaging the weights of fine-tuned models \citep{wortsman2022soups} and adding task vectors \citep{ilharco2023taskarith} combine skills without further training, and TIES-merging and task singular vectors reduce the interference between task vectors \citep{yadav2023ties,gargiulo2025tsv}.
In our looped model, a plain sum of three task vectors breaks the model mainly because the summed update is too large; rescaling each merged update to the size of a single expert's does most of the repair, and with it TIES-merging and our merge score the same (\cref{sec:merge}).

\section{Limitations}
\label{sec:limitations}

\basil{} is a small model trained on a narrow budget, and its weaknesses follow from both.

\begin{itemize}
  \item \textbf{Knowledge.} \basil{} knows little outside mathematics and code.
  Its GPQA-Diamond score is a few points above chance, and its MMLU-Pro score is well below those of larger models.
  \item \textbf{Reasoning on science.} After post-training, reasoning helps \basil{} on mathematics and code, but on science answering directly is still better (\cref{sec:analysis-think}).
  We do not yet know whether this is a limit of scale, of knowledge or of data.
  \item \textbf{Evaluation.} The analyses of \cref{sec:sft,sec:decay,sec:stem,sec:analysis} use intermediate and development checkpoints.
  We evaluated every baseline ourselves, but each at one setting.
  \item \textbf{Safety.} We have run no safety evaluation or red-teaming, and \basil{} received no safety-specific training.
  It is a research release and should not be deployed in user-facing settings without both.
  \item \textbf{Inference.} \basil{}'s fastest settings need FP8 support, which current data-centre GPUs such as the H200 have and many others lack.
  At large batch sizes its lead narrows: at batch size 64, Uno-0.9B matches its total throughput (\cref{sec:batching}).
  Keeping only the last loop's keys and values halves the key-value cache without retraining and, at think-mode length, lets one H200 serve four times as many requests for about 50\% more total throughput, but costs the OF decoder about 1.5 points (\cref{sec:batching}).
\end{itemize}

\section{Conclusion}
\label{sec:conclusion}

\basil{}~1B shows that a diffusion language model trained from scratch on fewer than 100B tokens can learn to reason through mathematics and write working code, and run fast.
Evaluated on the same benchmarks and hardware as the models we compare it with, though with a larger token budget than SDAR-1.7B and LLaDA-1.5-8B, it matches SDAR-1.7B and LLaDA-1.5-8B on four reasoning benchmarks with 185 and 55 times less training compute than we estimate for them, and on one H200 it decodes faster than every dense diffusion model we tested.
Short, verified solutions and the model's own filtered outputs turned a model that looped into one that finishes its work; reinforcement learning with Clipped GDSD, domain experts and a merge that keeps each merged update to the size of a single expert's made explicit reasoning pay off; and temporal self-distillation made multi-token decoding nearly free.

None of this needed more than one node of eight H200 GPUs.
The full pipeline took about 1,900 GPU-hours, an amount that is within reach of a single academic lab, and every stage can be rerun from the released code, data mixtures and costs (\cref{app:compute}).

The questions \basil{} leaves open are as interesting as its results: why explicit reasoning still does not help a small diffusion model on science, how far the recipe carries beyond one billion parameters and three domains, and whether its speed lead can be kept at large batch sizes, where Uno-0.9B catches up (\cref{sec:batching}).
We release the code and the data recipes at \url{https://github.com/Rhine-AI-Lab/basil}, and both models, \texttt{Rhine-AI/basil-1b} and \texttt{Rhine-AI/basil-1b-tsd}, with their intermediate checkpoints on Hugging Face, so that others can take these questions further.

\begin{ack}
This work was supported in part by a research gift from Macroscopic Ventures.
\end{ack}

\bibliographystyle{plainnat}
\bibliography{references}

\clearpage
{\setcounter{tocdepth}{2}\tableofcontents}
\clearpage
\appendix
\addtocontents{toc}{\protect\renewcommand{\protect\cftsecpresnum}{Appendix~}\protect\renewcommand{\protect\cftsecaftersnumb}{\protect\hspace{4.9em}}}
\crefalias{section}{appendix}
\section{Training hyperparameters}
\label{app:hparams}

\begin{table}[H]
  \centering
  \caption{\textbf{Hyperparameters of the supervised stages.}}
  \label{tab:hparams}
  \small
  \setlength{\tabcolsep}{5pt}
  \begin{tabularx}{\linewidth}{@{}l>{\raggedright\arraybackslash}X>{\raggedright\arraybackslash}X>{\raggedright\arraybackslash}X@{}}
    \toprule
    & Pretraining & SFT, stable phase & SFT, decay phase (\ckSFT{}) \\
    \midrule
    Initialised from & random (xavier; zero-init head, adaLN, loop maps) & pretraining decay, EMA & SFT step 34,120, EMA \\
    Steps & 2,000 warm-up; constant to 33,940; decay to 41,700 & 48 warm-up; constant to 34,120 & 9,070 \\
    Peak LR & $8\times10^{-4}$ & $1.2\times10^{-4}$ & $1.2\times10^{-4}$ \\
    LR schedule & constant, then linear to 0 over the last 7,760 steps & constant & linear to 0 \\
    Tokens / step & 1,048,576 (128$\times$8,192) & 1,048,576 (64$\times$16,384) & 1,048,576 (64$\times$16,384) \\
    Micro-batch / GPU & 2 rows & 1 row & 1 row \\
    Weight average & EMA 0.999 & EMA 0.999 & EMA 0.999 (used) \\
    Reasoning drop & -- & 10\% & 10\% (0 for explicit no-think sources) \\
    \midrule
    \multicolumn{4}{@{}l}{\emph{Shared:} Muon (momentum 0.95, Nesterov, 5 Newton--Schulz steps, RMS matched to AdamW, Q/K/V split) for matrices;} \\
    \multicolumn{4}{@{}l}{AdamW ($\beta$ 0.9/0.95, $\epsilon=10^{-8}$) otherwise; weight decay 0.1 on matrices incl.\ output head; gradient clip 1.0;} \\
    \multicolumn{4}{@{}l}{bf16 parameters and compute, fp32 gradient reduction; HSDP 2$\times$4 on 8 GPUs; seed 42.} \\
    \bottomrule
  \end{tabularx}
\end{table}

Validation runs every 250 steps in pretraining and every 500 in fine-tuning, at one and four loops, on held-out data from every source.
Checkpoints are written asynchronously every 5B tokens.
Random states are reseeded at every step from the seed, step and rank, and the number of loops from the seed and step, so runs resume exactly.
The attention kernel is FlexAttention \citep{dong2024flex} with a compiled block mask, and the model is compiled with \texttt{torch.compile}; the trainer is a trimmed TorchTitan \citep{liang2025torchtitan}.
Inside the decoder, the posterior over clean tokens is computed in fp64.

\begin{table}[H]
  \centering
  \caption{\textbf{Hyperparameters of post-training.} All RL stages use Clipped GDSD on the full model with a leave-one-out baseline, $\epsilon=0.2$, $\psi=34.4$, $\beta=0.167$, four updates per batch of rollouts ($\mu=4$), two noise draws per score ($M=2$) and AdamW (\cref{eq:gdsd}).}
  \label{tab:hparams-post}
  \footnotesize
  \setlength{\tabcolsep}{3pt}
  \begin{tabularx}{\linewidth}{@{}l>{\raggedright\arraybackslash}X>{\raggedright\arraybackslash}X>{\raggedright\arraybackslash}X>{\raggedright\arraybackslash}X>{\raggedright\arraybackslash}X@{}}
    \toprule
    & 1. Warm-up RL & 2. Dual-mode SFT & 3a. Math expert & 3b. Code expert & 3c. Science expert \\
    \midrule
    Initialised from & \ckSFT{} (step 43,190), EMA & stage 1, raw & stage 2 & stage 2 & stage 2 \\
    Data & 6,973 GSM8K train & 40,400 verified rows (32,400 from Sigma-8B), think and no-think & 15,106 NuminaMath, MATH, GSM8K, DAPO-Math & 7,900 KodCode-V1, TACO, APPS, LeetCode; 6,197 AceCode-87K & 12,100 MMLU-aux, SciQ, ARC-Challenge \\
    Budget (tokens) & 512 & 1,536 & 2,048 & 1,536 & 1,024 \\
    Prompts $\times$ rollouts & 256 $\times$ 8 & batch 72 & 256 $\times$ 8 & 192 $\times$ 8 & 192 $\times$ 8 \\
    Oversampling & 2.5$\times$ & -- & 2.5$\times$ & 2.0$\times$ & 2.5$\times$ \\
    Steps & 54 & 600 & 100 & 54 + 32 & 40 \\
    Rollouts & 276K & -- & 512K & 264K & 154K \\
    Learning rate & $10^{-6}$ & $7.5\times10^{-5}$, LoRA 128 ($\alpha$ 64), 0.75 interpolation with stage 1 & $10^{-6}$ & $10^{-6}$, then $7\times10^{-7}$ & $10^{-6}$ \\
    Other & clip\_len\_ref 200 & no KL term; EMA 0.99 & EMA 0.92 & KL re-anchored between stages; EMA 0.92 & EMA 0.92 \\
    Hardware & 8 H200 & 6 H200 & 8 H200 & 6 H200 & 6 H200 \\
    GPU-hours & 28.8 & $\approx$1--1.5 & $\approx$260 & 79.2 & 27.2 \\
    \bottomrule
  \end{tabularx}
\end{table}

Stage 4, the merge, gives the 67 control tensors 0.95 times the math expert's update, splits the rank of the 56 backbone matrices 55/35/10\% between the math, code and science experts, applies left and right polar orthogonalisation, weights the experts 1.0, 0.55 and 0.30, and rescales each merged update to 0.95 times the Frobenius norm of the math expert's update.
Stage 5, TSD, trains for 50 steps with AdamW ($\beta$ 0.9/0.95, no weight decay) at a peak learning rate of $3\times10^{-6}$, with a top-8 Jensen--Shannon loss, a reverse-KL anchor ($\beta=0.05$) and an EMA of 0.95.

\section{Pretraining details}
\label{app:pretraining}

\paragraph{Data processing.} We used the Hugging Face revisions 9ed3718b of NVIDIA's Nemotron-Pretraining-Specialized-v1, 2669787c of Nemotron-CC-v2 and 7b1a453d of Nemotron-Pretraining-Code-v2.
Documents longer than 4,096 tokens are dropped rather than split, so no example starts mid-document, and attention never crosses a document boundary; the effective context in pretraining is therefore 4,096 tokens, although each row holds 8,192.
The corpus is shuffled once with a fixed permutation, and the loader adds a seeded permutation per pass.
Before tokenisation we removed 65,532 web documents flagged by a foreign-character filter.
Every source was then checked against the benchmarks of its domain by word 8-gram overlap with their evaluation splits, which removed 1,895 documents, most of them mathematics textbooks.

\paragraph{Learning-rate sweeps.} \Cref{tab:lr} gives the two sweeps.
\citet{bjorck2025lr} recommend an exponent of 0.32, which is also the value they fitted at 760M and 1.3B parameters, close to our model size, and which they found to generalise across architectures.
Their models are autoregressive transformers trained with AdamW, whereas ours is a looped diffusion model trained with a DUO objective and Muon, so we used 0.32 only as a prior.
At 1B tokens a quadratic fit in $\log\eta$ puts the optimum at about $1.7\times10^{-3}$, with a plausible range of 1.4 to $2.3\times10^{-3}$.
At 4B tokens the optimum is bracketed at about $1.9\times10^{-3}$, and the loss is nearly flat between 1.8 and $2.5\times10^{-3}$.
Two horizons a factor of four apart cannot pin down an exponent, so we did not extrapolate the measured one, which is close to zero, either.
Applied to the 4B optimum instead of the 1B one, the prior gives about $9\times10^{-4}$, close to the $8\times10^{-4}$ we used.
Every sweep run was stable.

\begin{table}[ht]
  \centering
  \caption{\textbf{Learning-rate sweeps} at two horizons.
  Final validation loss (DUO ELBO, nats per token); best per horizon in bold.}
  \label{tab:lr}
  \small
  \begin{tabular}{@{}lccccc@{}}
    \toprule
    \multicolumn{6}{@{}l}{\emph{1B tokens (960 steps)}} \\
    Peak LR    & $5\times10^{-4}$ & $8\times10^{-4}$ & $1.3\times10^{-3}$ & $2\times10^{-3}$ & $3.5\times10^{-3}$ \\
    Val.\ loss & 2.253 & 2.161 & 2.113 & \textbf{2.093} & 2.159 \\
    \midrule
    \multicolumn{6}{@{}l}{\emph{4B tokens (3,840 steps)}} \\
    Peak LR    & $7.5\times10^{-4}$ & $1.2\times10^{-3}$ & $1.8\times10^{-3}$ & $2.5\times10^{-3}$ & \\
    Val.\ loss & 1.5916 & 1.5683 & \textbf{1.5595} & 1.5624 & \\
    \bottomrule
  \end{tabular}
\end{table}

\paragraph{Decay.} The decay phase resumes the constant-rate checkpoint with its full state: optimiser moments, data position, step counter and weight average.
Only the schedule changes, so the run continues exactly where the constant phase left off.

\section{Training trajectories}
\label{app:trajectory}

\Cref{tab:traj-pt,tab:traj-sft} give the numbers behind \cref{fig:trajectory}.
All checkpoints use EMA weights.
The validation loss is the negative DUO ELBO on 130,400 held-out tokens from the four pretraining sources, with a fixed noise seed.
GSM8K is one decode of the 1,319 problems with a 1,024-token budget; MATH-500 is the mean of two decodes with a 2,048-token budget.
Both are in no-think mode.

\begin{table}[ht]
  \centering
  \caption{\textbf{Pretraining checkpoints.} Validation loss (nats per token), overall and per source.}
  \label{tab:traj-pt}
  \footnotesize
  \begin{tabular}{@{}lrrrcccccc@{}}
    \toprule
    Phase & Step & Tokens & FLOPs & Loss & Raw weights & Web & Math & Code rewriting & Code QA \\
    \midrule
    Constant & 4,860 & 5.0B & 9.9e19 & 1.766 & 1.854 & 3.089 & 0.934 & 1.174 & 1.355 \\
    Constant & 9,700 & 10.0B & 2.0e20 & 1.566 & 1.670 & 2.820 & 0.775 & 1.023 & 1.159 \\
    Constant & 14,560 & 15.0B & 3.0e20 & 1.487 & 1.591 & 2.720 & 0.729 & 0.957 & 1.072 \\
    Constant & 19,400 & 20.0B & 4.0e20 & 1.445 & 1.554 & 2.650 & 0.698 & 0.930 & 1.039 \\
    Constant & 24,240 & 25.0B & 5.0e20 & 1.407 & 1.521 & 2.589 & 0.674 & 0.907 & 1.006 \\
    Constant & 29,100 & 30.0B & 6.0e20 & 1.397 & 1.510 & 2.572 & 0.676 & 0.896 & 0.993 \\
    Constant & 33,940 & 35.0B & 6.9e20 & 1.384 & 1.503 & 2.564 & 0.679 & 0.876 & 0.966 \\
    Decay & 38,800 & 40.0B & 7.9e20 & 1.338 & 1.380 & 2.500 & 0.634 & 0.844 & 0.930 \\
    Decay & 41,700 & 43.0B & 8.5e20 & 1.318 & 1.321 & 2.477 & 0.619 & 0.828 & 0.909 \\
    \bottomrule
  \end{tabular}
\end{table}

\begin{table}[ht]
  \centering
  \caption{\textbf{Fine-tuning checkpoints.} No-think accuracy (\%) and validation loss on the pretraining sample.
  Tokens and FLOPs count fine-tuning only.}
  \label{tab:traj-sft}
  \footnotesize
  \begin{tabular}{@{}lrrrccc@{}}
    \toprule
    Checkpoint & Step & Tokens & FLOPs & GSM8K & MATH-500 & Loss \\
    \midrule
    End of pretraining & -- & 0 & 0 & 0.0 & 0.6 & 1.318 \\
    Stable phase & 4,880 & 5.0B & 1.1e20 & 30.5 & 18.2 & 1.496 \\
    Stable phase & 9,760 & 10.0B & 2.2e20 & 38.1 & 21.1 & 1.546 \\
    Stable phase & 14,620 & 15.0B & 3.3e20 & 41.4 & 24.5 & 1.572 \\
    Stable phase & 19,500 & 20.0B & 4.5e20 & 45.3 & 24.8 & 1.608 \\
    Stable phase & 24,360 & 25.0B & 5.6e20 & 46.9 & 27.4 & 1.632 \\
    Stable phase & 29,240 & 30.0B & 6.7e20 & 50.6 & 25.7 & 1.657 \\
    End of stable phase & 34,120 & 35.0B & 7.8e20 & 51.6 & 28.0 & 1.680 \\
    \midrule
    \ckLong{} & 39,400 & 40.4B & 9.0e20 & 54.4 & 27.7 & 1.693 \\
    \ckShort{} & 39,400 & 40.5B & 9.0e20 & 68.1 & 35.0 & 1.645 \\
    \ckSFT{} & 43,190 & 44.2B & 9.7e20 & 69.4 & 37.7 & 1.660 \\
    \bottomrule
  \end{tabular}
\end{table}

\section{Looped depth and loopholing in detail}
\label{app:loops}

\paragraph{Sampling the number of loops.} The number of loops $S$ is sampled once per micro-batch, and every GPU uses the same value.
The draw comes from a random generator that is reseeded at every optimiser step from the run seed and the step number, with no dependence on the GPU rank, so all ranks run the same depth at the same time.
No GPU finishes a one-loop micro-batch and then sits idle at the gradient synchronisation while another is still running four loops, so each step costs the time of one depth, not of the deepest rank.
Under sharded data parallelism this is also required for correctness: every executed block issues its own weight all-gather and gradient reduce-scatter, so GPUs running different depths would issue different numbers of collectives and stall.
The model still sees every depth.
$S$ varies from one micro-batch to the next, and each optimiser step ($2^{20}$ tokens, eight accumulation micro-batches on eight GPUs) averages gradients over eight independent draws.
Both loopholing passes of a micro-batch use the same $S$, so the latent is produced at the same depth that reads it.
Because $S$ depends only on the seed, the step and the micro-batch index, a resumed run reproduces it exactly.

\paragraph{Stability.} Parcae \citep{prairie2026parcae} instead samples the depth per sequence within a micro-batch, to reduce loss spikes.
We keep a single depth per micro-batch so that all GPUs stay in lockstep, and we did not run into instability.
In the logged steps of all stages we saw no loss spikes, no NaNs and no divergence.
During fine-tuning the gradient norm spiked twice, to 5.1 and 8.3 against a typical 0.2; each spike lasted a single logged step and was clipped to 1.0, and the loss stayed within its normal step-to-step range.

\paragraph{Training depth without truncation.} Huginn \citep{geiping2025huginn} samples the number of recurrences from a log-normal Poisson distribution with mean 32 and backpropagates only through the last 8, and Parcae sets the backward depth to half the mean training recurrence.
The evidence suggests, however, that looping well beyond the trained depth buys little at inference.
Parcae finds that test-time gains plateau near the mean training recurrence, so the training depth sets the ceiling for test-time scaling, and that truncation significantly hurts extrapolation to both fewer and more recurrences.
Huginn's accuracy likewise saturates after about 8 to 12 iterations without few-shot context, well below its training mean of 32, although the exact point depends on the task.
Truncation therefore pays for a training depth that inference cannot use.
We instead set the maximum training depth equal to the inference depth ($S\le4$ in training, $S=4$ at inference) and backpropagate through every iteration of the core.
A four-loop micro-batch executes 29 blocks, and the training average is 21.5 blocks (19.5 GFLOP per token on 8K-token rows).
The activations of all iterations fit in memory without activation checkpointing, at about 98\,GB per H200 with two rows per GPU.

\paragraph{Loopholing in training and decoding.} Training has no earlier denoising pass to take a latent from, so each micro-batch is run through the model twice, following \citet{loopholing2025}.
The first pass uses the same noisy sequence and the same noise levels as the second, with no latent, and runs without gradients.
Its last hidden state for the noisy half of the row, taken before the final normalisation, becomes the latent.
The second pass is the one that is trained and scored.
Each row reads the latent with probability 0.9 and a zero latent otherwise, and the coin is flipped per row rather than once per batch.
No gradient flows into the first pass, so the extra cost is one forward pass without a backward.
Only the noisy stream reads a latent.
The clean stream never does, and it cannot see the noisy stream, so a committed block's representation depends only on its tokens and the blocks before it.

Decoding follows the same rule.
Within a block, each denoising pass reads the latent of the pass before it.
Once all 32 positions are decided, the block's tokens are written into the clean stream and re-encoded at noise level zero without a latent, and the resulting keys and values replace the block's noisy entries in the key-value cache.
The latent from the block's last pass is discarded, and the next block starts with no latent.
The hidden information that loopholing preserves therefore never crosses a block boundary: between blocks only the committed tokens are carried forward, as in an autoregressive model.
In our batched decoding engine, re-encoding a committed block costs no extra forward pass, because it runs in the same forward pass as the next block's first denoising pass.

\paragraph{Why the normalisation has no bias.} A train/decode mismatch existed in an earlier version of our code, inherited from an LDDM-style implementation, and no model reported here is affected by it.
That code normalised the latent with an affine LayerNorm, whose learned bias $b$ makes ``no latent'' differ from nothing: a zero vector passed through the norm gives $\mathrm{LN}(0)=b$.
The code was also inconsistent about this case.
The first training pass, the one that produces the latent, skipped the norm and saw the bare embeddings $x$, while the decoder's first pass on each block applied it and saw $x+b$.
The second pass therefore learned to read latents computed from $x$, but at decoding time it received latents computed from $x+b$, an input it had never seen.
The two agree only while $b$ is zero, its value at initialisation, which is why our tests did not catch it at first.
On a test model with perturbed weights, the cached block decode differed from the dense forward pass by 26\%.
We removed the bias before any production training, following DiffusionGemma \citep{diffusiongemma2026}, whose self-conditioning module has no biases and maps a zero signal to exactly zero.
Like DiffusionGemma, we decide per row whether a row reads the latent in training, though at LDDM's rate of 0.9 rather than its 0.5, and our latent remains LDDM's, the last hidden state of the previous pass.
Every model trained for this report uses the bias-free norm.
With it, every pass without a latent sees the same input, the bare token embeddings: the first training pass, the 10\% of rows trained without a latent, and the decoder's first pass on each block.

\section{Fine-tuning mixture}
\label{app:sft-data}

\paragraph{violetto-sft-v1-math.} This is our largest mathematics source: 1.45M documents and 8.27B tokens, 20.5\% of the SFT mixture, and about 70\% of the mathematics tokens that carry reasoning.
We generated it ourselves.
The prompts come from the mathematics subset of NVIDIA's Nemotron-Pretraining-SFT-v1.
There, each row is a synthetic problem with a solution written by another model (Qwen2.5-32B-Instruct together with Qwen2.5-Math-72B, Qwen3-30B-A3B together with Qwen3-235B-A22B, Qwen2.5-Math-72B alone, or DeepSeek-R1).
We kept only the problem statements, parsed from the dataset's several text layouts, and discarded the original solutions.
Translated rows and prompts in non-Latin scripts were skipped, and decontaminating the prompt pool against our benchmarks removed 2,614 prompts.

We then answered a random sample of these prompts with Limite 1B Violetto \citep{violetto2025}, a 1B reasoning model, using vLLM with the model's own chat template, temperature 0.6, top-p 0.95, a fixed seed per prompt and a 16K-token context.
We kept only generations that finished on their own with exactly one closing \texttt{</think>}, and split each into the reasoning and the answer.
Of 2.88M prompts answered, 1.39M (48\%) ran out of tokens before answering and were discarded.
The remaining 1.49M were then filtered by the mixture's length limit, cross-dataset prompt deduplication and decontamination.
Deduplication placed Violetto right after the verified mathematics sets, so where DeepMath or Nemotron's verified post-training mathematics covers the same prompt, their answers replace Violetto's.
Violetto's answers are not verified against reference answers, which these synthetic prompts often lack.
In a manual check of 100 random kept samples, 99 final answers were correct and one was ambiguous in form.
That sample is biased towards easier prompts, since the generations that ran out of tokens were discarded, although the problems are still harder than GSM8K.

\paragraph{pleias-synth-en.} This is the English part of SYNTH \citep{langlais2026synth}, a fully synthetic corpus released by Pleias for training language models in a single stage.
SYNTH amplifies about 58.7k seed documents: the roughly 50k Wikipedia ``vital articles'', plus specialised articles in law, medicine and chemistry and some Wikibooks pages.
Fine-tuned generator models write queries grounded in these seeds, together with reasoning traces and answers, covering tasks such as factual recall, retrieval-augmented answering with cited sources, arithmetic, editing, creative writing and multiple-choice questions.
The reasoning traces use a compact ``stenographic'' notation with logical, epistemic and verification markers instead of natural-language chains of thought.
The full corpus has about 80B tokens in eight languages, about 20\% of them not English.
We use only the English rows: 14.9M documents and 11.97B tokens, 29.6\% of the SFT mixture and its largest single source.
Its samples are short, with a median of about 0.8k tokens, and provide most of the general reasoning in the mixture.
We processed the first 125 of SYNTH's 500 shards (19.5M rows) and kept English rows of four exercise types: memorisation (94.1\% of the kept rows), multiple choice (2.7\%), mathematics exercises (2.1\%) and mathematics multiple choice (1.1\%); 8-gram decontamination then removed 16 rows.

\paragraph{Stable-phase recipe.} Documents are at most 16,352 tokens long.
Training warms up for 48 steps and uses batches of 1,048,576 tokens (64 rows of 16,384).
The learning rate comes from a four-point sweep on a 1B-token horizon, whose best value, $4\times10^{-4}$, we scaled to the 40B-token horizon with the exponent of \citet{bjorck2025lr}.

\paragraph{Decontamination.} Every fine-tuning source was decontaminated with the same 8-gram check as the pretraining data.
It removed about 130,600 rows from 23 datasets, among them 86,068 from OpenMathInstruct-2, mostly copies of MATH, MMLU and MMLU-Pro test questions.
Source splits could not be trusted: some training splits contain APPS test problems, for instance, so code sets that had been filtered by split still held thousands of benchmark problems until they were matched by text.
A later scan of the tokenized SFT mixture at a lower threshold of 0.5 found no verbatim copy of any HumanEval, MBPP, LiveCodeBench or BigCodeBench problem.

\begin{table}[H]
  \centering
  \caption{\textbf{The SFT mixture.} 22,992,485 documents and 40.39B tokens; documents of at most 16,352 tokens.
  The stable phase consumed 35.0B of these tokens, the same 86.7\% of every source.
  Licences as declared on each source's Hugging Face card; CC BY(-SA) means CC BY 4.0 and CC BY-SA 4.0 parts.
  $^{a}$Prompts from NVIDIA's Nemotron-Pretraining-SFT-v1 under the NVIDIA Data Agreement for Model Training, answered by Limite 1B Violetto (Apache 2.0).
  $^{b}$NVIDIA Data Agreement for Model Training.
  $^{c}$No licence declared on its card; Apache 2.0 is the licence of its parent dataset, OpenThoughts-114k.}
  \label{tab:sft-data}
  \footnotesize
  \setlength{\tabcolsep}{4pt}
  \begin{tabular}{@{}lrrrl@{}}
    \toprule
    Source & Documents & Tokens & Share & Licence \\
    \midrule
    pleias-synth-en                          & 14,912,998 & 11.971B & 29.6\% & CC BY 4.0 \\
    nemotron-post-training-v1-stem           & 2,934,312  & 9.425B  & 23.3\% & CC BY 4.0 \\
    violetto-sft-v1-math                     & 1,446,280  & 8.267B  & 20.5\% & NVIDIA agreement$^{a}$ \\
    nemotron-sft-v1-code-r1                  & 1,365,167  & 4.671B  & 11.6\% & NVIDIA agreement$^{b}$ \\
    kodcode-v1-sft-r1-dedup                  & 266,376    & 1.244B  & 3.1\%  & CC BY-NC 4.0 \\
    openmathreasoning-cot-dedup              & 134,949    & 0.787B  & 1.9\%  & CC BY 4.0 \\
    openr1-math-220k-dedup                   & 171,983    & 0.782B  & 1.9\%  & Apache 2.0 \\
    synthetic-2-sft-verified                 & 82,019     & 0.546B  & 1.4\%  & unspecified \\
    deepmath-103k-dedup                      & 91,902     & 0.388B  & 1.0\%  & MIT \\
    nemotron-sft-math-v3-cot-8k-dedup        & 67,817     & 0.333B  & 0.8\%  & CC BY(-SA) 4.0 \\
    openmathinstruct-2-unique                & 603,381    & 0.292B  & 0.7\%  & CC BY 4.0 \\
    reasoning-gym                            & 76,793     & 0.250B  & 0.6\%  & Apache 2.0 (generated) \\
    nemotron-post-training-v1-math-new       & 27,930     & 0.231B  & 0.6\%  & CC BY 4.0 \\
    openthoughts-114k-math-dedup             & 33,046     & 0.206B  & 0.5\%  & Apache 2.0$^{c}$ \\
    dolci-think-sft-python-dedup             & 62,269     & 0.202B  & 0.5\%  & ODC-BY \\
    nemotron-sft-math-v4-cot-8k-dedup        & 55,643     & 0.195B  & 0.5\%  & CC BY(-SA) 4.0 \\
    numinamath-1.5-dedup                     & 263,971    & 0.132B  & 0.3\%  & Apache 2.0 \\
    nemotron-sft-v1-code-r1-no-reasoning-chat & 281,364   & 0.107B  & 0.3\%  & NVIDIA agreement$^{b}$ \\
    opencodereasoning-2-cpp-critique         & 12,799     & 0.093B  & 0.2\%  & CC BY 4.0 \\
    opencodereasoning-2-python-critique      & 10,796     & 0.076B  & 0.2\%  & CC BY 4.0 \\
    nemotron-post-training-v2-stem-new       & 66,580     & 0.049B  & 0.1\%  & CC BY 4.0 \\
    opencodereasoning-2-python-dedup         & 5,926      & 0.046B  & 0.1\%  & CC BY 4.0 \\
    opencodereasoning-2-cpp-dedup            & 5,073      & 0.040B  & 0.1\%  & CC BY 4.0 \\
    nemotron-math-proofs-v3                  & 9,419      & 0.026B  & 0.1\%  & CC BY 4.0 \\
    nemotron-post-training-v1-code-new       & 1,446      & 0.017B  & $<$0.1\% & CC BY 4.0 \\
    rstar-coder-seed-sft-dedup               & 2,246      & 0.015B  & $<$0.1\% & CC BY 4.0 \\
    \bottomrule
  \end{tabular}
\end{table}

\section{Decay mixtures}
\label{app:decay-data}

\paragraph{The short-solution mixture.} \Cref{tab:cm2} lists the mixture.
Three of its sets come from our own pipeline.
The on-policy traces are sampled from \ckLong{} and kept only if the answer is correct and the reasoning closes within 2K tokens without the word ``wait''; each is cut after the line that derives the answer.
For 40\% of the code rows, a short plan written by Qwen3.6-35B-A3B fills the think block, kept only if the code that follows passes its tests.
The third set holds verified rewrites of MBPP-style problems.

\paragraph{No-think rows.} Ten percent of the OpenMathInstruct-2 and NuminaMath rows are written as explicit no-think rows, whose answer is the full worked solution, and the random reasoning drop is disabled for those sources.
The earlier version of the mixture, which gave \ckShortZero{}, put the worked solution inside the think block and only a bare \texttt{\textbackslash boxed\{\}} in the answer.
The random 10\% drop then produced about 300K rows that map a question directly to a boxed number, and no-think accuracy on GSM8K collapsed to 8.6\%.

\paragraph{Science.} The science data of the final decay, Nemotron SFT science v2, contributes 2.36M examples and 3.42B tokens.
Its documents are capped at 8,160 tokens, which dropped 302,712 longer ones, and have a median length of 812 tokens.
Its own decontamination removed 63 rows.

\paragraph{Decontamination.} The pretraining data and the SFT mixture were checked with the word 8-gram test of \cref{app:pretraining,app:sft-data}, and every flagged match was reviewed individually, so every checkpoint up to the end of the stable phase, and \ckLong{}, which decays on the same mixture, saw no benchmark item.
The short-solution mixtures were built separately and checked with a weaker test: 13-gram overlap against HumanEval, MBPP, GSM8K and MATH-500, plus a match on function names for code.
A 13-gram test misses benchmark items shorter than thirteen words, and many MBPP prompts and MATH-500 problems are a single line.
An 8-gram scan of the final decay stage afterwards found 17 MBPP test problems in 78 documents (75 from opc-sft-educational, two from KodCode-V1 and one from self-oss-instruct), one MATH-500 problem in four NuminaMath-CoT documents, and no GSM8K problem.
These documents reached \ckShort{} and every later checkpoint, including the released models, and can raise MBPP by at most 3.4 points (17 of 500 problems) and MATH-500 by at most 0.2; the earlier mixture of \ckShortZero{} was not scanned.
We rescored the saved outputs of \basil{}~1B without the flagged problems.
Without the MATH-500 problem, accuracy changes by $-0.1$ to $+0.1$ points across the stepwise, LS and DAG decoders in both modes.
The 17 MBPP problems (task IDs 33, 59, 80, 82, 89, 90, 135, 139, 163, 194, 232, 269, 276, 309, 379, 389 and 460) are elementary one-line tasks, such as the volume of a sphere, the area of a rectangle, a decimal-to-binary conversion or the larger of two numbers.
\ckLong{}, which never saw these documents, already solves 8 of them in think mode, as many as \ckShort{} and as \basil{}~1B with stepwise decoding or LS, and \ckSFT{} solves 6.
On the remaining 483 problems, MBPP accuracy changes by $-0.03$ to $-0.05$ points for \ckSFT{} and by $-0.42$ to $-0.76$ points for \basil{}~1B across the stepwise, LS and DAG decoders, from 33.6\% to 33.1\% with stepwise decoding and from 35.0\% to 34.6\% with LS; \ckLong{} itself changes by $-0.78$ points in think mode.

\begin{table}[ht]
  \centering
  \caption{\textbf{The short-solution decay mixture.} 8.0M documents, 5.74B tokens, context 16,384.}
  \label{tab:cm2}
  \small
  \begin{tabularx}{\linewidth}{@{}lXr@{}}
    \toprule
    Group & Main sources (tokens) & Tokens \\
    \midrule
    Replay of the SFT mixture & pleias-synth 1,124M; Nemotron STEM 881M; violetto 772M;
      Nemotron code R1 160M; long ($>$4K) code and math traces removed & 3.25B \\
    Short verified mathematics & OpenMathInstruct-2 870M; NuminaMath-CoT 398M; on-policy
      and step-level traces & 1.28B \\
    Short verified code & OpenCodeInstruct (tests pass) 790M; KodCode-V1 239M; smaller
      instruction sets; Qwen-planned and on-policy sets & 1.10B \\
    Algorithmic Python text & opc-annealing-algorithmic & 0.11B \\
    \bottomrule
  \end{tabularx}
\end{table}

\section{Post-training details}
\label{app:posttraining}

\Cref{tab:hparams-post} lists the settings of every post-training stage.

\paragraph{Evaluation.} The scores of \cref{tab:post} come from our post-training harness with stepwise decoding.
MATH-500 in think mode is averaged over eight decodes with a 3,072-token budget and in no-think mode over two with 2,048, and GSM8K is one decode with 1,024.
The code and science means average HumanEval (four decodes), MBPP, GPQA-Diamond and a stratified sample of 280 MMLU-Pro questions (two decodes each) over both modes.
On \ckSFT{} the mathematics scores differ by 0.4 to 0.9 points from the lm-eval runs of \cref{tab:stages}, which use 8,192 tokens.
Reasoning closes on 96.1\% of MATH-500 and 99.6\% of GSM8K problems for \basil{}~1B, on 97.5\% and 99.5\% for \basil{}~1B-TSD, and on 49.5\% of MATH-500 for the naive sum of the experts.
The code expert in the table is the checkpoint that enters the merge.

\paragraph{Clipped GDSD.} $S_\theta$, $S_{\text{old}}$ and $S_{\text{ref}}$ are computed in fp32.
Where the clipped difference of \cref{eq:gdsd} reaches the band, its gradient is zero.
The penalty that keeps the policy close to the frozen reference is $\beta\,(S_\theta-S_{\text{ref}})^2/(2n_i)$, averaged like the loss.
Each batch of rollouts serves for four updates ($\mu=4$), each with fresh noise, and every score is estimated from two noise levels drawn uniformly from $[0.001,1]$ ($M=2$), with paired random seeds so that $S_\theta$, $S_{\text{old}}$ and $S_{\text{ref}}$ see the same noised sequence.
Each step samples 2 to 2.5 times as many prompts as it needs and drops those whose rollouts are all right or all wrong, which carry no advantage.
The reinforcement-learning stages update all weights of the model, not a low-rank adapter.

\paragraph{Warm-up RL.} 54 steps of 256 prompts with 8 rollouts each, 276K rollouts in all.

\paragraph{Weak subjects after warm-up RL.} \Cref{tab:subjects} breaks MATH-500 down by subject before and after the warm-up RL stage on GSM8K, with 16 samples per problem at temperature 0.2, a 1,024-token budget and think mode.
A problem with no correct sample out of 16 gives Clipped GDSD no signal.

\begin{table}[ht]
  \centering
  \caption{\textbf{MATH-500 by subject before and after warm-up RL.} pass@1 and pass@16 (\%), and the share of problems with no correct answer among 16 samples (\%).}
  \label{tab:subjects}
  \small
  \begin{tabular}{@{}lrcccccc@{}}
    \toprule
    & & \multicolumn{3}{c}{\ckSFT{}} & \multicolumn{3}{c}{After warm-up RL} \\
    \cmidrule(lr){3-5}\cmidrule(lr){6-8}
    Subject & Problems & pass@1 & pass@16 & 0/16 & pass@1 & pass@16 & 0/16 \\
    \midrule
    Algebra                & 124 & 62.9 & 88.7 & 11.3 & 66.1 & 89.5 & 10.5 \\
    Prealgebra             & 82  & 50.8 & 86.6 & 13.4 & 53.0 & 80.5 & 19.5 \\
    Counting \& probability & 38 & 25.3 & 68.4 & 31.6 & 31.1 & 63.2 & 36.8 \\
    Geometry               & 41  & 29.1 & 58.5 & 41.5 & 31.2 & 68.3 & 31.7 \\
    Number theory          & 62  & 25.9 & 67.7 & 32.3 & 28.3 & 72.6 & 27.4 \\
    Precalculus            & 56  & 20.6 & 44.6 & 55.4 & 21.9 & 53.6 & 46.4 \\
    Intermediate algebra   & 97  & 19.2 & 48.5 & 51.5 & 20.3 & 50.5 & 49.5 \\
    \midrule
    All                    & 500 & 37.5 & 69.0 & & 39.9 & 70.6 & \\
    \bottomrule
  \end{tabular}
\end{table}

\paragraph{Dual-mode SFT.} A LoRA of rank 128 ($\alpha=64$) trains for 600 steps of 72 sequences of up to 1,536 tokens, with AdamW at $7.5\times10^{-5}$ and an EMA of 0.99, on six H200 GPUs.
\Cref{tab:dualsft} gives the data.
Sigma-8B-instruct\footnote{\url{https://huggingface.co/nvidia/Nemotron-Labs-Sigma-8B-instruct}} was prompted once per problem for brief reasoning followed by the final answer or code block.
A mathematics solution is kept
when its final \verb|\boxed{}| expression matches the reference under a symbolic checker
(Math-Verify), a code solution when it passes all of the problem's unit or input--output tests, and a science answer when its option letter matches the key.
The no-think form of a code or science example is the same generation with the reasoning removed, leaving the code block or ``The answer is (X).''
The 8,000 mathematics rows without reasoning share no problem with the Sigma-8B mathematics rows and keep their short worked steps, so in no-think mode the model still shows its working rather than a bare number.
Each of the 43,200 training draws picks a pool with the probabilities in the table.
The PrimeIntellect problems are the verifiable coding problems of PrimeIntellect as packaged in LLM360/guru-RL-92k (MIT), kept when a 7B model solves at least 35\% of attempts and with no 10-gram overlap with HumanEval or MBPP.
Sigma-8B outputs fall under the NVIDIA Nemotron Open Model License, OpenMathInstruct-2 under CC BY 4.0 and NuminaMath-CoT under Apache 2.0.

\begin{table}[ht]
  \centering
  \caption{\textbf{Dual-mode SFT data.} Rows used in each mode and the probability that a training draw comes from each pool.
  Sigma-8B is Sigma-8B-instruct; science rows are multiple-choice questions.}
  \label{tab:dualsft}
  \footnotesize
  \begin{tabular}{@{}llrrrr@{}}
    \toprule
    Domain & Source of the solutions & Rows & Think & No-think & Draws (th\,/\,nt) \\
    \midrule
    Mathematics & Sigma-8B & 22,635 & 22,635 & -- & 44\%\,/\,-- \\
    Mathematics & OpenMathInstruct-2 (6,999), NuminaMath-CoT (1,001) & 8,000 & -- & 8,000 & --\,/\,8\% \\
    Code & Sigma-8B, on KodCode, APPS, TACO, PrimeIntellect & 5,159 & 5,159 & 5,159 & 20\%\,/\,13\% \\
    Science & Sigma-8B, on SciQ (2,060), MMLU-aux (1,514), ARC-C (1,032) & 4,606 & 4,606 & 4,606 & 9\%\,/\,6\% \\
    \midrule
    Total & & 40,400 & 32,400 & 17,765 & 73\%\,/\,27\% \\
    \bottomrule
  \end{tabular}
\end{table}

\paragraph{Domain experts.} The math expert trains on 15,106 problems, 8,175 from NuminaMath, 3,449 from the MATH training set, 3,029 from the GSM8K training set and 453 from DAPO-Math, with a 2,048-token budget, for 100 steps of 256 prompts with 8 rollouts each (512K rollouts).
The code expert trains on six H200 GPUs with a 1,536-token budget, first for 54 steps on 7,900 execution-verified problems from KodCode-V1 (its LeetCode and APPS subsets), TACO, APPS and LeetCode, then for 32 steps on 6,197 problems from AceCode-87K with pass rates between 10\% and 85\%; its KL reference is reset to the first stage's result in between.
Its prompts come in two formats, a function signature with a docstring as in HumanEval and a description with example assertions as in MBPP.
Both pools were checked against the 164 HumanEval and 500 MBPP test problems and share no exact or 8-gram overlap with them.
The science expert trains for 40 steps on 12,100 multiple-choice questions, 8,000 from the auxiliary training set of MMLU, 3,000 from SciQ and 1,100 from the ARC-Challenge training set, with a 1,024-token budget.

\paragraph{Temporal self-distillation.} Prompts come in equal shares from mathematics, code and science; in the released round, 145 of 321 trajectories passed the reward gate.
For each block we sample three earlier states, one from each third of its decoding, and train on all of them in one parallel pass.
The reverse-KL anchor has weight $\beta=0.05$.
The released \basil{}~1B-TSD is the EMA (decay 0.95) after the 50 steps of the first of four rounds, trained with AdamW at a peak learning rate of $3\times10^{-6}$, 10 warm-up steps and cosine decay to 0.15 of the peak.

\section{Decoder results and the order DAG}
\label{app:engine}

\Cref{tab:decoders-full} gives the full decoder grid of \cref{sec:decoder-speed}.

\begin{table}[ht]
  \centering
  \caption{\textbf{All decoder settings, per benchmark.} Full test sets (2,483 problems), one H200, batch size 1, budgets of 2,048 tokens on MATH-500 and 1,024 on the other three.
  Accuracy (\%); speed in generated tokens per second; correct answers per minute; tokens committed per forward pass, averaged over the four benchmarks.
  Stepwise cells average MATH-500 over eight decodes and HumanEval over four; other cells are single decodes.}
  \label{tab:decoders-full}
  \footnotesize
  \setlength{\tabcolsep}{3.5pt}
  \begin{tabular}{@{}lllccccccrr@{}}
    \toprule
    Model & Decoder & Prec. & GSM8K & MATH-500 & MBPP & HumanEval & Mean & Tok/s & Corr./min & Tok/pass \\
    \midrule
    \basil{}~1B & Stepwise & bf16 & 72.4 & 46.5 & 34.0 & 45.3 & 49.5 & 394 & 41 & 0.92 \\
    \basil{}~1B & Stepwise & FP8 & 72.7 & 45.6 & 33.2 & 45.6 & 49.3 & 467 & 48 & 0.92 \\
    \basil{}~1B & LS & bf16 & 72.7 & 44.2 & 36.4 & 46.3 & 49.9 & 651 & 69 & 2.13 \\
    \basil{}~1B & LS & FP8 & 73.5 & 45.8 & 35.2 & 45.1 & 49.9 & 738 & 79 & 2.09 \\
    \basil{}~1B & EBS & bf16 & 72.9 & 46.8 & 33.6 & 45.1 & 49.6 & 821 & 89 & 2.33 \\
    \basil{}~1B & EBS & FP8 & 73.0 & 45.2 & 33.0 & 43.3 & 48.6 & 924 & 102 & 2.26 \\
    \basil{}~1B & GOF, no prefix & bf16 & 72.9 & 45.2 & 37.0 & 43.3 & 49.6 & 958 & 107 & 3.04 \\
    \basil{}~1B & GOF, no prefix & FP8 & 72.0 & 44.6 & 34.2 & 45.1 & 49.0 & 1,103 & 120 & 2.96 \\
    \basil{}~1B & GOF & bf16 & 71.0 & 45.6 & 35.4 & 42.7 & 48.7 & 1,016 & 109 & 3.14 \\
    \basil{}~1B & GOF & FP8 & 71.6 & 45.6 & 37.0 & 42.7 & 49.2 & 1,165 & 129 & 3.04 \\
    \basil{}~1B & OF & bf16 & 70.8 & 43.4 & 36.0 & 35.4 & 46.4 & 1,152 & 123 & 4.08 \\
    \basil{}~1B & OF & FP8 & 71.1 & 45.6 & 34.4 & 41.5 & 48.1 & 1,302 & 147 & 3.97 \\
    \midrule
    \basil{}~1B-TSD & Stepwise & bf16 & 72.9 & 46.6 & 34.0 & 46.9 & 50.1 & 394 & 43 & 0.91 \\
    \basil{}~1B-TSD & Stepwise & FP8 & 72.6 & 46.5 & 33.4 & 43.9 & 49.1 & 468 & 50 & 0.91 \\
    \basil{}~1B-TSD & LS & bf16 & 72.5 & 45.0 & 35.4 & 44.5 & 49.4 & 652 & 72 & 2.16 \\
    \basil{}~1B-TSD & LS & FP8 & 72.2 & 45.8 & 34.6 & 46.3 & 49.8 & 749 & 84 & 2.10 \\
    \basil{}~1B-TSD & EBS & bf16 & 72.1 & 46.0 & 34.4 & 51.2 & 50.9 & 903 & 105 & 2.59 \\
    \basil{}~1B-TSD & EBS & FP8 & 71.6 & 46.6 & 33.6 & 43.3 & 48.8 & 1,018 & 115 & 2.50 \\
    \basil{}~1B-TSD & GOF, no prefix & bf16 & 71.4 & 43.6 & 34.2 & 42.1 & 47.8 & 1,063 & 122 & 3.42 \\
    \basil{}~1B-TSD & GOF, no prefix & FP8 & 71.2 & 44.2 & 34.6 & 39.6 & 47.4 & 1,211 & 136 & 3.30 \\
    \basil{}~1B-TSD & GOF & bf16 & 70.6 & 41.6 & 33.4 & 45.1 & 47.7 & 1,139 & 128 & 3.58 \\
    \basil{}~1B-TSD & GOF & FP8 & 70.8 & 45.4 & 34.2 & 44.5 & 48.7 & 1,307 & 149 & 3.44 \\
    \basil{}~1B-TSD & OF & bf16 & 71.3 & 44.2 & 33.6 & 42.1 & 47.8 & 1,227 & 138 & 4.30 \\
    \basil{}~1B-TSD & OF & FP8 & 70.1 & 45.0 & 35.0 & 42.1 & 48.1 & 1,419 & 162 & 4.26 \\
    \bottomrule
  \end{tabular}
\end{table}

\Cref{tab:decoders-4k} repeats the grid with a budget of 4,096 tokens on MATH-500.
Every setting runs within 3\% of its speed at 2,048 tokens, and its mean accuracy changes by at most 1.1 points, up for some settings and down for others.

\begin{table}[H]
  \centering
  \caption{\textbf{All decoder settings with 4,096 tokens on MATH-500.} Full test sets (2,483 problems), one H200, batch size 1, 1,024 tokens on GSM8K, MBPP and HumanEval.
  Accuracy (\%); speed in generated tokens per second; correct answers per minute; tokens committed per forward pass.
  Stepwise cells average MATH-500 over eight decodes and HumanEval over four, other cells are single decodes; $^{*}$tokens per pass from an earlier run of the same setting with a 2,048-token MATH-500 budget.}
  \label{tab:decoders-4k}
  \footnotesize
  \setlength{\tabcolsep}{3.5pt}
  \begin{tabular}{@{}lllccccccrr@{}}
    \toprule
    Model & Decoder & Prec. & GSM8K & MATH-500 & MBPP & HumanEval & Mean & Tok/s & Corr./min & Tok/pass \\
    \midrule
    \basil{}~1B & Stepwise & bf16 & 72.4 & 47.0 & 34.0 & 45.3 & 49.7 & 397 & 40 & 0.92 \\
    \basil{}~1B & Stepwise & FP8 & 72.7 & 46.3 & 33.2 & 45.6 & 49.4 & 470 & 48 & 0.92 \\
    \basil{}~1B & LS & bf16 & 72.7 & 46.6 & 36.4 & 46.3 & 50.5 & 649 & 69 & 2.13$^{*}$ \\
    \basil{}~1B & LS & FP8 & 73.5 & 46.0 & 35.2 & 45.1 & 50.0 & 749 & 78 & 2.09 \\
    \basil{}~1B & EBS & bf16 & 72.9 & 47.0 & 33.6 & 45.1 & 49.6 & 813 & 87 & 2.33$^{*}$ \\
    \basil{}~1B & EBS & FP8 & 73.0 & 46.8 & 33.0 & 43.3 & 49.0 & 932 & 101 & 2.26 \\
    \basil{}~1B & GOF, no prefix & bf16 & 72.9 & 46.4 & 37.0 & 43.3 & 49.9 & 962 & 107 & 3.02 \\
    \basil{}~1B & GOF, no prefix & FP8 & 72.0 & 47.8 & 34.2 & 45.1 & 49.8 & 1,111 & 120 & 2.94 \\
    \basil{}~1B & GOF & bf16 & 71.0 & 45.6 & 35.4 & 42.7 & 48.7 & 1,022 & 108 & 3.12 \\
    \basil{}~1B & GOF & FP8 & 71.6 & 47.6 & 37.0 & 42.7 & 49.7 & 1,185 & 130 & 3.05 \\
    \basil{}~1B & OF & bf16 & 70.8 & 43.4 & 36.0 & 35.4 & 46.4 & 1,141 & 121 & 4.08$^{*}$ \\
    \basil{}~1B & OF & FP8 & 71.1 & 42.8 & 34.4 & 41.5 & 47.4 & 1,340 & 146 & 3.98 \\
    \midrule
    \basil{}~1B-TSD & Stepwise & bf16 & 72.9 & 46.9 & 36.6 & 48.2 & 51.2 & 395 & 43 & 0.91 \\
    \basil{}~1B-TSD & Stepwise & FP8 & 73.7 & 45.7 & 34.0 & 42.2 & 48.9 & 469 & 49 & 0.91 \\
    \basil{}~1B-TSD & LS & bf16 & 72.6 & 46.4 & 35.4 & 44.5 & 49.7 & 655 & 72 & 2.16$^{*}$ \\
    \basil{}~1B-TSD & LS & FP8 & 72.2 & 44.2 & 34.6 & 46.3 & 49.4 & 761 & 83 & 2.11 \\
    \basil{}~1B-TSD & EBS & bf16 & 72.1 & 43.0 & 34.4 & 51.2 & 50.2 & 898 & 103 & 2.59$^{*}$ \\
    \basil{}~1B-TSD & EBS & FP8 & 71.6 & 45.2 & 33.6 & 43.3 & 48.4 & 1,035 & 116 & 2.50 \\
    \basil{}~1B-TSD & GOF, no prefix & bf16 & 71.4 & 45.6 & 34.2 & 42.1 & 48.3 & 1,076 & 122 & 3.40 \\
    \basil{}~1B-TSD & GOF, no prefix & FP8 & 71.2 & 45.6 & 34.6 & 39.6 & 47.8 & 1,233 & 135 & 3.31 \\
    \basil{}~1B-TSD & GOF & bf16 & 70.6 & 45.6 & 33.4 & 45.1 & 48.7 & 1,155 & 129 & 3.58 \\
    \basil{}~1B-TSD & GOF & FP8 & 70.8 & 45.2 & 34.2 & 44.5 & 48.7 & 1,318 & 147 & 3.42 \\
    \basil{}~1B-TSD & OF & bf16 & 71.3 & 44.0 & 33.6 & 42.1 & 47.7 & 1,230 & 137 & 4.30$^{*}$ \\
    \basil{}~1B-TSD & OF & FP8 & 70.1 & 41.2 & 35.0 & 42.1 & 47.1 & 1,459 & 162 & 4.25 \\
    \bottomrule
  \end{tabular}
\end{table}

\paragraph{A recombining order DAG.} Speculative decoding for autoregressive models verifies a tree of alternative tokens.
In block diffusion, a second kind of alternative is more useful: the order in which positions are committed.
Committing position $j$ and then $j+1$ leads to the same state as the reverse order, so branches that differ only in order can be merged back into one, and the speculative tree becomes a directed acyclic graph.
With eight 32-token nodes per pass, which puts a pass of 256 positions near the H200's compute ridge point, the recombining order DAG decodes losslessly at 807 tokens per second in FP8 and 691 in bf16, 14.4\% and 12.4\% faster than a linear speculative chain (706 and 615), with 52.3\% of order branches recombining.
Adding the top-2 alternative token at each node, as an autoregressive token tree would, makes decoding slower (754 tokens per second): with 16 nodes, order swaps and recombinations succeed 41,617 times against 1,384 for second-choice tokens.

\section{The teacher-trace study}
\label{app:qwenmix}

\Cref{tab:qwenmix} gives the main runs of the second round of the teacher-trace study (\cref{sec:analysis-teacher}).
Qwen is Qwen3.6-35B-A3B, and self-traces are solutions sampled from \ckLong{}, kept when correct and short and cut after the answer.

\begin{table}[ht]
  \centering
  \caption{\textbf{Teacher traces against self-traces.}
  Each patch is a short fine-tune from the end of the stable phase (step 34,120); \ckLong{} is the reference.
  The last row adds the change made by the self-trace patch to the \ckLong{} weights.
  Stepwise decoding with up to 8,192 new tokens, on a 660-problem GSM8K subset and on MATH-500.
  Each cell gives accuracy (\%) and, in parentheses, the share of answers that hit the 8,192-token cap (\%).
  ``--'' marks evaluations not run.}
  \label{tab:qwenmix}
  \small
  \begin{tabular}{@{}lcccc@{}}
    \toprule
    & \multicolumn{2}{c}{GSM8K-660} & \multicolumn{2}{c}{MATH-500} \\
    \cmidrule(lr){2-3}\cmidrule(lr){4-5}
    & think & no-think & think & no-think \\
    \midrule
    \ckLong{} (reference) & 55.6 (21) & 55.8 (2) & 35.4 (54) & 29.4 (13) \\
    \midrule
    Full Qwen think traces & 43.5 (66) & -- & -- & -- \\
    Qwen think traces cut after the answer & 52.4 (6) & 53.8 (0) & 27.6 (39) & 26.0 (4) \\
    Short verified Qwen answers, no think & 55.0 (1) & 54.8 (0) & 28.8 (31) & 27.2 (3) \\
    \midrule
    Patch mixture without self-traces & 55.3 (1) & 54.2 (0) & 29.4 (12) & 30.6 (6) \\
    Patch mixture with 20\% self-traces & \textbf{63.9} (10) & 53.6 (0) & 34.2 (19) & 30.4 (8) \\
    \ckLong{} + self-trace patch & 62.1 (7) & 55.0 (1) & \textbf{36.6} (22) & \textbf{32.8} (6) \\
    \bottomrule
  \end{tabular}
\end{table}

\section{Compute and token accounting}
\label{app:compute}

\paragraph{Hardware.} All training ran on one node with eight NVIDIA H200 NVL GPUs (141\,GB each; NVLink within each group of four, PCIe across the groups), two AMD EPYC 9455 CPUs and 2.2\,TB of memory, with PyTorch 2.13 and Triton 3.7.
In fine-tuning at 16K context the trainer sustains about 15,500 tokens per second per GPU, or 311 to 318 TFLOPS, a model FLOPs utilisation of 37 to 38\% of the 835 TFLOPS dense bf16 peak, with 98\,GiB of peak memory.
Pretraining at 8K context ran at about 20,000 tokens per second per GPU.
Post-training also ran on H200 GPUs.

\paragraph{What is counted.} The GPU-hours and FLOPs of \cref{tab:compute} cover every training run on the path to the released models: pretraining, both phases of fine-tuning, warm-up RL with its rollouts and scoring, dual-mode SFT, the three experts, the merge and TSD.
They do not cover runs that did not lead to the released models, such as the ablations of \cref{sec:analysis} and the decay on the SFT mixture, nor evaluation, nor generating training data, which we report separately below.
For the other models in \cref{tab:baselines}, FLOPs are estimated from their reported training tokens alone, so they also leave out data generation and any cost their reports do not state.

\paragraph{Released models.} \Cref{tab:compute} lists tokens and GPU-hours per stage.
GPU-hours are estimated from checkpoint timestamps assuming continuous runs.
We count FLOPs with the trainer's analytic count of the operations in each forward and backward pass, which includes the doubled clean-and-noisy row, the loopholing pass and the expected number of loops: about $2.0\times10^{10}$ FLOPs per input token at 16K context, and $1.85\times10^{21}$ FLOPs for pretraining and fine-tuning.
Post-training, with about 1.2M rollouts and their scoring, the dual-mode fine-tune and TSD, adds 0.07 to $0.15\times10^{21}$, under 8\%, for $\approx2.0\times10^{21}$ in total.
This is 3.5 times the usual $6ND$ estimate ($5.3\times10^{20}$ for $N=1.0$B and $D=89$B): the doubled row accounts for a factor of about two, and the loopholing pass and looped depth for about 1.4.
Token counts are packed positions: of the 89.0B, 87.2B are document tokens and 1.8B (2.0\%) are padding, which fills the end of each row and aligns each document to a 32-token block.
The padding share is 1.6\% in pretraining, 2.1\% in the stable phase of fine-tuning and 3.6\% in its decay, whose short solutions leave more partly filled blocks.

Generating training data is not included in these totals.
The self-traces of the decay mixtures took 31.6 H200 GPU-hours, the Qwen3.6-35B-A3B traces and code plans of the teacher-trace study and the decay mixtures 32.0, the Sigma-8B data of dual-mode SFT about 70 to 77, estimated from file timestamps, and the TSD rollouts 0.2: about 135 to 140 GPU-hours in all, 7\% of the training cost.

\begin{table}[H]
  \centering
  \caption{\textbf{Tokens and compute of the released models.}}
  \label{tab:compute}
  \small
  \begin{tabular}{@{}lrrrr@{}}
    \toprule
    Stage & Steps & Tokens & GPUs & GPU-hours \\
    \midrule
    Pretraining, constant      & 33,940 & \multirow{2}{*}{43.73B} & 8 & $\approx$490 \\
    Pretraining, decay         & 7,760  &        & 8 & $\approx$113 \\
    SFT, stable phase          & 34,120 & 35.78B & 8 & $\approx$705 \\
    SFT, decay phase           & 9,070  & 9.51B  & 8 & $\approx$190 \\
    \midrule
    Warm-up RL (GSM8K)         & 54     & --     & 8 & 28.8 \\
    Dual-mode SFT              & 600    & --     & 6 & $\approx$1--1.5 \\
    Math expert (RL)           & 100    & --     & 8 & $\approx$260 \\
    Code expert (RL)           & 54\,+\,32 & --  & 6 & 79.2 \\
    Science expert (RL)        & 40     & --     & 6 & 27.2 \\
    SVD polar merge            & --     & --     & 1 & $<$0.01 \\
    Temporal self-distillation & 50     & --     & 6 & 0.4 \\
    \midrule
    \textbf{Total}             &        & \textbf{$\approx$89.0B} & & \textbf{$\approx$1,900} \\
    \bottomrule
  \end{tabular}
\end{table}

\section{Evaluated models}
\label{app:models}

\Cref{tab:settings} lists the serving engine, precision, token budget and decoding setting of every model in \cref{tab:baselines}, and \cref{tab:models} its checkpoint.
Where two budgets are given, the first applies to MATH-500 and the second to GSM8K, MBPP and HumanEval; a single budget applies to all four.
$k$ is the number of draft tokens, and hashes in parentheses are Hugging Face revisions.

\begin{table}[H]
  \centering
  \caption{\textbf{How each model was run.} Engine, precision, generation budget in tokens and decoding setting for every row of \cref{tab:baselines}; all on one H200 at batch size 1.
  $^{a}$FP8 linear projections with the output head in bf16. $^{b}$256 on GSM8K and MBPP. $^{c}$256 on GSM8K.}
  \label{tab:settings}
  \scriptsize
  \setlength{\tabcolsep}{3pt}
  \begin{tabularx}{\linewidth}{@{}l>{\raggedright\arraybackslash}p{2.6cm}lr>{\raggedright\arraybackslash}X@{}}
    \toprule
    Model & Engine & Precision & Budget & Decoding \\
    \midrule
    \basil{}~1B, \basil{}~1B-TSD & \basil{} engine & bf16 or FP8$^{a}$ & 2,048/1,024 & LS, EBS, GOF or OF (\cref{sec:analysis-eb}) \\
    DiffusionGemma-26B & vLLM & bf16 & 2,048/1,024 & 256-token canvas, EB 0.1 \\
    Uno-7B, Uno-0.9B, tree & nano-vLLM, FA3 & bf16 & 2,048/1,024 & block 16, tree 60, top-$k$ 32 \\
    FLARE-4B, think & SGLang & bf16 & 4,096 & self-speculative, $T$ 0.6, top-$p$ 0.95, top-$k$ 20 \\
    FLARE-4B, no-think & SGLang & bf16 & 2,048/1,024 & self-speculative, greedy \\
    LLaDA-2.1-mini & SGLang (speed mode) & bf16 & 2,048/1,024 & greedy \\
    SDAR-1.7B & official PyTorch & bf16 & 1,024/512 & block 32, 32 steps, threshold 0.9 \\
    LLaDA-1.5-8B & official PyTorch & bf16 & 512/256 & block 32, 32 steps, threshold 0.9 \\
    LLaDA-8B + Fast-dLLM & Fast-dLLM, prefix cache & bf16 & 512$^{b}$ & threshold 0.9 \\
    Dream-7B + Fast-dLLM & Fast-dLLM, dual cache & bf16 & 512$^{c}$ & threshold 0.9 \\
    Qwen3-1.7B, think & vLLM & bf16 & 4,096 & $T$ 0.6, top-$p$ 0.95, top-$k$ 20 \\
    Qwen3-1.7B + EAGLE-3, think & vLLM, EAGLE-3 ($k$ 5) & bf16 & 4,096 & $T$ 0.6, top-$p$ 0.95, top-$k$ 20 \\
    Qwen3-1.7B + EAGLE-3, no-think & vLLM, EAGLE-3 ($k$ 5) & bf16 & 2,048/1,024 & greedy \\
    Qwen3-1.7B, no-think & vLLM & FP8 & 2,048/1,024 & greedy \\
    DeepSeek-R1-Distill-Qwen-1.5B & vLLM & FP8 & 4,096 & $T$ 0.6, top-$p$ 0.95 \\
    MobileLLM-R1.5-950M & vLLM & bf16 & 4,096 & $T$ 0.6, top-$p$ 0.95 \\
    Gemma-3-1B-IT & vLLM & bf16 & 2,048/1,024 & greedy \\
    Llama-3.2-1B-IT + EAGLE-3 & vLLM, EAGLE-3 ($k$ 5) & bf16 & 2,048/1,024 & greedy \\
    Llama-3.2-1B-IT & vLLM & FP8 & 2,048/1,024 & greedy \\
    SmolLM2-1.7B-Instruct & vLLM & bf16 & 2,048/1,024 & greedy \\
    OLMo-2-1B-Instruct & vLLM & bf16 & 2,048/1,024 & greedy \\
    \bottomrule
  \end{tabularx}
\end{table}

\begin{table}[H]
  \centering
  \caption{\textbf{Checkpoints of the evaluated models.}}
  \label{tab:models}
  \scriptsize
  \setlength{\tabcolsep}{3pt}
  \begin{tabularx}{\linewidth}{@{}l>{\raggedright\arraybackslash}X@{}}
    \toprule
    Model & Checkpoint \\
    \midrule
    DiffusionGemma-26B & \texttt{\scriptsize google/diffusiongemma-26B-A4B-it} \\
    Uno-7B, tree & \texttt{\scriptsize IFM/K2-Horizon-7B (586b03f0) + LoRA IFM/K2-Horizon-7B-Uno (ec92bbd7)} \\
    Uno-0.9B, tree & \texttt{\scriptsize IFM/K2-Horizon-0.9B (ee770e71) + LoRA IFM/K2-Horizon-0.9B-Uno (b0d8896a)} \\
    FLARE-4B, think & \texttt{\scriptsize yuchen-zhu-zyc/HybridDiffusion-4B} \\
    FLARE-4B, no-think & \texttt{\scriptsize yuchen-zhu-zyc/HybridDiffusion-4B} \\
    LLaDA-2.1-mini & \texttt{\scriptsize inclusionAI/LLaDA2.1-mini} \\
    SDAR-1.7B & \texttt{\scriptsize JetLM/SDAR-1.7B-Chat-b32} \\
    LLaDA-1.5-8B & \texttt{\scriptsize GSAI-ML/LLaDA-1.5} \\
    LLaDA-8B + Fast-dLLM & \texttt{\scriptsize GSAI-ML/LLaDA-8B-Instruct} \\
    Dream-7B + Fast-dLLM & \texttt{\scriptsize Dream-org/Dream-v0-Instruct-7B} \\
    Qwen3-1.7B, think & \texttt{\scriptsize Qwen/Qwen3-1.7B} \\
    Qwen3-1.7B + EAGLE-3, think & \texttt{\scriptsize Qwen/Qwen3-1.7B + AngelSlim/Qwen3-1.7B\_eagle3 ($k$ 5)} \\
    Qwen3-1.7B + EAGLE-3, no-think & \texttt{\scriptsize Qwen/Qwen3-1.7B + AngelSlim/Qwen3-1.7B\_eagle3 ($k$ 5)} \\
    Qwen3-1.7B, no-think & \texttt{\scriptsize Qwen/Qwen3-1.7B} \\
    DeepSeek-R1-Distill-Qwen-1.5B & \texttt{\scriptsize deepseek-ai/DeepSeek-R1-Distill-Qwen-1.5B} \\
    MobileLLM-R1.5-950M & \texttt{\scriptsize facebook/MobileLLM-R1.5-950M} \\
    Gemma-3-1B-IT & \texttt{\scriptsize google/gemma-3-1b-it} \\
    Llama-3.2-1B-IT + EAGLE-3 & \texttt{\scriptsize meta-llama/Llama-3.2-1B-Instruct + ViezeVingertjes/Llama-3.2-1B-Instruct-EAGLE3 ($k$ 5)} \\
    Llama-3.2-1B-IT & \texttt{\scriptsize meta-llama/Llama-3.2-1B-Instruct} \\
    SmolLM2-1.7B-Instruct & \texttt{\scriptsize HuggingFaceTB/SmolLM2-1.7B-Instruct} \\
    OLMo-2-1B-Instruct & \texttt{\scriptsize allenai/OLMo-2-0425-1B-Instruct} \\
    \bottomrule
  \end{tabularx}
\end{table}

\section{LiveCodeBench v6}
\label{app:lcb}

\Cref{tab:lcb} gives the per-difficulty results summarised in \cref{sec:baselines}.

\begin{table}[H]
  \centering
  \caption{\textbf{LiveCodeBench v6}, 175 problems released from January to April 2025. Greedy decoding, budget of 2,048 tokens, bf16, graded on public and hidden tests.
  \basil{} uses stepwise decoding.
  Code is the share of answers that contain a code block; reasoning models that stop inside their reasoning write none.}
  \label{tab:lcb}
  \small
  \begin{tabular}{@{}llrrrrrr@{}}
    \toprule
    Model & Mode & All & Easy & Medium & Hard & From Feb. & Code (\%) \\
    \midrule
    \basil{}~1B & no think & 8.0 & 30.2 & 0.0 & 1.2 & 5.3 & 100 \\
    \basil{}~1B & think & 7.4 & 27.9 & 0.0 & 1.2 & 7.6 & 100 \\
    \basil{}~1B-TSD & no think & 5.7 & 20.9 & 0.0 & 1.2 & 6.9 & 100 \\
    \basil{}~1B-TSD & think & 5.7 & 23.3 & 0.0 & 0.0 & 5.3 & 100 \\
    \midrule
    Llama-3.2-1B-Instruct & & 3.4 & 14.0 & 0.0 & 0.0 & 4.6 & 97 \\
    Gemma-3-1B-IT & & 2.3 & 9.3 & 0.0 & 0.0 & 1.5 & 99 \\
    OLMo-2-1B-Instruct & & 0.0 & 0.0 & 0.0 & 0.0 & 0.0 & 100 \\
    MobileLLM-R1.5-950M & think & 0.0 & 0.0 & 0.0 & 0.0 & 0.0 & 0 \\
    DeepSeek-R1-Distill-Qwen-1.5B & think & 8.0 & 32.6 & 0.0 & 0.0 & 6.9 & 9 \\
    Qwen3-1.7B & think & 8.0 & 32.6 & 0.0 & 0.0 & 6.9 & 8 \\
    Qwen3-1.7B & no think & \textbf{16.6} & \textbf{58.1} & \textbf{7.7} & 0.0 & \textbf{15.3} & 86 \\
    \bottomrule
  \end{tabular}
\end{table}

\section{Implementation of the DUO loss}
\label{app:loss}

\paragraph{The objective.} We train with the per-token loss of DUO \citep[Eq.~17]{sahoo2025duo}, written here as it is implemented.
Let $V=|\mathcal{V}|$ be the vocabulary size, $x_0$ the clean token, $x_t$ the noisy token, $\alpha$ the token's noise level and $\alpha'$ its time derivative, which is the constant $-(1-\varepsilon)$ under our log-linear schedule (\cref{eq:forward}).
Let $p$ be the model's predicted distribution over the clean token.
The loss compares two distributions over the noisy token, both scaled by $V$ so that their uniform part is $1$: the model's,
\begin{equation}
  y_j = (1-\alpha) + V\alpha\, p_j ,
\end{equation}
and the true one, evaluated at the observed token,
\begin{equation}
  \bar{x} = (1-\alpha) + V\alpha\,\mathbb{I}[x_t = x_0] .
\end{equation}
With $\kappa = (1-\alpha)/(V\alpha + 1 - \alpha)$, and $c=\kappa$ if $x_t = x_0$ and $c=1$ otherwise, the per-token loss is
\begin{equation}
  \ell = \frac{\alpha'}{V\alpha}\,
         \bigl(T_1 + T_2 + T_3 - T_4\bigr),
  \label{eq:duo-loss}
\end{equation}
where
\begin{align*}
  T_1 &= V\left(\frac{1}{\bar{x}} - \frac{1}{y_{x_t}}\right), \\
  T_2 &= c\left(\sum_{j=1}^{V} \log y_j - V \log y_{x_t}\right), \\
  T_3 &= \frac{V\alpha}{1-\alpha}
         \bigl(\log y_{x_0} - \log y_{x_t}\bigr)\,
         \mathbb{I}[x_t \neq x_0], \\
  T_4 &= \left((V-1)\,\kappa\,\mathbb{I}[x_t = x_0]
         - \frac{\mathbb{I}[x_t \neq x_0]}{\kappa}\right)\log\kappa .
\end{align*}
Since $\alpha' < 0$, $\ell \ge 0$.
The loss is exactly zero when the model puts all of its mass on $x_0$, because $T_4$ is the constant offset that makes the bound tight.
Averaged over $t$ and over the noise, a model that ignores its input scores about $\ln V$.
$T_2$ makes the loss expensive: it needs $\sum_j \log y_j$ over the whole vocabulary at every scored position.
$T_3$ carries a weight $V\alpha/(1-\alpha)$ that reaches about $6.5\times10^{7}$ at the clean end of the schedule ($V=65{,}536$, $\alpha=0.999$).
Wherever the model is confident, the loss is therefore a small difference of very large terms, which makes its numerics delicate.

\paragraph{The reference implementation.} The DUO repository (\texttt{DUO\_BASE.nll\_per\_token}) evaluates \cref{eq:duo-loss} with ordinary PyTorch operations on the full logits tensor.
The output layer produces logits of shape $N \times V$ for $N$ positions, and \texttt{log\_softmax} turns them into fp32 log-probabilities.
The loss then builds their exponential, $\bar{x}_\theta = V\alpha p + 1 - \alpha$, and its logarithm, each another fp32 tensor of shape $N \times V$, before gathering at $x_t$ and $x_0$ and reducing.
Autograd keeps the log-probabilities, the probabilities and $\bar{x}_\theta$ alive until the backward pass, which creates tensors of the same size again.
At DUO's own scale (the GPT-2 vocabulary of 50{,}257 tokens, 1{,}024-token sequences, small per-GPU batches) this is affordable; at ours it is not (\cref{tab:duo-loss-memory}).
Our kernel evaluates the same expression term by term, and keeps DUO's variable names (\texttt{term1}, \texttt{term2\_theta}, \texttt{term2\_offset}).
It never builds a vocabulary-sized tensor in fp32, and it keeps none alive between the forward and backward passes.

\paragraph{Our implementation.} The output projection and the loss are fused into a single autograd function, which runs four steps.
\begin{enumerate}[leftmargin=1.5em,itemsep=2pt,topsep=2pt]
  \item \textbf{Only scored positions reach the head.} The final hidden states of the noisy half of the row are gathered at the scored positions only.
  In pretraining that is every token.
  In fine-tuning it is the reasoning, the answer and the padding of the answer's last block; prompts are never projected.
  Clean-stream positions never reach the head at all.

  \item \textbf{The projection is chunked.} Rows are processed in chunks sized so that one chunk of logits stays under 4\,GiB, and the projection runs in bf16 on tensor cores.

  \item \textbf{A Triton kernel computes the loss and its gradient together.} It runs one program per row and makes three passes over the vocabulary, in tiles of 256 to 2{,}048 entries chosen by autotuning.
  The first pass computes the softmax normaliser with an online log-sum-exp, without forming $p$.
  The second accumulates $\sum_j \log y_j$ and $\sum_j q_j$, where $q_j = V\alpha\, p_j / y_j$.
  The third writes the gradient with respect to the logits $z$,
  \begin{equation}
    \frac{\partial \ell}{\partial z_j}
      = g\left(q_j w_j - p_j \sum_{k} q_k w_k\right),
  \end{equation}
  where $g$ is the token's weight in the reduction (see below) and
  \begin{equation}
    w_j = \frac{\alpha'}{V\alpha}
      \Bigl( c + \mathbb{I}[j = x_t]\,a_{x_t}
               + \mathbb{I}[j = x_0]\,a_{x_0} \Bigr),
  \end{equation}
  with the corrections at the noisy and the clean token
  \begin{equation*}
    a_{x_t} = \frac{V}{y_{x_t}} - Vc
              - \frac{V\alpha}{1-\alpha}\,\mathbb{I}[x_t \neq x_0],
    \qquad
    a_{x_0} = \frac{V\alpha}{1-\alpha}\,\mathbb{I}[x_t \neq x_0].
  \end{equation*}
  Between passes only six scalars per row are kept.
  Every value is upcast to fp32 inside the kernel, and the running maximum is subtracted before every exponential.

  \item \textbf{The gradient is computed in the forward call and overwrites the logits.} The logits are not needed after the gradient pass, and the kernel reads each tile before writing over it, so the gradient is stored in the same buffer and only one vocabulary-sized buffer exists per chunk.
  Two matrix products then turn the logit gradient into the gradients of the hidden states, $\partial h = \partial z\, W$, and of the output weight, $\partial z^{\top} h$, which is accumulated in fp32 across chunks.
  The chunk's logits are then freed.
  Autograd stores only these two parameter-sized results, and the backward pass merely multiplies them by the incoming scalar, so the head's matrix products are never recomputed.
\end{enumerate}
Computing the gradient in the forward call has one consequence for the rest of the loss code.
Because the backward pass can only rescale by a single scalar, any per-token weighting has to happen inside the kernel.
Our token mean, which weights each scored token by $1/N_{\text{valid}}$, is therefore passed in as the weight $g$ and applied to the gradient tile by tile.
A weight applied to the summed loss afterwards would change the logged loss but not the gradient that reaches the parameters.

\paragraph{Memory.} A micro-batch has up to $N=16{,}384$ scored positions per GPU in both stages: two rows of 8{,}192 tokens in pretraining, one row of 16{,}384 in fine-tuning.
With $V=65{,}536$ and width $d=2{,}048$, one fp32 tensor of shape $N \times V$ takes 4\,GiB, and 2\,GiB in bf16.
\Cref{tab:duo-loss-memory} compares the two implementations at these sizes.
The figures are estimates from tensor shapes, not measurements.
The fused implementation frees roughly 10 to 18\,GiB per GPU, on runs whose peak memory was 98 to 99\,GB of the H200's 141\,GB.
This saving is what allowed two rows of 8{,}192 tokens per GPU in pretraining without activation checkpointing.

\begin{table}[H]
  \centering
  \caption{\textbf{Memory of the output head and loss} per GPU and micro-batch ($N=16{,}384$, $V=65{,}536$, $d=2{,}048$), estimated from tensor shapes.}
  \label{tab:duo-loss-memory}
  \small
  \begin{tabularx}{\linewidth}{@{}l>{\raggedright\arraybackslash}X
                                  >{\raggedright\arraybackslash}X@{}}
    \toprule
    & DUO-style & Fused (ours) \\
    \midrule
    Logits & 2\,GiB (bf16) & 2\,GiB (bf16), reused for the gradient \\
    fp32 $N \times V$ tensors kept for backward
      & at least 3 (12\,GiB) & none \\
    Kept between forward and backward
      & $\approx$12\,GiB
      & 0.58\,GiB: the hidden-state gradient ($N \times d$, bf16,
        64\,MiB) and the output weight's gradient ($V \times d$, fp32,
        512\,MiB) \\
    Transient peak & $\approx$16 to 20\,GiB & $\approx$2\,GiB \\
    \bottomrule
  \end{tabularx}
\end{table}

\paragraph{Precision.} Running the projection in bf16 instead of fp32 keeps it on tensor cores and halves the logits buffer.
On a 65{,}536-way row it changes the loss by at most $3.5\times10^{-3}$ relative, and the logit gradient keeps a cosine similarity of $0.9999988$ with the fp32 result.
All of the loss arithmetic is in fp32 regardless.
The output weight's gradient is accumulated across chunks in fp32, so that many chunks do not compound bf16 rounding.

\paragraph{Verification.} We test the kernel against an independent fp64 implementation of \cref{eq:duo-loss}.
It shares no code with the kernel and is differentiated by ordinary autograd through \texttt{log\_softmax}, so it also checks our hand-derived gradient, softmax Jacobian included.
The test covers the noisy, middle and clean ends of the $\alpha$ range and uniform, random and very confident predictions (40 nats on the true token, or on a wrong one), at our vocabulary size.
Errors are measured against the size of the individual terms rather than the result, which is near zero whenever the model is confident.
The chunked and unchunked paths give identical results.

\paragraph{Differences from DUO's training recipe.} DUO begins training with a curriculum: for the first several hundred thousand steps, the noisy input is a tempered-softmax relaxation of a Gaussian diffusion, a loss the authors note is not a valid ELBO.
We train on the exact ELBO from the first step.
We also removed two options from the kernel we started from: a ``low-variance'' variant that omits $T_1$, and a logit soft-cap.
The objective we train is therefore the full bound.


\end{document}